\pdfoutput=1
\documentclass[lettersize,journal]{IEEEtran}
\usepackage[dvipsnames]{xcolor}
\usepackage{graphicx}
\usepackage[hyphens]{url}
\usepackage[nocompress]{cite} %

\usepackage{amsmath,amssymb,booktabs,multirow}
\usepackage{colortbl} %
\providecommand{\tabenv}{table}

\usepackage{dblfloatfix} %
\definecolor{oursbg}{HTML}{E6F3F2}
\definecolor{catgray}{HTML}{6B6B6B}
\definecolor{oraclegray}{HTML}{7A7A7A}
\newcommand{\up}{$\uparrow$}
\newcommand{\dn}{$\downarrow$}

\newcommand{\oracle}[1]{{\color{oraclegray}\itshape #1}}
\newcommand{\catrow}[2]{\addlinespace[2pt]\multicolumn{#1}{@{}l}{\color{catgray}\itshape #2}\\[-1pt]}
\newcommand{\tabnote}[1]{\par\vspace{3pt}\parbox{\linewidth}{\scriptsize\color{black!72}#1}}%
\definecolor{rk1bg}{HTML}{FBE4E4}\definecolor{rk1fg}{HTML}{C0392B}
\definecolor{rk2bg}{HTML}{FDEBD8}\definecolor{rk2fg}{HTML}{D4781C}
\definecolor{rk3bg}{HTML}{E4EEF8}\definecolor{rk3fg}{HTML}{2F6DB5}


\definecolor{seenbg}{HTML}{EFEFEF}
\definecolor{bandbg}{HTML}{F2F2F2}
\newcommand{\bandrow}[2]{\rowcolor{bandbg}\multicolumn{#1}{@{}l@{}}{\rule{0pt}{2.1ex}\hspace{2pt}\itshape #2}\\}
\newcommand{\seen}[1]{\cellcolor{seenbg}\textcolor{black!45}{#1}}
\definecolor{goodgreen}{HTML}{2E7D32}\definecolor{badred}{HTML}{C0392B}
\newcommand{\dgood}[1]{\textcolor{goodgreen}{#1}}
\newcommand{\dbad}[1]{\textcolor{badred}{#1}}

\definecolor{bestbg}{HTML}{BFCCE6}\definecolor{secondbg}{HTML}{E3E8F4}
\newcommand{\hlbest}[1]{\cellcolor{bestbg}\textbf{#1}}
\newcommand{\hlsecond}[1]{\cellcolor{secondbg}#1}
\newcommand{\sd}[1]{\hspace{1.1pt}{\fontsize{5.4}{6}\fontseries{m}\selectfont\textcolor{black!62}{\textpm#1}}}

\newcommand{\sys}[1]{\texttt{#1}}  %
\usepackage{etoolbox}
\AtBeginEnvironment{tabular}{\let\sys\sysplain}\AtBeginEnvironment{tabular*}{\let\sys\sysplain}
\AtBeginDocument{\setlength{\abovedisplayskip}{5pt plus 2pt minus 1pt}\setlength{\belowdisplayskip}{5pt plus 2pt minus 1pt}\setlength{\abovedisplayshortskip}{4pt plus 1pt}\setlength{\belowdisplayshortskip}{5pt plus 1pt}}

\newcommand{\nostname}{Wan2.2 baseline}        %
\newcommand{\ModelName}{\sys{SurgDuo}}

\newcommand{\NameSubj}{\ModelName}
\newcommand{\NameSubjMid}{\ModelName}
\newcommand{\NameTab}{SurgDuo}
\newcommand{\NameRow}{\ModelName{} (Ours)}
\newcommand{\nost}{the baseline}               %
\newcommand{\Nost}{The baseline}               %

\providecommand{\spS}{}\providecommand{\spV}{}\providecommand{\spB}{}
\providecommand{\sptagS}{}\providecommand{\sptagV}{}\providecommand{\sptagB}{}
\providecommand{\figheadS}[1]{}\providecommand{\figheadV}[1]{}\providecommand{\figheadB}[1]{}

\usepackage{pifont}
\newcommand{\RQacc}{RQ1}\newcommand{\RQwhat}{RQ3}\newcommand{\RQdraw}{RQ5}\newcommand{\RQhid}{RQ5}\newcommand{\RQzs}{RQ6}\newcommand{\rqask}[1]{\noindent\emph{#1}\par}%
\definecolor{spState}{HTML}{B8468F}
\definecolor{spVideo}{HTML}{5C3B93}
\definecolor{spOff}{HTML}{D9D6E0}
\definecolor{spInk}{HTML}{3B2E5A}
\definecolor{spStateP}{HTML}{EBC9DF}
\definecolor{spVideoP}{HTML}{CFC4E3}
\newcommand{\sprow}[1]{\textcolor{#1}{\rule{0.78ex}{0.78ex}\hspace{0.22ex}\rule{0.78ex}{0.78ex}\hspace{0.22ex}\rule{0.78ex}{0.78ex}}}
\newcommand{\splinks}[1]{\textcolor{#1}{\hspace{0.22ex}\rule{0.34ex}{0.5ex}\hspace{0.66ex}\rule{0.34ex}{0.5ex}\hspace{0.66ex}\rule{0.34ex}{0.5ex}}}
\newcommand{\spicon}[3]{\leavevmode\raisebox{-0.5ex}{\vbox{\offinterlineskip\hbox{\sprow{#1}}\vskip0.12ex\hbox{\splinks{#2}}\vskip0.12ex\hbox{\sprow{#3}}}}}
\renewcommand{\spS}{\spicon{spState}{spOff}{spOff}}
\renewcommand{\spV}{\spicon{spOff}{spOff}{spVideo}}
\renewcommand{\spB}{\spicon{spStateP}{spInk}{spVideoP}}
\renewcommand{\sptagS}{\spS\,\textsc{\textcolor{spState}{state space}}\,\textemdash\,}
\renewcommand{\sptagV}{\spV\,\textsc{\textcolor{spVideo}{video space}}\,\textemdash\,}
\renewcommand{\sptagB}{\spB\,\textsc{\textcolor{spInk}{coupling}}\,\textemdash\,}
\newcommand{\spfira}{\fontfamily{FiraSans-TLF}\selectfont}
\newcommand{\fighead}[4]{{\raggedright\noindent\scalebox{1.45}{#1}\hspace{0.5em}{\spfira\scriptsize\textcolor{#2}{\fontseries{medium}\selectfont #3}\enspace\textcolor{spInk}{\textperiodcentered\enspace #4\quad\fontseries{l}\selectfont\csname RQask:#4\endcsname}}\par\vspace{2pt}}}
\renewcommand{\figheadV}[1]{\fighead{\spV}{spVideo}{VIDEO SPACE}{#1}}
\renewcommand{\figheadS}[1]{\fighead{\spS}{spState}{STATE SPACE}{#1}}
\renewcommand{\figheadB}[1]{\fighead{\spB}{spInk}{COUPLING}{#1}}
\expandafter\def\csname RQask:RQ1\endcsname{How accurate is the simulation?}
\expandafter\def\csname RQask:RQ2\endcsname{Does separating dynamics from appearance help?}
\expandafter\def\csname RQask:RQ3\endcsname{What information does the state need?}
\expandafter\def\csname RQask:RQ4\endcsname{Do state and video stay consistent?}
\expandafter\def\csname RQask:RQ5\endcsname{Does the video follow the actions and the state?}
\expandafter\def\csname RQask:RQ6\endcsname{Do the gains extend to other robots?}
\colorlet{oursbg}{secondbg}
\definecolor{linkblue}{rgb}{0.21,0.49,0.74}
\usepackage[breaklinks,colorlinks,allcolors=linkblue]{hyperref}

\renewcommand{\paragraph}[1]{\par\addvspace{0.35\baselineskip}\noindent\textbf{#1}\hspace{0.5em}\ignorespaces}

\renewcommand{\dbltopfraction}{0.96}\renewcommand{\topfraction}{0.85}\renewcommand{\textfraction}{0.04}\renewcommand{\floatpagefraction}{0.75}\renewcommand{\dblfloatpagefraction}{0.75}
\usepackage{placeins}

\newcommand{\papertitle}{Toward Faithful Surgical World Models: Co-Evolving State and Video via Bidirectional Coupling}
\title{\fontsize{22}{27}\selectfont Toward Faithful Surgical World Models:\\ Co-Evolving State and Video via Bidirectional Coupling} %

\author{%
Junhao~Wu$^{*}$, Huahui~Yi$^{*\dagger}$, Rui~Wu, Guo~Li, Haodong~Cui, Runzhe~Zhan, Hao~Wu, Kun~Wang$^{\dagger}$, \\ Qiankun~Li, Linsey~Pang, Ravid~Shwartz-Ziv, Yang~Liu, and~Yu~Cheng %
\thanks{$^{*}$Junhao Wu and Huahui Yi contributed equally to this work. $^{\dagger}$Corresponding authors: Huahui Yi (e-mail: huahui.yi1@gmail.com) and Kun Wang (e-mail: wk520529wjh@gmail.com).}%
\thanks{Junhao Wu, Huahui Yi, Rui Wu, Guo Li, Haodong Cui, Runzhe Zhan, Hao Wu, Kun Wang, Qiankun Li, Yang Liu, and Yu Cheng are with Nanyang Technological
University, Singapore 639798.}%
\thanks{Linsey Pang is with PayPal, San Jose, CA 95131, USA.}%
\thanks{Ravid Shwartz-Ziv is with New York University, New York, NY 10012, USA.}%
}

\begin{document}
\makeatletter
\let\sx@ref\ref
\protected\def\ref#1{\@ifundefined{r@S:#1}{\sx@ref{#1}}{\sx@ref{S:#1}}}
\makeatother
\bstctlcite{IEEEexample:BSTcontrol} %
\IEEEaftertitletext{\vspace{-2\baselineskip}}
\maketitle
\begin{abstract}
Surgical world models learn environmental dynamics to predict the consequences of surgeons' actions.
Accurate surgical simulation requires precise prediction of instrument motion and tissue deformation, whereas the same scene state may admit diverse visual appearances.
To reconcile these distinct modeling requirements, we propose \sys{SurgDuo}, a surgical world model that decouples scene dynamics from visual appearance through deterministic state regression and conditional video sampling.
A hybrid state representation combines explicit instrument masks and scene depth with latent JEPA features to capture complementary geometric and dynamic information.
Through bidirectional coupling, the state and video world models co-evolve to maintain consistency between predicted states and generated observations.
On clinical recordings, \sys{SurgDuo} outperforms three public surgical world models across all nine metrics.
Compared with its video-only backbone, it improves instrument consistency by 14\% and tissue tracking by 25\%, while reducing perceptual error by 13\%.
Across four external datasets, tissue tracking performance nearly doubles without additional training.
The learned state further enables controllable generation and integration with physics engines.
\end{abstract}


\section{Introduction}\label{sec:intro}

\IEEEPARstart{W}{orld} models learn the dynamics of an environment and predict how it evolves in response to an agent's actions~\cite{suttonbarto,lecun2022path}.
Driven by advances in video generation, recent world models produce realistic future frames and serve as virtual environments for policy training, evaluation and action planning in robotics~\cite{unisim,irasim}, autonomous driving~\cite{drivingsphere,geniedrive} and games~\cite{genie,gamengen}.
Robotic surgery stands to benefit in particular, as surgical training, policy evaluation and preoperative rehearsal cannot rely on trial and error on patients~\cite{surgvista,safe}.
World models offer a safe and repeatable environment for exploring the consequences of different surgical actions.

\begin{figure*}[t]
\centering
\includegraphics[width=\linewidth]{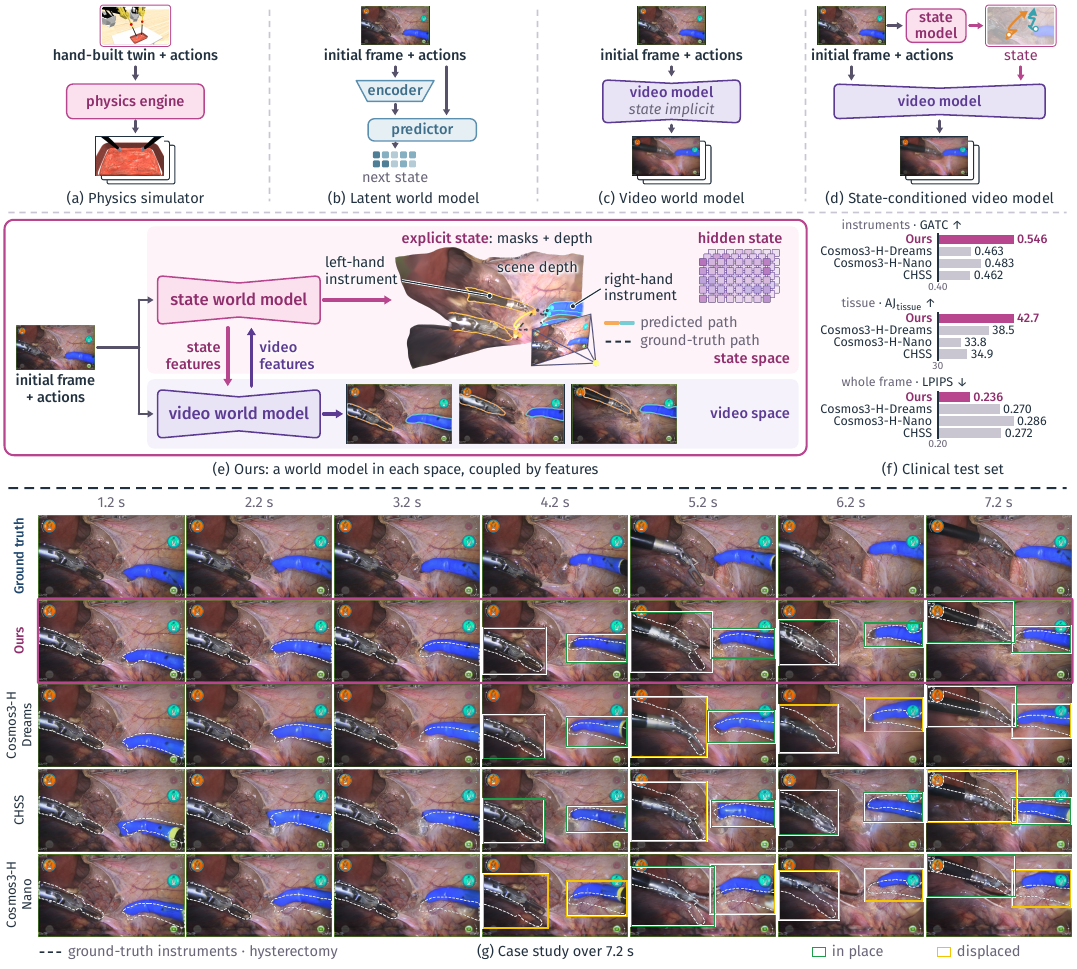} %
\caption{\textbf{Pairing a state world model and a video world model.} (a)~Physics simulators~\cite{surrol,orbitsurgical} and digital twins~\cite{twins} (scene rendered with \sys{SurRoL}). (b)~Latent world models~\cite{vjepa2,dinowm}. (c)~Video world models~\cite{chss,cosmos3nano,cosmos3hdreams}. (d)~State-conditioned video models, with the state supplied~\cite{saw,surgvista,kvlr,swomo} or predicted~\cite{surgcast,kinestate}. (e)~Ours predicts an explicit state (illustrated in 3D) and a hidden state, and generates the video from them. (f)~Ground-truth anchored tool consistency (GATC), average Jaccard (AJ) of tracked tissue points, and perceptual error (LPIPS); axes start at the printed values. (g)~The clip of (e). Dashed: ground-truth outlines of the two controlled instruments; from 4.2\,s on, boxes mark them as in place (green) or displaced (yellow). \sys{CHSS}: \sys{Cosmos-H-Surgical-Simulator}.}
\label{fig:teaser}
\end{figure*}

The utility of surgical simulation, however, depends on how accurately a world model predicts these consequences.
A generated video may appear realistic even when instruments deviate from their recorded trajectories or tissue deforms inconsistently with the surgeon's actions (Figs.~\ref{fig:teaser}g and~\ref{fig:tissue}a).
This discrepancy reflects a fundamental distinction between \emph{scene dynamics}, which describe how actions change the underlying state, and the \emph{observation process}, which describes how that state manifests itself visually~\cite{pomdp,gamengen}.
In surgery, the same action can produce different outcomes depending on the scene state.
Moving an instrument that grasps tissue, for example, may deform the surrounding tissue, whereas the same motion in free space changes only the instrument's position.
The scene state thus links an action to its observable consequences.
A central challenge is how to represent and predict this evolving state to generate videos that are both visually realistic and faithful to surgical actions.

Existing approaches differ in how they represent and predict this state (Fig.~\ref{fig:teaser}a--d).
\emph{Physics simulators}~\cite{surrol,orbitsurgical} and digital twins~\cite{twins} represent it explicitly and compute its evolution according to physical laws, offering physical consistency, interpretability and precise robot control; advances in coding agents have also made it possible to construct such simulators automatically~\cite{narcissus,codewm}.
\emph{Latent world models}, such as joint-embedding predictive architectures (JEPA), learn state representations from observations and predict their evolution in feature space~\cite{lecun2022path,vjepa2,dinowm}, capturing the global structure, semantics and dynamics of the scene while discarding visual detail that is hard to predict.
\emph{Video world models} leave the state implicit. Trained on large-scale recordings, they generate future frames directly~\cite{cosmossurgdvrk,chss,cosmos3nano,cosmos3hdreams} and achieve high visual fidelity, from tissue texture to the contours of fast-moving instruments.
To improve controllability, surgical video models increasingly incorporate a partial scene state, such as instrument trajectories, skeletons or robot geometry, as an intermediate representation between actions and video.
This state is either supplied externally~\cite{saw,kvlr,swomo} or predicted before the video is generated~\cite{surgcast,kinestate}, often with priors that clinical recordings lack, such as robot models or camera calibration~\cite{kvlr,kinestate}.
Other approaches predict the scene state jointly with the video~\cite{fantasyworld,stateplay}.
These advances raise three closely related problems: how to model scene dynamics, what information the scene state should retain, and how to keep the evolving state consistent with the generated video.

To address these problems, we propose \sys{SurgDuo} (Surgical \textbf{D}ynamics \textbf{U}nited with \textbf{O}bservations), a surgical world model that decouples scene dynamics from visual appearance and lets the predicted state and the generated video co-evolve through bidirectional coupling (Fig.~\ref{fig:teaser}e).

\paragraph{Decoupling dynamics from appearance.}
Predicting how a scene changes and generating how it looks place different demands on a world model.
Instrument motion and tissue deformation require accurate spatiotemporal prediction, whereas the same scene configuration may admit multiple plausible appearances with different textures, illumination and specular reflections.
Motivated by the perception-distortion trade-off~\cite{perceptiondistortion}, we factorize the joint distribution of state and video into a state transition model and a conditional observation model.
A \emph{state world model} regresses the future state given the current state and actions, reducing sampling variability, while a \emph{video world model} samples realistic frames conditioned on the predicted state.

\paragraph{Representing the scene state.}
Once dynamics are modeled separately, prediction accuracy depends on what information the state retains.
Surgical interactions involve small, fast-moving instruments whose positions and contours require precise spatial modeling, as well as deformable tissue whose response is complex and patient-specific.
Explicit physical modeling is limited by the difficulty of measuring soft-tissue mechanics~\cite{deformable} and simulating instrument-tissue interactions accurately in real time~\cite{saw}.
Learned representations, in turn, often lack explicit spatial constraints to preserve small structures, while instrument-centric representations leave tissue responses weakly constrained.
We therefore design a \emph{hybrid state} with two complementary components.
The \emph{explicit state}, comprising instrument masks and scene depth, provides local geometric precision.
The \emph{hidden state}, built on a frozen JEPA video encoder~\cite{vjepa21}, captures broader scene context and dynamics that explicit geometry alone cannot fully describe.

\begin{figure*}[t]
\centering
\includegraphics[width=\linewidth]{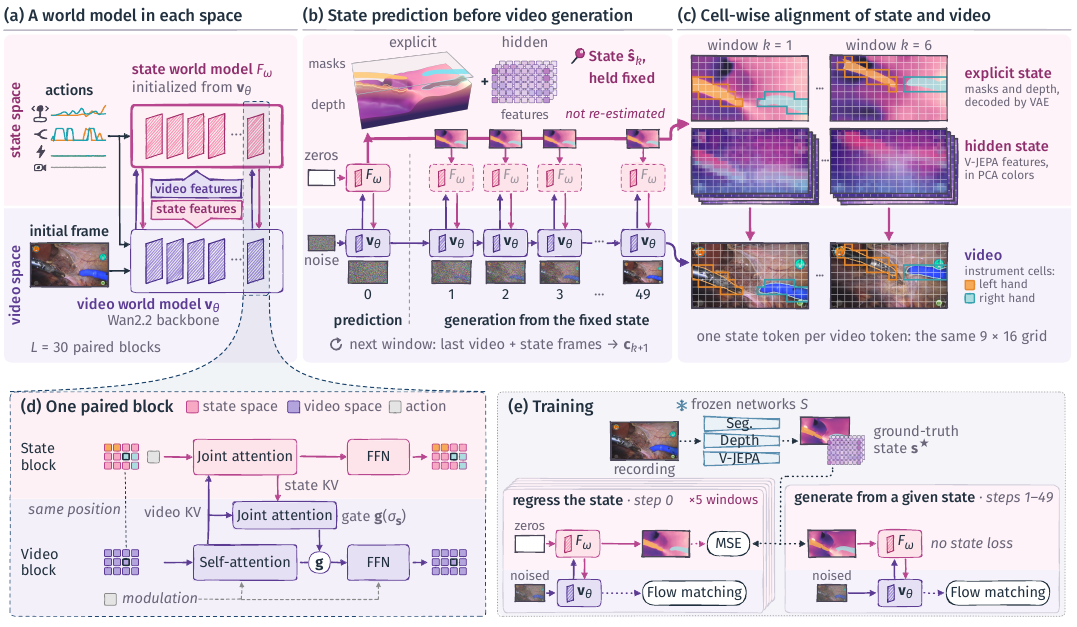} %
\caption{\textbf{Overview: one world model predicts the state, the other generates the video.} (a)~The state and video world models exchange features in every block. The actions comprise the hand controllers, jaws, electrosurgery buttons and endoscope (orange: left hand, teal: right). (b)~In each window, the state is predicted once and held fixed during video generation. (c)~Each state token corresponds to the video token at the same position. (d)~In each paired block, joint attention connects the two streams, and the gate $\mathbf{g}$ controls how much state information enters the video (KV: keys and values; FFN: feed-forward network). (e)~Training combines two tasks: regressing the state (left) and generating the video from the ground-truth state (right). Stacked cards: state rollouts, in which the model continues from its own predictions.}
\label{fig:overview}
\end{figure*}

\paragraph{Coupling state and video.}
Even with a rich state representation, predicted states and generated observations can drift apart over successive time windows.
Under one-way conditioning, visual changes such as local tissue deformation, occlusion or residual smoke remain unavailable to the state predictor.
Joint sampling allows information exchange but introduces sampling variability into state prediction and makes it dependent on partially denoised observations.
We address these limitations through \emph{bidirectional coupling} between the state and video world models.
The two models exchange features through joint attention and co-evolve in a predict-update process inspired by recursive state estimation~\cite{kalman1960} (Fig.~\ref{fig:overview}).
Within each window, the state is regressed first and held fixed during video sampling.
Across windows, the generated observations inform the next state transition.
Training on the model's own rollouts further mitigates exposure bias and strengthens the dependence of state transitions on actions.

\sys{SurgDuo} predicts the evolving scene state and the corresponding video from an initial endoscopic frame and subsequent surgical actions.
It learns directly from clinical recordings of actions and video~\cite{openh} without requiring 3D robot models, camera calibration or manual state annotations.

On the clinical test set, compared with the same video backbone trained without a separate state model, \sys{SurgDuo} improves the ground-truth anchored tool consistency (GATC) by 14\%, from 0.480 to 0.546, and tissue tracking accuracy, measured by average Jaccard (AJ), by 25\%, from 34.1 to 42.7, and lowers the perceptual error (LPIPS) by 13\%, from 0.271 to 0.236 (Sec.~\ref{sec:exp_tissue}).
Supplying ground-truth instrument masks and depth further raises GATC to 0.673, highlighting the importance of state prediction accuracy (Sec.~\ref{sec:exp_layers}).
Bidirectional feedback improves agreement between the predicted state and the generated video, increasing the instrument intersection over union (IoU) from 0.48 to 0.71 after 7.2 seconds (Sec.~\ref{sec:exp_consist}).
These gains extend across robotic platforms.
On four datasets acquired with other surgical robots, \sys{SurgDuo} improves GATC by 33\%, nearly doubles tissue AJ and lowers LPIPS by 25\% on average without additional training (Sec.~\ref{sec:exp_zs}).

In summary, our contributions are threefold:
\begin{itemize}\setlength{\itemsep}{1pt}
  \item We propose \sys{SurgDuo}, a surgical world model that separates the prediction of scene dynamics from the generation of visual appearance through state regression and conditional video sampling.
  \item We introduce a hybrid scene representation that combines explicit geometric information with learned spatiotemporal features. A bidirectional coupling mechanism allows the state and video to co-evolve, maintaining their consistency over successive predictions.
  \item Through controlled state interventions and ablation studies, we identify key factors limiting faithful surgical simulation. \sys{SurgDuo} outperforms three public surgical world models across all nine evaluation metrics (Fig.~\ref{fig:teaser}f, Tab.~\ref{tab:main}a), generalizes zero-shot to other surgical robots (Tab.~\ref{tab:main}b) and integrates externally simulated instrument geometry without retraining (Sec.~\ref{sec:exp_draws}).
\end{itemize}
\section{Related Work}\label{sec:related}
\paragraph{World models.}
\emph{Physics simulators} write the dynamics as rules: in surgery, simulators~\cite{surrol,orbitsurgical} and digital twins~\cite{twins} run physics engines on 3D scenes built or measured in advance, and coding agents have begun to write simulators as programs~\cite{codewm}, for example from robot video with known robot geometry~\cite{narcissus}. \emph{Latent world models} learn the dynamics in a representation space, which \sys{Dreamer} trains through frame reconstruction~\cite{dreamerv3}, whereas joint-embedding predictive architectures (JEPA) predict the representation of one part of the input from another, without a pixel decoder~\cite{lecun2022path,ijepa}; with actions, such a predictor is trained over a frozen encoder and used for planning~\cite{vjepa2,dinowm}. \emph{Video world models} generate the frames directly, simulating real-world interaction~\cite{unisim}, games~\cite{genie,gamengen,diamond} and manipulation driven by end-effector trajectories~\cite{irasim}, rendered occupancy~\cite{orv} or human hand meshes~\cite{dwm}. To curb compounding error over long rollouts, they pack history~\cite{framepack}, keep clean context anchors~\cite{rollingforcing,longlive} or train on inputs corrupted with their own errors~\cite{svi}. World--action models, in turn, take a task and generate actions and video jointly~\cite{wamtutorial,uva,uwm,motus,onewm}. We take the actions as given and combine the compact dynamics of latent models with the realistic appearance of video models, adding an explicit state.

\paragraph{Surgical world models.}
World models for surgery differ mainly in their input. From \emph{noise or text}, \sys{Endora}~\cite{endora} and \sys{SurGen}~\cite{surgen} generate realistic clips but offer no action control. From a \emph{state supplied at test time}, others follow a given instrument motion, specified as tool-tip trajectories~\cite{saw}, keypoint trajectories~\cite{surgvista} or projected kinematics~\cite{kvlr}, as masks derived from action triplets~\cite{hierasurg}, or as the scene graphs and renderings of a rule-based cataract simulator~\cite{swomo}; further generators use similar controls~\cite{surguniworld,surgsora}. From \emph{robot actions}, a model has to infer the motion itself: \sys{Cosmos-Surg-dVRK}~\cite{cosmossurgdvrk} and the \sys{Cosmos-H} family~\cite{chss,cosmos3nano,cosmos3hdreams}, the latter trained on large-scale recordings~\cite{openh}, do so implicitly inside a video model, whereas \sys{SurgCast}~\cite{surgcast} and the concurrent \sys{SurgReact}~\cite{surgreact} first predict instrument skeletons or scene geometry. \sys{KineState-SWAM}~\cite{kinestate} starts from a task instruction and predicts the actions as well, using a calibrated robot model. The response of the tissue is rarely modeled in any of these groups; our model predicts how both the instruments and the tissue respond, from only the initial frame and the surgeon's actions.

\paragraph{Joint modeling of state and video.}
A state makes video generation controllable, because generators follow spatially aligned signals closely~\cite{controlnet,cosmostransfer,motioni2v}, in robotics more closely than numerical actions~\cite{rofacto,xeworld}. Without a robot model~\cite{rofacto} or a calibration episode~\cite{syncworld}, as in clinical recordings, the state has to be predicted along with the video, for which three designs exist.
\emph{Single-stream} models predict both in one network, with the state as motion~\cite{videojam}, as depth, flow, masks or contours~\cite{unityvideo,aether,maskwam,scar} or as features aligned with point tracks~\cite{track4gen} and foundation models~\cite{geometryforcing,videorepa}; this forces two very different signals into one representation~\cite{dust,stateplay}.
\emph{Cascaded} models predict the state first and generate the video from it with a second network, using occupancy or layouts in driving~\cite{uniscene,geniedrive}, flow or depth features in manipulation~\cite{flip,gripworld}, object masks~\cite{throughthemask,mask2iv}, and skeletons or scene geometry in surgery~\cite{surgcast,surgreact}; some stop at the state~\cite{occworld,track2act,im2flow2act}. In ultrasound, \sys{QCC-WM}~\cite{qccwm} predicts macro-states under the actions, generates frames from them and corrects these frames against the states. Within a window, information flows one way, so errors in the state propagate to the video~\cite{surgreact}.
\emph{Multi-stream} models run one network per signal side by side and let them exchange features, as in Mixture-of-Transformers~\cite{mot}, pairing video with actions~\cite{motus,dust}, sound~\cite{ltx2}, depth and flow~\cite{rynnworld4d}, scene geometry~\cite{fantasyworld}, or game states~\cite{stateplay}.

Our model has two such streams, which decouple dynamics from appearance, but keeps the order of a cascade. Instead of letting both signals take shape together, it predicts the state first and holds it fixed while the frames of a window are generated, because the motion of a scene has to be accurate, whereas its appearance may vary. The generated frames then update the state of the next window, which keeps the state and the video consistent (Sec.~\ref{sec:exp_consist}).

\section{Method}
\label{sec:method}

Given an initial endoscopic frame $\mathbf{I}_0$ and the surgeon's subsequent actions $\mathbf{a}$, \sys{SurgDuo} predicts the evolving scene state and the corresponding video (Fig.~\ref{fig:overview}). A state stream regresses instrument masks, scene depth and learned spatiotemporal features. A video stream generates the frames conditioned on this hybrid state. The streams exchange features within each window and pass their final latent representations to the next window.

\subsection{Problem formulation and preliminaries}
\label{sec:prelim}

\paragraph{Task.} We divide the recording into $N$ windows indexed by $k$. Each window contains 12 frames at 10\,Hz and a sequence $\mathbf{a}_k\in\mathbb{R}^{12\times28}$ of console measurements. The 28 channels encode the motion of both hand controllers, jaw commands, electrosurgery buttons and endoscope controls (Fig.~\ref{fig:actions}). The model receives neither robot joint angles nor instrument positions. Hats denote predictions and stars denote ground-truth states derived from recorded video.

\paragraph{State and observation.} In an idealized state-space model~\cite{pomdp,gamengen,kalman1960}, the underlying state $\mathbf{x}_k$ summarizes the information needed to predict the observation $\mathbf{V}_k$ and, given subsequent actions, the future evolution of the scene:
\begin{equation}\label{eq:pre_state}
\mathbf{x}_k\sim p(\mathbf{x}_k\mid \mathbf{x}_{k-1},\mathbf{a}_k),\quad \mathbf{V}_k\sim p(\mathbf{V}_k\mid \mathbf{x}_k).
\end{equation}
Clinical recordings~\cite{openh} provide actions and video but leave $\mathbf{x}_k$ unobserved. We denote the scene representation available to our model by $\mathbf{s}_k$. It describes geometry and motion over window $k$ without assuming that all physical variables are observable.

\paragraph{Latent state prediction.} A latent world model predicts the encoding of the next observation from the preceding representation and the current actions:
\begin{equation}\label{eq:pre_latent}
\mathbf{s}_{k-1}=\mathrm{Enc}(\mathbf{V}_{k-1}),\quad
\hat{\mathbf{s}}_k=\mathrm{Pred}(\mathbf{s}_{k-1},\mathbf{a}_k).
\end{equation}
The encoder can be learned jointly with the predictor, as in JEPA~\cite{lecun2022path,ijepa}, or kept frozen~\cite{vjepa2,dinowm}. We adopt the latter approach for the hidden component of the state.

\paragraph{Video generation.} Video world models~\cite{chss,cosmos3nano,cosmos3hdreams} learn the conditional distribution of future observations directly:
\begin{equation}\label{eq:pre_video}
\hat{\mathbf{V}}\sim p_\theta(\mathbf{V}\mid \mathbf{I}_0,\mathbf{a}).
\end{equation}
We use flow matching~\cite{flowmatching} in the latent space of a video encoder $\mathcal{E}$. Omitting the window index, let $\mathbf{z}=\mathcal{E}(\mathbf{V})$ and $\mathbf{z}_\sigma=(1-\sigma)\mathbf{z}+\sigma\boldsymbol{\epsilon}$, where $\boldsymbol{\epsilon}\sim\mathcal N(0,\mathbf{I})$. Given context $\mathbf{c}$ and actions $\mathbf{a}$, the velocity network $\mathbf{v}_\theta$ minimizes
\begin{equation}\label{eq:m_backbone}
\mathcal L_{\rm FM}=\mathbb E_{\sigma,\boldsymbol{\epsilon}}
\big\|\mathbf{v}_\theta(\mathbf{z}_\sigma,\sigma;\mathbf{c},\mathbf{a})-(\boldsymbol{\epsilon}-\mathbf{z})\big\|_2^2 .
\end{equation}

\subsection{Decoupled state and video modeling}
\label{sec:formulation}\label{sec:setup}\label{sec:settle}

\paragraph{Conditional factorization.} We combine latent prediction and video generation by introducing a state variable for each window. Let $\mathbf{c}_k$ summarize the history available at the start of window $k$. We approximate the dependence on past windows through $\mathbf{c}_k$ and factorize the joint distribution as
\begin{equation}\label{eq:m_factor}
\begin{aligned}
&p_{\omega,\theta}(\mathbf{V}_{1:N},\mathbf{s}_{1:N}\mid \mathbf{I}_0,\mathbf{a}_{1:N})\\
&\quad=\prod_{k=1}^{N}p_\omega(\mathbf{s}_k\mid \mathbf{c}_k,\mathbf{a}_k)
\,p_\theta(\mathbf{V}_k\mid \mathbf{c}_k,\mathbf{a}_k,\mathbf{s}_k).
\end{aligned}
\end{equation}
The first factor describes scene dynamics under the surgeon's actions. The second describes how the predicted state appears in the video. Because $\mathbf{s}_k$ captures only part of the physical state $\mathbf{x}_k$ in Eq.~\eqref{eq:pre_state}, the video model also receives $\mathbf{c}_k$ and $\mathbf{a}_k$ directly. These inputs preserve access to appearance cues in the preceding frame and to the timing of the commands.

\paragraph{State regression.} We use different estimators for the two factors. Instrument position and tissue displacement are evaluated against a recorded trajectory, whereas a given configuration admits several plausible appearances~\cite{perceptiondistortion}. To examine the effect of sampling on state accuracy, consider a fixed target $\mathbf{s}^\star$ and a predictive distribution $q$ with mean $\bar{\mathbf{s}}$ and covariance $\boldsymbol{\Sigma}$. Under squared error~\cite{freirich},
\begin{equation}\label{eq:m_statevar}
\mathbb E_{\hat{\mathbf{s}}\sim q}\|\hat{\mathbf{s}}-\mathbf{s}^\star\|_2^2
 =\|\bar{\mathbf{s}}-\mathbf{s}^\star\|_2^2+\operatorname{tr}(\boldsymbol{\Sigma}).
\end{equation}
A random draw incurs an additional expected error of $\operatorname{tr}(\boldsymbol{\Sigma})$ relative to the mean of the same distribution. This motivates point estimation, as in depth estimation~\cite{e2eft,lotus} and game-state prediction~\cite{stateplay}. We regress the state in one pass. When the available evidence supports several motion trajectories, the estimate may attenuate motion. We therefore assess the effect of regression on the generated trajectories empirically (Sec.~\ref{sec:exp_commit}).

\paragraph{Conditional video generation.} We retain the flow-matching objective in Eq.~\eqref{eq:m_backbone} and condition the velocity network on the state. At inference, the predicted state constrains the spatial layout and motion during subsequent denoising steps. The information retained in $\mathbf{s}_k$ therefore determines which aspects of the interaction can be specified before the frames are generated.

\subsection{Hybrid scene state representation}
\label{sec:state}

\paragraph{Hybrid state.} Instrument motion requires precise spatial localization, while tissue deformation depends on the surrounding scene. To retain both types of information, we concatenate encoded instrument masks $\mathbf{M}$, scene depth $\mathbf{D}$ and spatiotemporal features $\boldsymbol{\Phi}$ along the channel dimension (Fig.~\ref{fig:overview}c):
\begin{equation}\label{eq:m_state}
\mathbf{s}=[\,\underbrace{\mathcal{E}(\mathbf{M});\mathcal{E}(\mathbf{D})}_{\text{explicit}}\,;\,
       \underbrace{\boldsymbol{\Phi}}_{\text{hidden}}\,]
 \in\mathbb R^{(2C+C_{\boldsymbol{\Phi}})\times T\times h\times w}.
\end{equation}

\paragraph{Explicit geometry.} We track instruments~\cite{surgicalsam31,sam3} and associate their masks $\mathbf{M}$ with the hands that control them. Unassigned instruments form a separate class. We estimate scene depth~\cite{vggtomega} and fill instrument pixels with the depth of the nearest background pixel. Thus $\mathbf{D}$ represents the surrounding scene geometry rather than the measured depth of the tools. We encode the color-coded masks as a video and the normalized log-depth maps as individual images at the last frame of each latent step. Both components can be decoded, inspected and edited.

\paragraph{Hidden features.} We extract $\boldsymbol{\Phi}$ using a frozen \sys{V-JEPA~2.1} ViT-g encoder~\cite{vjepa21}. At each latent step, the encoder receives up to eight frame pairs ending at that step. We retain the last pair's tokens from block 40 and project the standardized 1,408-dimensional features onto 64 principal components fitted on 240 training episodes. The temporal cut-off prevents later frames from entering an earlier feature target.

\paragraph{Alignment and supervision.} Each component is aligned to the video latent grid, with $T=3$ time steps and $(h,w)=(18,32)$ spatial locations for every 12-frame window. Masks and depth contribute $C=48$ channels each, and $\boldsymbol{\Phi}$ contributes $C_{\boldsymbol{\Phi}}=64$, giving 160 channels per location. Let $S$ denote the frozen networks and preprocessing operators in App.~\ref{app_method}. Applied to a recorded sequence, they yield the ground-truth state
\begin{equation}\label{eq:m_S}
\begin{aligned}
\mathbf{s}^\star&=S(\mathbf{V}),\quad \mathbf{M}=S_{\rm seg}(\mathbf{V}),\\
\mathbf{D}&=S_{\rm depth}(\mathbf{V}),\quad \boldsymbol{\Phi}=S_{\rm JEPA}(\mathbf{V}).
\end{aligned}
\end{equation}
The state predictor learns to approximate $\mathbf{s}^\star$ from the available context and actions. The labeling networks are not required for prediction at test time. The common grid also gives each state patch a corresponding video patch, which we use to exchange features between the streams.

\subsection{Bidirectional state-video coupling}
\label{sec:towers}\label{sec:handover}\label{sec:backbone}

\paragraph{Aligned streams.} With state and video on a common grid, we pair each of the $L=30$ blocks of the Wan2.2-TI2V-5B video backbone~\cite{wan} with a state block (Fig.~\ref{fig:overview}a,d). We initialize the state stream from the backbone blocks without text cross-attention, giving it 3.8 billion parameters. The two streams have separate weights and exchange features at each block, following the mixture-of-transformers design~\cite{mot}.

Let $\mathbf{s}_{\rm in}$ denote the target state input, distinct from the previous state in $\mathbf{c}$. The initial tokens are
\begin{equation}\label{eq:m_tok}
\begin{aligned}
\mathbf{X}_\theta&=\mathrm{Emb}_\theta(\mathbf{c},\mathbf{z}_\sigma),\\
\mathbf{X}_\omega&=\mathrm{Emb}_\omega(\mathbf{c},\mathbf{s}_{\rm in},\mathbf{a}).
\end{aligned}
\end{equation}
Each $2\times2$ latent patch yields one token on a $9\times16$ grid. Corresponding video and state tokens share positional coordinates. Actions modulate the video blocks and enter the state stream as one token per hand per latent time step (App.~\ref{app_method}).

\paragraph{Joint attention.} At block $l$, let $\mathrm{Attn}_l(Q;U)$ take queries from $Q$ and keys and values from $U$. Suppressing the block index on the tokens, we define
\begin{equation}\label{eq:m_towers}
\begin{aligned}
\mathrm{SA}_l(\mathbf{X})&=\mathrm{Attn}_l(\mathbf{X};\mathbf{X}),\\
\mathrm{JA}_l(\mathbf{X})&=\mathrm{Attn}_l(\mathbf{X};[\mathbf{X}_\theta;\mathbf{X}_\omega]).
\end{aligned}
\end{equation}
Here the brackets concatenate tokens subject to the following visibility rules. The state stream reads video features. In the reverse direction, only target video tokens read the state stream, and its action tokens are excluded from their keys and values. Video context tokens retain self-attention.

\paragraph{Gated state conditioning.} For state tokens and target video tokens, respectively, the attention outputs are
\begin{equation}\label{eq:m_gate}
\begin{gathered}
\mathbf{y}_\omega=\mathrm{JA}_l(\mathbf{X}_\omega),\\
\mathbf{y}_\theta=\mathrm{SA}_l(\mathbf{X}_\theta)+\mathbf{g}_l(\sigma_{\mathbf{s}})\odot
\big[\mathrm{JA}_l(\mathbf{X}_\theta)-\mathrm{SA}_l(\mathbf{X}_\theta)\big].
\end{gathered}
\end{equation}
We initialize the gate $\mathbf{g}_l$ to zero so that the video stream initially reproduces the backbone attention. The state input level $\sigma_{\mathbf{s}}$ is 1 for a blank target and 0 for a supplied state. The gate controls how much state information enters the video stream at each of these stages.

This interaction operates on intermediate features. The state estimate itself follows a separate update schedule, which determines how the two streams evolve over time.

\subsection{State-video co-evolution}
\label{sec:rollout}\label{sec:expert}

\paragraph{Initial coupled pass.} We generate 7.2\,s of video in $N=6$ consecutive windows of 1.2\,s. Each window starts with Gaussian video noise $\mathbf{z}_k^{(0)}\sim\mathcal N(0,\mathbf{I})$ and a blank target state. At step 0, the same forward pass yields the state estimate and the velocity for the first video update. We summarize the state estimate and the resulting conditional video distribution as
\begin{equation}\label{eq:m_window}
\begin{aligned}
\hat{\mathbf{s}}_k&=F_\omega(\mathbf 0;\mathbf{z}_k^{(0)},\mathbf{c}_k,\mathbf{a}_k),\\
\hat{\mathbf{V}}_k&\sim p_\theta(\mathbf{V}_k\mid \mathbf{c}_k,\mathbf{a}_k,\hat{\mathbf{s}}_k).
\end{aligned}
\end{equation}
The state has no separate noise trajectory. Its estimate can still depend on the video seed through joint attention.

\paragraph{Fixed state conditioning.} Let $\mathbf{u}_k^{(i)}$ denote the target state input at step $i$. With $\sigma_i=5(50-i)/(250-4i)$ for $0\leq i\leq50$, the 50 Euler updates are
\begin{equation}\label{eq:m_steps}
\begin{alignedat}{2}
&\mathbf{u}_k^{(0)}&&=\mathbf0,\quad \mathbf{u}_k^{(i)}=\hat{\mathbf{s}}_k\quad (1\le i<50),\\
&\mathbf{v}_k^{(i)}&&=\mathbf{v}_\theta(\mathbf{z}_k^{(i)},\sigma_i;\mathbf{c}_k,\mathbf{a}_k,\mathbf{u}_k^{(i)}),\\
&\mathbf{z}_k^{(i+1)}&&=\mathbf{z}_k^{(i)}+(\sigma_{i+1}-\sigma_i)\mathbf{v}_k^{(i)} .
\end{alignedat}
\end{equation}
The state input remains fixed after step 0. Intermediate features still interact through Eq.~\eqref{eq:m_gate}, but partially denoised frames cannot overwrite $\hat{\mathbf{s}}_k$. We decode $\hat{\mathbf{z}}_k=\mathbf{z}_k^{(50)}$ to obtain $\hat{\mathbf{V}}_k$.

\paragraph{Cross-window feedback.} We initialize the context with $\mathbf{I}_0$ and an empty state. Thereafter, $[T]$ selects the final latent time step of each stream:
\begin{equation}\label{eq:m_context}
\mathbf{c}_1=(\mathcal{E}(\mathbf{I}_0),\varnothing),\quad
\mathbf{c}_{k+1}=(\hat{\mathbf{z}}_k[T],\hat{\mathbf{s}}_k[T]).
\end{equation}
The next state prediction can use visual changes absent from the previous state without receiving further recorded frames. Algorithm~1 summarizes the rollout.
\par\smallskip
\noindent\begin{minipage}{\linewidth}\small
\hrule\smallskip
\textbf{Algorithm 1. Window-wise inference in \sys{SurgDuo}}\par
\textit{Input:} $\mathbf{I}_0$, $\mathbf{a}_{1:N}$, $F_\omega$, $\mathbf{v}_\theta$, encoder $\mathcal{E}$ and decoder $\mathcal{E}^{-1}$.\par
1.\quad Set $\mathbf{c}_1=(\mathcal{E}(\mathbf{I}_0),\varnothing)$.\par
2.\quad \textbf{For} $k=1,\ldots,N$ \textbf{do}\par
3.\quad\quad Draw $\mathbf{z}_k^{(0)}\sim\mathcal N(0,\mathbf{I})$ and set $\mathbf{u}_k^{(0)}=\mathbf0$.\par
4.\quad\quad Compute $(\hat{\mathbf{s}}_k,\mathbf{v}_k^{(0)})$ in one coupled pass.\par
5.\quad\quad Update $\mathbf{z}_k^{(1)}$ by Eq.~\eqref{eq:m_steps} with $i=0$.\par
6.\quad\quad \textbf{For} $i=1,\ldots,49$ \textbf{do}\par
7.\quad\quad\quad Apply Eq.~\eqref{eq:m_steps} with $\mathbf{u}_k^{(i)}=\hat{\mathbf{s}}_k$.\par
8.\quad\quad \textbf{End for}\par
9.\quad\quad Decode $\hat{\mathbf{V}}_k=\mathcal{E}^{-1}(\mathbf{z}_k^{(50)})$.\par
10.\quad\quad Set $\mathbf{c}_{k+1}=(\mathbf{z}_k^{(50)}[T],\hat{\mathbf{s}}_k[T])$.\par
11.\quad \textbf{End for}\par
12.\quad \textbf{Return} $\hat{\mathbf{s}}_{1:N},\hat{\mathbf{V}}_{1:N}$.\par
\smallskip\hrule
\end{minipage}\par\smallskip

\subsection{Training objectives and state rollouts}
\label{sec:training}
The context in Eq.~\eqref{eq:m_context} contains the model's own predictions. Training exclusively on ground-truth contexts would expose the model to a different input distribution at test time~\cite{ning2023}. We therefore combine single-window supervision with state rollouts.

\paragraph{Single-window training.} We draw $\chi\sim\mathrm{Bernoulli}(0.5)$ per sample (Fig.~\ref{fig:overview}e). For $\chi=0$, the state input is blank and $F_\omega$ learns to regress $\mathbf{s}^\star_k$. For $\chi=1$, we supply $\mathbf{s}^\star_k$ as the condition and disable direct state supervision. Both modes use the flow-matching loss in Eq.~\eqref{eq:m_backbone}. At inference, the state predicted at step 0 replaces the ground-truth condition.

\paragraph{State supervision.} For a tensor $R$, let $\|R\|_w^2$ denote the mean of $w_u R_{u,d}^2$ over target grid locations $u$ and channels $d$. We supervise the explicit and hidden components separately. For a regression sample, the per-sample loss is
\begin{equation}\label{eq:m_stateloss}
\begin{aligned}
\mathcal L_{\rm state}
 &=\sum_{b\in\{e,h\}}\lambda_b
 \|\hat{\mathbf{s}}_k^b-\mathbf{s}_k^{\star b}\|_{w^b}^2,\\
 w^b_u&=\frac{1+\alpha_b m_u}
 {\operatorname{mean}_{u'}(1+\alpha_b m_{u'})}.
\end{aligned}
\end{equation}
Here $e$ denotes masks and depth, and $h$ denotes the hidden features. For the coupled training pass, $\hat{\mathbf{s}}_k=F_\omega(\mathbf0;\mathbf{z}_\sigma,\mathbf{c}_k,\mathbf{a}_k)$. The binary map $m$ marks instrument cells in the context or target, dilated by one spatial cell. The weights have unit mean per sample. Here $\lambda_b$ controls component weighting and $\alpha_b$ denotes the local increment before normalization. The same spatial weights apply to masks and depth.

\paragraph{State-only rollouts.} To train the transition to use the action sequence even when visual feedback is unavailable, we temporarily disable the state stream's access to video features. For half of the samples, we first predict the context over windows $k-2$ and $k-1$ without backpropagating through either. Only $k-2$ reads video features. We denote the same predictor with video access disabled by $F_\omega^{\rm state}$:
\begin{equation}\label{eq:m_roll}
\hat{\mathbf{s}}_j=F_\omega^{\rm state}(\mathbf0;\hat{\mathbf{s}}_{j-1}[T],\mathbf{a}_j).
\end{equation}
For a five-window regression sequence, this recurrence runs from $j=k-1$ to $k+2$. Gradients from the two future windows propagate through $\hat{\mathbf{s}}_k$. We supervise their explicit components using the corresponding spatial weights:
\begin{equation}\label{eq:m_rollloss}
\mathcal L_{\rm roll}=\frac12\sum_{j=k+1}^{k+2}
\|\hat{\mathbf{s}}_j^e-\mathbf{s}_j^{\star e}\|_{w_j^e}^2 .
\end{equation}

\paragraph{Rollout eligibility.} We apply the auxiliary loss to regression samples with valid future targets and retained action inputs. Among these samples, we set $r=1$ if the state stream has no access to video at $k$ or if $\sigma\geq0.9$, and $r=0$ otherwise. The high-noise condition allows a single-window estimate to initialize the two future steps even without preceding rollout windows. All ineligible samples have $r=0$.

\paragraph{Joint objective.} Let $\theta=\theta_0+\Delta\theta$, where $\theta_0$ contains the pretrained video weights. Writing $\kappa=\Pr(\chi=0)=0.5$ and absorbing fixed loss scaling into $\lambda_b$ and $\lambda_{\rm roll}$, we optimize
\begin{equation}\label{eq:m_regress}
\min_{\Delta\theta,\omega}\;\mathbb E\Big[\mathcal L_{\rm FM}+\frac{1-\chi}{\kappa}\mathcal L_{\rm state}
 +\lambda_{\rm roll}\frac{r}{\kappa}\mathcal L_{\rm roll}\Big].
\end{equation}
The expectation is over training examples, noise and conditioning choices. We normalize the state losses by the expected fraction of regression samples. Thus $1/\kappa=2$ compensates for disabling state regression on examples conditioned on the ground-truth state. We optimize all state-stream parameters. For the video backbone, we use rank-64 low-rank adaptation and train the action adapters, patch embedding and output layer in full (Tab.~\ref{tab:hparams}).

The auxiliary rollouts use only the state stream to learn transitions from predicted contexts. At inference, both streams are active, and the last generated video latent again contributes to every subsequent state prediction through Eq.~\eqref{eq:m_context}.
\section{Experiments}
\label{sec:exp}

We evaluate \sys{SurgDuo} through six research questions (RQs). RQ1 assesses its overall performance against existing world models. RQ2 to RQ4 investigate the three problems of Sec.~\ref{sec:intro}: modeling the dynamics separately from appearance, the information in the scene state, and the consistency between the predicted state and the generated video. RQ5 and RQ6 examine controllability and cross-platform generalization. Icons mark which part of Fig.~\ref{fig:overview} each question, figure and table probes: \spV~video space, \spB~coupling and \spS~state space.

\begin{table*}[t]
\centering
\caption{\protect\sptagV\textbf{Comparison with existing world models on in-domain (a) and out-of-domain (b) datasets.} }
\label{tab:main}
\footnotesize
\setlength{\tabcolsep}{0pt}
\renewcommand{\arraystretch}{1.14}
\newcommand{\hd}[1]{{\fontsize{6.4}{7.5}\selectfont #1}}\newcommand{\hs}[1]{{\fontsize{5.9}{7}\selectfont\itshape #1}}
\newcolumntype{C}[1]{>{\centering\arraybackslash}p{#1\linewidth}}
\begin{tabular}{@{}p{0.170\linewidth} C{.099}C{.090}C{.090}C{.087} C{.087}C{.103} C{.093}C{.091}C{.090}@{}}
\toprule
\multirow{2}{*}[-1pt]{\shortstack[l]{\textbf{(a) In-domain}\\[1.5pt]\hs{Versius-500, four clinical procedures}}} & \multicolumn{4}{c}{Instruments} & \multicolumn{2}{c}{Tissue} & \multicolumn{3}{c}{Visual fidelity} \\
\cmidrule(lr){2-5}\cmidrule(lr){6-7}\cmidrule(l){8-10}
 & GATC\,\up & TCD\,\dn & ADE\,\dn & AJ$_\text{inst}$\,\up & AJ$_\text{tissue}$\,\up & PSNR$_\text{r}$\,\up & LPIPS\,\dn & SSIM\,\up & PSNR\,\up \\
\midrule
\bandrow{10}{Public robot world models}
Ctrl-World~\cite{ctrlworld}$^\dagger$ & 0.310\sd{.006} & 45.1\sd{5.5} & 19.0\sd{1.4} & 13.2\sd{0.6} & 20.4\sd{1.5} & 16.77\sd{0.13} & 0.352\sd{.008} & 0.351\sd{.004} & 16.36\sd{0.26} \\
IRASim~\cite{irasim}$^\dagger$ & 0.295\sd{.014} & 65.1\sd{6.2} & 16.1\sd{2.7} & 8.7\sd{0.8} & 20.1\sd{0.8} & 15.20\sd{0.25} & 0.399\sd{.003} & 0.254\sd{.012} & 14.94\sd{0.12} \\
\bandrow{10}{Public surgical world models}
CHSS~\cite{chss} & 0.462\sd{.009} & 31.9\sd{4.8} & 13.6\sd{0.8} & 20.9\sd{0.5} & 34.9\sd{1.6} & 17.51\sd{0.20} & 0.272\sd{.004} & 0.391\sd{.009} & 17.31\sd{0.19} \\
Cosmos3-H-Nano~\cite{cosmos3nano} & 0.483\sd{.037} & 27.9\sd{3.1} & 12.1\sd{0.8} & 20.5\sd{0.9} & 33.8\sd{2.6} & 17.56\sd{0.19} & 0.286\sd{.012} & 0.370\sd{.006} & 17.11\sd{0.28} \\
Cosmos3-H-Dreams~\cite{cosmos3hdreams} & 0.463\sd{.005} & 25.3\sd{3.8} & \hlsecond{11.1\sd{0.5}} & \hlsecond{24.2\sd{0.4}} & 38.5\sd{0.2} & 18.15\sd{0.06} & 0.270\sd{.003} & \hlsecond{0.430\sd{.002}} & 17.78\sd{0.09} \\
\bandrow{10}{Same backbone}
Wan2.2 baseline& 0.480\sd{.008} & 29.7\sd{1.2} & 13.4\sd{0.4} & 20.8\sd{0.5} & 34.1\sd{0.9} & 17.80\sd{0.11} & 0.271\sd{.002} & 0.400\sd{.004} & 17.67\sd{0.06} \\
SurgDuo (one-way)$^\ast$ & \hlsecond{0.510\sd{.004}} & \hlsecond{22.2\sd{1.4}} & 11.7\sd{0.3} & 23.8\sd{0.2} & \hlsecond{40.0\sd{0.4}} & \hlsecond{18.35\sd{0.05}} & \hlsecond{0.254\sd{.001}} & 0.426\sd{.002} & \hlsecond{18.22\sd{0.05}} \\
\textbf{\sys{SurgDuo}{} (Ours)} & \hlbest{0.546\sd{.003}} & \hlbest{18.8\sd{2.2}} & \hlbest{10.8\sd{0.3}} & \hlbest{26.2\sd{0.4}} & \hlbest{42.7\sd{0.3}} & \hlbest{18.58\sd{0.05}} & \hlbest{0.236\sd{.001}} & \hlbest{0.442\sd{.001}} & \hlbest{18.49\sd{0.02}} \\
\bottomrule
\end{tabular}

\vspace{5pt}
\begin{tabular}{@{}p{0.158\linewidth}@{\hspace{.0040\linewidth}}C{.0490}C{.0515}C{.0490}@{\hspace{.0040\linewidth}}C{.0490}C{.0515}C{.0490}@{\hspace{.0040\linewidth}}C{.0490}C{.0515}C{.0490}@{\hspace{.0040\linewidth}}C{.0490}C{.0515}C{.0490}@{\hspace{.0040\linewidth}}C{.0720}C{.0750}C{.0720}@{}}
\toprule
 & \multicolumn{3}{c}{CRCD} & \multicolumn{3}{c}{NephFat} & \multicolumn{3}{c}{\'Obuda} & \multicolumn{3}{c}{TUD} & \multicolumn{3}{c}{\multirow{2}{*}{\textbf{Average}}} \\[-2pt]
 & \multicolumn{3}{c}{\hs{dVRK Classic, cholecystectomy}} & \multicolumn{3}{c}{\hs{dVRK-Si, kidney fat}} & \multicolumn{3}{c}{\hs{dVRK Classic, pork shoulder}} & \multicolumn{3}{c}{\hs{UR5e, in vivo porcine}} & \multicolumn{3}{c}{} \\
\cmidrule(lr){2-4}\cmidrule(lr){5-7}\cmidrule(lr){8-10}\cmidrule(lr){11-13}\cmidrule(l){14-16}
\textbf{(b) Out-of-domain} & \hd{GATC\up} & \hd{PSNR$_\text{r}$\up} & \hd{LPIPS\dn} & \hd{GATC\up} & \hd{PSNR$_\text{r}$\up} & \hd{LPIPS\dn} & \hd{GATC\up} & \hd{PSNR$_\text{r}$\up} & \hd{LPIPS\dn} & \hd{GATC\up} & \hd{PSNR$_\text{r}$\up} & \hd{LPIPS\dn} & \hd{GATC\up} & \hd{PSNR$_\text{r}$\up} & \hd{LPIPS\dn} \\
\midrule
\bandrow{16}{Public robot world models}
Ctrl-World~\cite{ctrlworld}$^\dagger$ & 0.140 & 13.76 & 0.535 & 0.211 & 16.18 & 0.376 & 0.198 & 14.98 & 0.550 & 0.137 & 19.73 & 0.373 & 0.172\sd{.020} & 16.16\sd{0.46} & 0.459\sd{.021} \\
IRASim~\cite{irasim}$^\dagger$ & 0.194 & 12.18 & 0.602 & 0.149 & 9.99 & 0.666 & 0.320 & 15.37 & 0.451 & 0.175 & \hlbest{21.37} & 0.306 & 0.210\sd{.008} & 14.73\sd{0.30} & 0.506\sd{.013} \\
\bandrow{16}{Public surgical world models}
CHSS~\cite{chss} & 0.436 & 15.13 & 0.334 & \hlbest{0.652} & \hlsecond{20.88} & \hlbest{0.137} & \hlsecond{0.341} & \hlsecond{15.50} & \hlsecond{0.405} & 0.182 & \hlsecond{20.83} & \hlsecond{0.282} & \hlsecond{0.402\sd{.007}} & \hlsecond{18.08\sd{0.36}} & \hlsecond{0.289\sd{.006}} \\
Cosmos3-H-Nano~\cite{cosmos3nano} & 0.339 & \hlsecond{16.43} & 0.434 & \seen{0.795} & \seen{23.64} & \seen{0.098} & \seen{0.576} & \seen{18.85} & \seen{0.290} & \seen{0.245} & \seen{24.08} & \seen{0.323} & \seen{0.489\sd{.006}} & \seen{20.75\sd{0.12}} & \seen{0.286\sd{.003}} \\
Cosmos3-H-Dreams~\cite{cosmos3hdreams} & \hlbest{0.511} & 16.25 & \hlbest{0.297} & \seen{0.745} & \seen{23.79} & \seen{0.083} & \seen{0.511} & \seen{18.39} & \seen{0.296} & \seen{0.210} & \seen{24.04} & \seen{0.302} & \seen{0.494\sd{.005}} & \seen{20.62\sd{0.02}} & \seen{0.244\sd{.000}} \\
\bandrow{16}{Same backbone}
Wan2.2 baseline& 0.320 & 15.69 & 0.405 & 0.364 & 17.18 & 0.316 & 0.336 & 15.47 & 0.450 & \hlsecond{0.221} & 19.63 & 0.296 & 0.310\sd{.009} & 16.99\sd{0.06} & 0.367\sd{.004} \\
\textbf{\sys{SurgDuo}{} (Ours)} & \hlsecond{0.460} & \hlbest{16.75} & \hlsecond{0.314} & \hlsecond{0.580} & \hlbest{21.03} & \hlsecond{0.149} & \hlbest{0.357} & \hlbest{15.97} & \hlbest{0.378} & \hlbest{0.254} & 20.51 & \hlbest{0.258} & \hlbest{0.413\sd{.006}} & \hlbest{18.57\sd{0.06}} & \hlbest{0.275\sd{.001}} \\
\addlinespace[1pt]\textit{SurgDuo vs.\ baseline} & \hd{\dgood{$+$0.140}} & \hd{\dgood{$+$1.06}} & \hd{\dgood{$-$0.091}} & \hd{\dgood{$+$0.216}} & \hd{\dgood{$+$3.85}} & \hd{\dgood{$-$0.167}} & \hd{\dgood{$+$0.022}} & \hd{\dgood{$+$0.50}} & \hd{\dgood{$-$0.072}} & \hd{\dgood{$+$0.033}} & \hd{\dgood{$+$0.88}} & \hd{\dgood{$-$0.038}} & \hd{\dgood{$+$0.103}} & \hd{\dgood{$+$1.57}} & \hd{\dgood{$-$0.092}} \\
\bottomrule
\end{tabular}

\vspace{3pt}
\begin{minipage}{\linewidth}\scriptsize
\textpm: standard deviation over four sampling seeds. \colorbox{bestbg}{\textbf{Best}} and \colorbox{secondbg}{second best} per column. \dgood{Green}: better than the baseline. \colorbox{seenbg}{Gray}: trained on that dataset (Average: on three of the four), not ranked. $^\dagger$Retrained by us on Versius. $^\ast$Without feedback from the video to the state; starts from the ground-truth masks and depth of the initial frame.
\end{minipage}

\end{table*}

\subsection{Experimental setup}
\label{sec:exp_setup}
\paragraph{Datasets.}
We use five datasets from \href{https://huggingface.co/datasets/nvidia/PhysicalAI-Robotics-Open-H-Embodiment}{Open-H}~\cite{openh} for training and evaluation.
\emph{In-domain: Versius-500.} This dataset contains clinical recordings of the Versius robot of CMR Surgical. The video backbone is pretrained on 27,142 of its episodes (448\,h). \sys{SurgDuo}{} (\emph{Ours}) and the baseline are subsequently trained on the same 1,914 episodes (31\,h), excluding all test surgeries. The clinical test set~\cite{cosmos3nano} comprises 64 clips of 7.2\,s from 30 surgeries, covering prostatectomy (22 clips), hysterectomy (17), inguinal hernia repair (16) and cholecystectomy (9). The split follows the public benchmark, and no test clip overlaps with the training data (App.~\ref{app_eval}).
\emph{Out-of-domain: cross-platform datasets.} We evaluate cross-platform generalization on CRCD~\cite{crcd}, NephFat, \'Obuda and TUD, with 24 clips per dataset (96 in total), without further model updates.

\paragraph{Compared methods.}
We compare \sys{SurgDuo} with six baselines from three categories.
\emph{Surgical world models.} We evaluate \sys{Cosmos-H-Surgical-Simulator} (\sys{CHSS})~\cite{chss}, built on \sys{Cosmos-Predict2.5-2B}, \sys{Cosmos3-H-Embodied-Nano} (\sys{Cosmos3-H-Nano}, 16B parameters)~\cite{cosmos3nano}, and its distilled variant \sys{Cosmos3-H-Dreams} (15B)~\cite{cosmos3hdreams} using their released checkpoints and native sampling configurations.
\emph{General-purpose robotic world models.} We retrain \sys{Ctrl-World}~\cite{ctrlworld} and \sys{IRASim}~\cite{irasim} on 26,434 Versius episodes of 60\,s with recorded console actions for 10,000 steps using a batch size of 64.
\emph{Matched video backbone.} We use \sys{Wan2.2-TI2V-5B}~\cite{wan} without the state world model as the primary baseline (\emph{Wan2.2 baseline}). It shares the initialization, training data, update schedule and sampling seeds with \sys{SurgDuo}.
As controls, a \emph{parameter-matched baseline} keeps both streams without a state, a \emph{one-way variant} gives the state world model no visual feedback, as in cascaded methods (Sec.~\ref{sec:related}), and an \emph{explicit-only variant} has masks and depth alone as its state (App.~\ref{app_impl}).

\paragraph{Implementation details.}
\emph{Training}: starting from the backbone checkpoint, both streams of \sys{SurgDuo} are trained jointly for 4,000 steps using AdamW with a global batch size of 64. \sys{SurgDuo} and its variants are trained on four NVIDIA H200. The state world model is trained in full, the video world model through low-rank updates of rank 64 and a few trainable layers (Tab.~\ref{tab:hparams}).
\emph{Inference}: given the initial frame and the recorded actions, every model generates 7.2\,s of video. \sys{SurgDuo} predicts six consecutive windows of 1.2\,s at 10\,Hz and $288{\times}512$, with 50 denoising steps per window. For the out-of-domain datasets, a time offset and a rotation, fitted on separate clips, map the actions to the Versius convention (App.~\ref{app_eval}).

\paragraph{Statistical analysis.}
Unless stated otherwise, all results are on the clinical test set of Versius-500. We report means over four sampling seeds and compare models clip by clip. Brackets give 95\% confidence intervals from 10,000 bootstrap samples of whole surgeries, each with all its clips. For the TCD, we take the difference of the medians over the clips within each seed and average it over the seeds (App.~\ref{app_eval}).

\begin{figure*}[t]
\centering\figheadV{RQ1} %
\includegraphics[width=\textwidth]{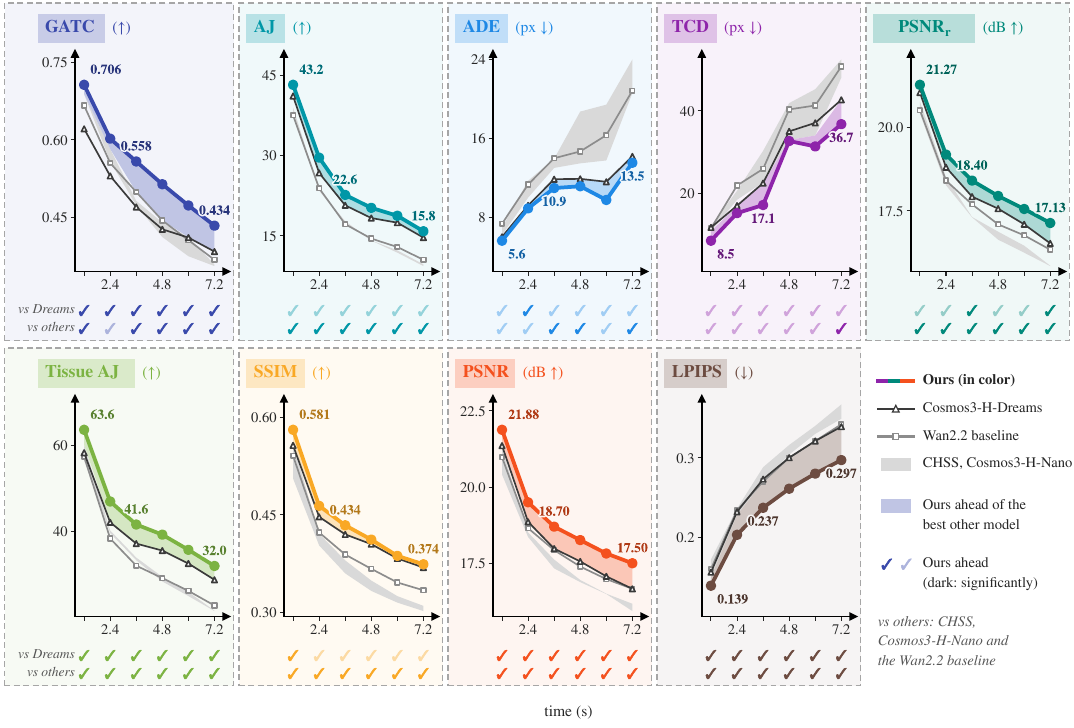} %
\caption{\textbf{Ours leads in every window of the rollout on Versius-500.} Gray band: \sys{CHSS} and \sys{Cosmos3-H-Nano}; shaded area: gap between Ours and the best other model. Ticks: Ours ahead of \sys{Cosmos3-H-Dreams} (upper row) and of the other three models (lower row), dark if significant.}
\label{fig:exp_windows}
\end{figure*}

\subsection{Evaluation metrics}
\label{sec:bench}
Existing evaluations of world models rely on human or model judgments~\cite{videophy,worldexam,dreamtrue,mirabench,cosmoshsurgical}, simulators~\cite{worldsimprobe,worldecho}, physical laws~\cite{physicslaw} or recorded outcomes~\cite{worldoracle}. In surgery, the evaluation of world models has moved toward instrument motion in the image~\cite{surgvista,kvlr,surgwmbench} and counterfactual actions~\cite{safe}, and surgical video analysis toward tissue tension~\cite{surgtension}. We compare each generated clip with the recording of the same actions and assess the response to actions through controlled interventions.

\paragraph{Instrument accuracy.}
Following~\cite{chss,cosmos3nano}, we report tool centroid distance (TCD) and ground-truth anchored tool consistency (GATC). TCD measures the localization error of the instruments, as the median over the clips, and assigns a missing instrument half the frame diagonal. GATC measures the visual agreement inside the ground-truth instrument region and decreases with blur. We also compute the average displacement error (ADE)~\cite{surgwmbench} and the average Jaccard (AJ$_\text{inst}$, 0 to 100)~\cite{tapvid,surgvista} of tracked instrument points~\cite{cotracker3}.

\paragraph{Tissue motion and visual fidelity.}
For the tissue, we compute the PSNR in a band 8 to 40\,px around the ground-truth instruments (PSNR$_\text{r}$, r for ring), the AJ of tracked tissue points (AJ$_\text{tissue}$) and their position accuracy~\cite{tapvid}, the share of points within 8\,px of their ground-truth positions. Whole-frame quality is measured by the peak signal-to-noise ratio (PSNR), structural similarity (SSIM)~\cite{ssim} and learned perceptual image patch similarity (LPIPS)~\cite{lpips}. Tab.~\ref{tab:main}a reports all nine metrics. The ablations report five of them: TCD and GATC for the instruments, AJ$_\text{tissue}$ and PSNR$_\text{r}$ for the tissue, and LPIPS for visual fidelity. For the out-of-domain datasets, Tab.~\ref{tab:main}b gives GATC, PSNR$_\text{r}$ and LPIPS, Tab.~\ref{tab:horizons} tissue AJ and Tab.~\ref{zs_horizons} the TCD.

\paragraph{State error, video error and consistency.}
Because part of the state is explicit, an error in the video can be traced to its source. As in~\cite{controlnetpp}, we also segment the instruments in the generated frames~\cite{surgicalsam31} and define
\begin{equation}
E^{k}_{\mathrm{state}}=d\big(\hat{\mathbf{s}}_k,\,\mathbf{s}^\star_k\big),\qquad E^{k}_{\mathrm{video}}=d\big(S(\hat{\mathbf{V}}_k),\,\mathbf{s}^\star_k\big),
\label{eq:m_errors}
\end{equation}
where $d$ is a distance between the instrument masks of two states: one minus their intersection over union (IoU), or the distance between the centroids of an instrument. Under the ground-truth state, the state error is zero, and the remaining video error comes from the video world model alone. For consistency, we report the instrument IoU between the predicted state and the generated video (App.~\ref{app_eval}).

\vspace{-5pt}
\subsection{RQ1. Overall performance}
\label{sec:exp_bench}\label{sec:exp_tissue}
\begin{figure*}[t]
\centering\figheadV{RQ1}
\includegraphics[width=\textwidth]{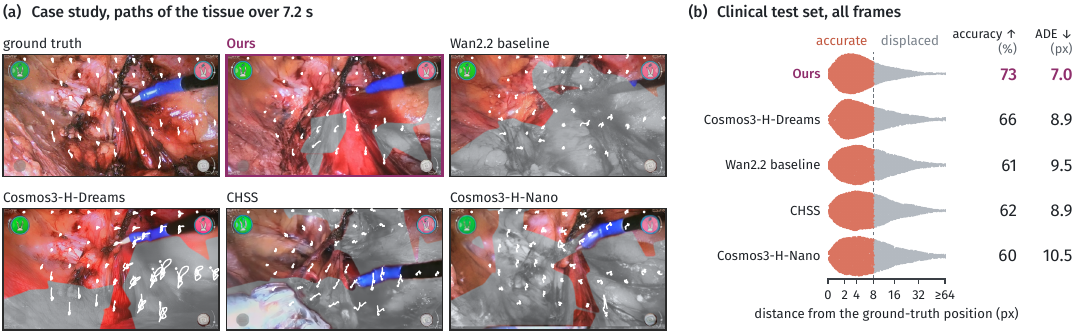}
\caption{\textbf{The tissue is more accurate with Ours.} (a)~Case study. Tissue within 8\,px of the ground truth on average keeps its colors; displaced tissue is gray. White lines: paths of the tracked points. (b)~All clips. Accuracy: share of points within 8\,px of the ground truth; ADE: mean distance from it.}
\label{fig:tissue}
\end{figure*}

\rqask{How accurately does \sys{SurgDuo} predict instrument motion, tissue responses and visual appearance compared with existing world models?}

\paragraph{Comparison with existing world models.}
\sys{SurgDuo} achieves the best performance across all nine metrics on the clinical test set (Tab.~\ref{tab:main}a). Compared with the baseline, it improves GATC by 14\%, from 0.480 to 0.546, and tissue AJ by 25\%, from 34.1 to 42.7, and lowers LPIPS by 13\%, from 0.271 to 0.236. The median TCD decreases by 37\%, from 29.7 to 18.8\,px ($-10.9$\,px $[-15.7, -1.9]$), and PSNR improves by 0.82\,dB.
Among the public surgical world models, \sys{Cosmos3-H-Nano} achieves the highest GATC (0.483), and \sys{Cosmos3-H-Dreams} the highest tissue AJ (38.5) and the lowest LPIPS (0.270). \sys{SurgDuo} improves significantly on each of these results. Figs.~\ref{fig:teaser}g and~\ref{fig:xtslice} illustrate the reduction in instrument displacement and disappearance.

\paragraph{Performance across horizons and procedures.}
\sys{SurgDuo} maintains its lead across all six prediction windows (Fig.~\ref{fig:exp_windows}). Relative to the baseline, it improves GATC on 60 of 64 clips and PSNR on 61 (Fig.~\ref{fig:perclip}), with consistent gains across all four procedures (Tab.~\ref{tab:perproc}).

\paragraph{Tissue motion prediction.}
The gain in tissue AJ of 8.6 [7.1, 10.0] comes with a higher position accuracy of the tissue, from 61\% to 73\%, against at most 66\% for the public models (Fig.~\ref{fig:tissue}). The mean position error decreases from 9.5 to 7.0\,px. Across 21 grasping-and-pulling events, the displacement error of the pulled tissue decreases from 13.9 to 11.6\,px (Tab.~\ref{tab:conseq}). \sys{SurgDuo} thus predicts both the instruments and the response of the surrounding tissue more accurately.

\subsection{RQ2. Separating dynamics from appearance}
\label{sec:exp_commit}
\rqask{Does separating deterministic state prediction from stochastic video generation improve motion accuracy while preserving visual fidelity?}

\paragraph{Effect of architectural decoupling.}
We first examine whether the observed gains arise from increased model capacity. Retaining both streams while removing the state yields nearly the same TCD and PSNR as the baseline (30.0 against 29.7\,px and 17.66 against 17.67\,dB, App.~\ref{app_impl}).
We further compare two single-stream alternatives that incorporate the state through an auxiliary prediction head or additional channels denoised with the video. Under the same shortened training schedule, both increase the TCD from 30.7 to 34.0\,px (Tab.~\ref{tab:ablation}a). Predicting masks and depth in a separate stream instead reduces the TCD from 29.7 to 22.0\,px (Fig.~\ref{fig:parts}). The improvement thus comes from modeling the dynamics separately from the appearance, not from additional capacity or from state prediction as such.

\begin{table}[!t]\centering
\caption{\protect\sptagB\textbf{The state needs its own stream (a) and feedback from the video (b)}.}
\label{tab:ablation}
\footnotesize\setlength{\tabcolsep}{0pt}\renewcommand{\arraystretch}{1.14}
\begin{tabular*}{\linewidth}{@{\extracolsep{\fill}}l cc ccccc@{}}
\toprule
 & {\scriptsize \textcolor{spState}{state}\raisebox{.1ex}{\scalebox{.75}[.9]{$\rightarrow$}}\textcolor{spVideo}{video}} & {\scriptsize \textcolor{spVideo}{video}\raisebox{.1ex}{\scalebox{.75}[.9]{$\rightarrow$}}\textcolor{spState}{state}} & {\scriptsize TCD\,\dn} & {\scriptsize GATC\,\up} & {\scriptsize AJ$_\text{tissue}$\,\up} & {\scriptsize PSNR$_\text{r}$\,\up} & {\scriptsize LPIPS\,\dn} \\ \midrule
\bandrow{8}{(a) Single stream: the state inside the video world model}\addlinespace[1pt]
\multicolumn{3}{@{}l}{w/o state} & 30.7 & 0.487 & 33.1 & 17.68 & 0.269 \\
\multicolumn{3}{@{}l}{State as an auxiliary output} & 34.0 & 0.489 & 35.3 & 17.52 & 0.279 \\
\multicolumn{3}{@{}l}{State as extra video channels} & 34.0 & 0.474 & 34.6 & 17.49 & 0.276 \\
\bandrow{8}{(b) Two streams: directions of the coupling}\addlinespace[1pt]
w/o state & \textcolor{black!35}{\ding{55}} & \textcolor{black!35}{\ding{55}} & 29.7 & 0.480 & 34.1 & 17.80 & 0.271 \\
w/ state & \textcolor{spInk}{\ding{51}} & \textcolor{black!35}{\ding{55}}\rlap{$^\ast$} & 22.4 & 0.519 & 40.4 & 18.35 & 0.248 \\
w/ state & \textcolor{spInk}{\ding{51}} & first window & \hlsecond{20.0} & \hlsecond{0.537} & \hlsecond{42.1} & \hlbest{18.58} & \hlsecond{0.240} \\
\textbf{SurgDuo} & \textcolor{spInk}{\ding{51}} & every window & \hlbest{18.8} & \hlbest{0.546} & \hlbest{42.7} & \hlbest{18.58} & \hlbest{0.236} \\ \bottomrule
\end{tabular*}

\vspace{3pt}
\begin{minipage}{\linewidth}\scriptsize (a)~Retrained from an earlier checkpoint on a shorter schedule. (b)~First row: Wan2.2 baseline; other rows: the same weights. $^\ast$Given the ground-truth masks and depth of the initial frame.\end{minipage}\end{table}

\begin{figure}[!t]
\centering\figheadB{RQ2}
\includegraphics[width=\linewidth]{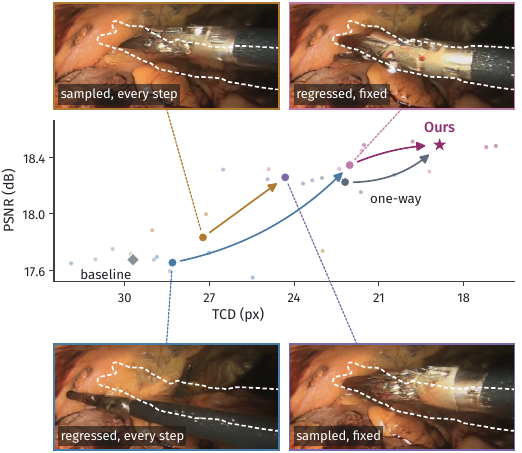}
\caption{\textbf{Regressing the state once and keeping it fixed yields the most accurate video.} Median TCD (right is better) and PSNR of the four options of Sec.~\ref{sec:exp_commit}. Large markers: means over seeds; small dots: single seeds; arrows: from updating to fixing the state, and on to Ours. Frames: case study; dashed: ground-truth instrument.}
\label{fig:ways}
\end{figure}

\paragraph{Deterministic regression versus stochastic sampling.}
We compare regression and sampling of the state, using masks and depth as the scene state. For each, the state is either fixed after the initial prediction or updated at every denoising step (Fig.~\ref{fig:ways}, Tab.~\ref{tab:handover}).
Fixing the initial estimate reduces the TCD from 27.2 to 24.3\,px for sampling and from 28.3 to 22.0\,px for regression. Regression in a single pass, then kept fixed, achieves both the lowest TCD and the highest PSNR (18.34\,dB). Regression at every step performs worse than sampling at every step, so the benefit of regression depends on fixing the state first. At every step, the state world model reads partially denoised frames, so their errors enter the state and return to the video.

\paragraph{Effect of sampling variance.}
When the state is sampled at every step, the squared error of the masks in the first window, 0.477, comprises 0.159 in sampling variance and 0.318 in the error of the mean prediction (App.~\ref{app_method}). Sampling variance therefore accounts for one third of the error, consistent with the analysis in Sec.~\ref{sec:settle}. Together, these results support deterministic state regression followed by stochastic video generation from the fixed state.

\subsection{RQ3. Information in the scene state}
\label{sec:exp_layers}
\begin{figure*}[t]
\centering\figheadS{RQ3}
\includegraphics[width=\textwidth]{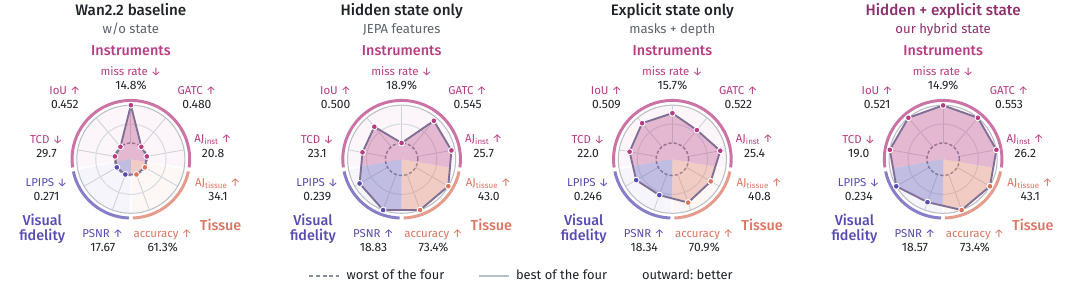}
\caption{\textbf{The explicit state preserves the instruments; the hidden state supports tissue motion and visual fidelity.} Each spoke runs from the worst (dashed ring) to the best (rim) of the four models, all before rollout training. Miss rate: share of the ground-truth instruments absent from the generated frames; accuracy: as in Fig.~\ref{fig:tissue}.}
\label{fig:parts}
\end{figure*}

\rqask{What information does the scene state need to predict instrument motion and tissue responses accurately?}

\paragraph{Complementarity of explicit and hidden states.}
We compare different states before introducing rollout training (Fig.~\ref{fig:parts}). Masks and depth alone reduce the TCD from 29.7 to 22.0\,px and improve tissue AJ from 34.1 to 40.8. The hidden state alone achieves a higher tissue AJ of 43.0 but a TCD of 23.1\,px. Combining both further reduces the TCD to 19.0\,px while maintaining a tissue AJ of 43.1. Explicit geometry and hidden features thus provide complementary information for locating the instruments and predicting tissue motion.

\paragraph{Role of explicit geometry.}
Adding explicit geometry to the hidden state reduces the miss rate of the instruments from 18.9\% to 14.9\% and improves the instrument IoU from 0.500 to 0.521, despite a decrease in PSNR from 18.83 to 18.57\,dB. This discrepancy arises in part because a displaced instrument incurs pixel errors at both its ground-truth and its generated position, whereas a missing one incurs errors only at the former. Explicit geometry therefore preserves the instruments even where whole-frame metrics favor the hidden state alone.

\paragraph{Role of hidden features.}
Following~\cite{martinez}, we replace components of the predicted state with their counterparts extracted from the recordings, keeping the weights fixed (Tab.~\ref{tab:probe}). The TCD decreases from 29.4\,px without the state to 18.8\,px with the predicted state, 5.6\,px with ground-truth geometry and predicted hidden features, and 3.9\,px with the complete ground-truth state. GATC increases from 0.546 to 0.673 with ground-truth geometry. Most of the video error thus originates in the state.
At 7.2\,s, adding ground-truth hidden features to ground-truth geometry improves the position accuracy of the tissue from 61\% to 94\% (App.~\ref{app_parts}). Depth describes the shape of the tissue but not which part of it lies where: when flat tissue slides sideways, its depth map hardly changes, whereas its hidden features move with it. A linear readout from the predicted hidden features explains 38\% of the variance of a low-resolution image, against 8\% for masks and depth (Fig.~\ref{fig:decode}). Hidden features thus retain scene information beyond explicit geometry that contributes to the prediction of tissue motion.

\begin{table}[!t]\centering
\caption{\protect\sptagS\textbf{Encoder of the hidden state}.}
\label{tab:encoder}
\footnotesize\setlength{\tabcolsep}{2pt}\renewcommand{\arraystretch}{1.14}
\begin{tabular*}{\linewidth}{@{\extracolsep{\fill}}l ccccc@{}}
\toprule
Hidden state & TCD\,\dn & GATC\,\up & AJ$_\text{tissue}$\,\up & PSNR$_\text{r}$\,\up & LPIPS\,\dn \\ \midrule
None (explicit state only) & 23.8 & 0.523 & 41.2 & 18.46 & 0.245 \\
\sys{OmniRAS}~\cite{omniras} & \textbf{18.0} & 0.546 & 43.6 & \textbf{18.77} & 0.235 \\
\sys{V-JEPA~2.1}~\cite{vjepa21} & 19.4 & \textbf{0.553} & \textbf{43.8} & 18.75 & \textbf{0.233} \\ \bottomrule
\end{tabular*}
\tabnote{All rows include the explicit state, before rollout training; one sampling seed.}
\end{table}

\paragraph{Choice of the encoder.}
We replace \sys{V-JEPA~2.1} with \sys{OmniRAS}~\cite{omniras}, a \sys{V-JEPA~2.1} encoder pretrained on surgical video, and retrain the model under the same schedule (Tab.~\ref{tab:encoder}). Both encoders improve on the explicit state alone in every column and differ little from each other, with a GATC of 0.553 and 0.546, a tissue AJ of 43.8 and 43.6 and an LPIPS of 0.233 and 0.235 for \sys{V-JEPA~2.1} and \sys{OmniRAS}. The benefit of the hidden state thus does not depend on surgical pretraining of the encoder.

\subsection{RQ4. State-video consistency}
\label{sec:exp_consist}
\rqask{Does bidirectional coupling keep the predicted state and the generated video consistent over the rollout?}

\paragraph{Effect of visual feedback.}
We compare \sys{SurgDuo} with the one-way variant, in which the state world model receives no visual feedback (Tab.~\ref{tab:main}a). \sys{SurgDuo} reduces the TCD from 22.2 to 18.8\,px, improves GATC from 0.510 to 0.546 and increases tissue AJ from 40.0 to 42.7, although the one-way variant starts from ground-truth masks and depth and \sys{SurgDuo} only from the initial frame.
We further vary the visual input to the state world model while keeping the weights fixed (Tab.~\ref{tab:ablation}b). The TCD decreases from 22.4\,px without visual input to 20.0\,px with the initial frame and 18.8\,px with feedback in every window. Relative to the initial frame alone, this feedback reduces the final displacement error by 3.5\,px [1.1, 6.0].

\paragraph{Temporal consistency.}
The instrument IoU between the predicted state and the generated video remains within 0.70 to 0.75 across all six windows and is 0.71 in the last one. In comparison, it decreases to 0.47 with the initial frame alone and to 0.48 in the one-way variant; the mean gain over the latter is 0.139 [0.097, 0.179] (App.~\ref{app_coupling}). Visual feedback thus keeps the predicted state and the generated video consistent throughout the rollout.

\paragraph{Bidirectional feature exchange.}
We replace the features that one stream reads from the other with those of another clip (App.~\ref{app_coupling}). Replacing the video features increases the error of the predicted masks from 0.240 to 0.779. Replacing the state features increases the loss of the video world model from 0.269 to 0.370 at a noise level of 0.95, but by at most about 1\% at noise levels of 0.8 or below. The two directions thus play complementary roles: visual features support the estimate of the state, while state features guide video generation primarily early in denoising.

\subsection{RQ5. Action response and state control}
\label{sec:exp_draws}\label{sec:exp_hidden}
\begin{figure*}[t]
\centering\figheadB{RQ5}
\includegraphics[width=\linewidth]{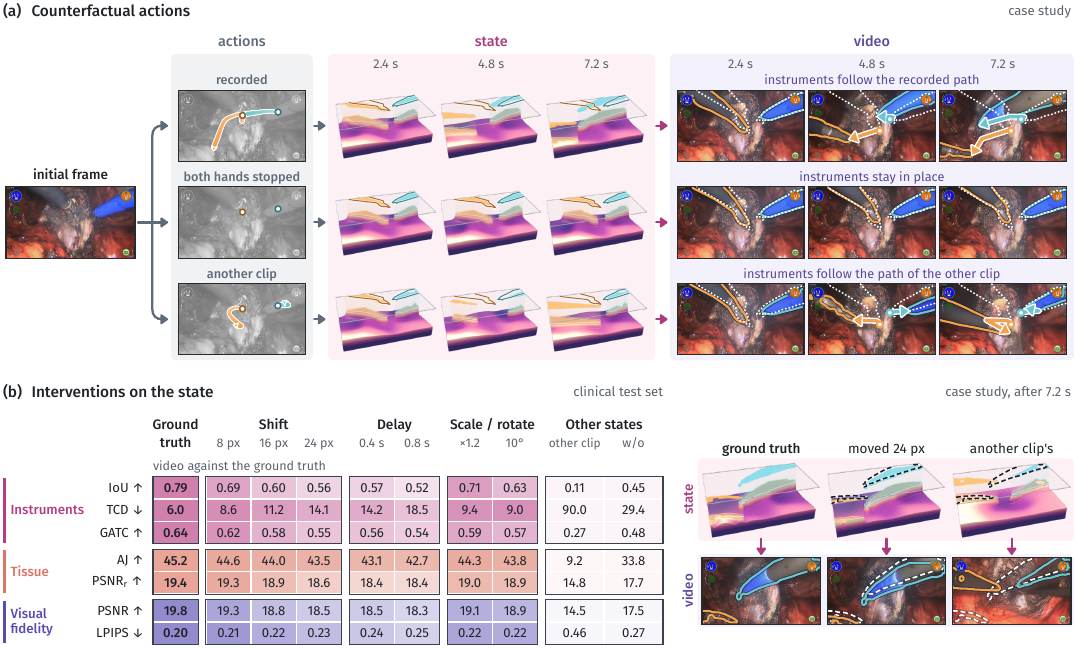}
\caption{\textbf{The state follows the actions, and the generated video follows the state.} (a)~Rollouts from the same initial frame and noise under three action sequences; lines: paths of the hands (left) and of the instrument tips (right). (b)~Videos generated from the ground-truth masks, from the same masks after an intervention, from the state of another clip or without a state (w/o). Darker: better. Dashed: ground truth; colored outlines: masks of the state; thin and dotted outlines: initial positions. Complete results: App.~\ref{app_control}.}
\label{fig:states}\vspace{-9pt}
\end{figure*}

\rqask{Does \sys{SurgDuo} respond to surgical actions, and can the generated video be controlled through the state?}

\paragraph{Action responsiveness.}
Following~\cite{wmeval,whatif,safe,interdyn}, we fix the initial frame and the sampling noise while stopping or replacing the translations of the hands (Figs.~\ref{fig:states}a and~\ref{fig:strobe}). The state IoU against the recording decreases from 0.492 to 0.315 and 0.220, respectively, and the instrument IoU of the generated video from 0.53 to 0.37 and 0.28. Stopping both hands reduces image motion by 36\% and nearby tissue motion on 54 of 59 clips. To separate the two paths by which the actions reach the video, directly and through the state, we give the altered actions only to the state world model, while the video world model still receives the recorded ones. The generated instruments then change almost as much as when both models receive the altered actions (App.~\ref{app_control}). The actions thus control the state, and the state controls the video, in line with the decoupling of dynamics and appearance.

\begin{table}[!t]
\centering
\caption{\protect\sptagS\textbf{With rollout training, the state world model itself predicts the effect of the actions}.}
\label{tab:energy}
\footnotesize
\setlength{\tabcolsep}{2pt}
\renewcommand{\arraystretch}{1.17}
\begin{tabular*}{\linewidth}{@{\extracolsep{\fill}}l cc cc@{}}
\toprule
 & \multicolumn{2}{c}{w/ video input} & \multicolumn{2}{c}{w/o video input} \\
\cmidrule(lr){2-3}\cmidrule(l){4-5}
Rollout training & \textcolor{black!35}{\ding{55}} & \textcolor{spInk}{\ding{51}} (Ours) & \textcolor{black!35}{\ding{55}} & \textcolor{spInk}{\ding{51}} (Ours) \\
\midrule
\bandrow{5}{Response to the actions}\addlinespace[1pt]
Recorded action found (MRR)\,\up & 0.94 & 0.94 & 0.37 & \textbf{0.92} \\
Error rise, wrong action (\%)\,\up & 26.2 & 23.2 & 0.0 & \textbf{13.3} \\
\bandrow{5}{One hand stopped: error rise (\%) on the left\,/\,right instrument}\addlinespace[1pt]
Left hand stopped & 31.7\,/\,0.4 & 28.5\,/\,0.3 & 0.0\,/\,0.0 & \textbf{20.9}\,/\,0.4 \\
Right hand stopped & 1.6\,/\,47.4 & 1.2\,/\,42.7 & 0.0\,/\,0.0 & 0.6\,/\,\textbf{27.0} \\
\bottomrule
\end{tabular*}
\tabnote{Prediction error of the hidden state. MRR: mean reciprocal rank of the recorded action among seven (chance: 0.37). Wrong action: that of another clip. Other models: App.~\ref{app_hidden}.}
\end{table}

\begin{figure*}[t]
\begin{minipage}[t]{0.492\textwidth}\vspace{0pt}
\centering\includegraphics[width=\linewidth]{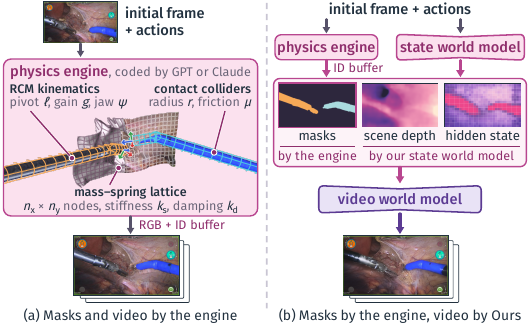}
\caption{\textbf{A physics engine provides the instrument masks, and Ours generates the video.} (a)~The engine, here the one coded by Claude, simulates and renders the scene (RCM: remote center of motion). (b)~Ours takes only the instrument masks from the engine, predicts the rest of the state and generates the video.}
\label{fig:combine}
\end{minipage}\hfill
\begin{minipage}[t]{0.488\textwidth}\vspace{0pt}
\makeatletter\def\@captype{table}\makeatother
\centering
\caption{\protect\sptagB\textbf{The same instrument masks, with the video by the physics engine itself or by SurgDuo.}}
\label{tab:program}
\footnotesize
\setlength{\tabcolsep}{1.5pt}
\renewcommand{\arraystretch}{1.50}
\begin{tabular*}{\linewidth}{@{\extracolsep{\fill}}l ccc c ccc@{}}
\toprule
 & \multicolumn{3}{c}{Instruments} & Tissue & \multicolumn{3}{c}{Visual fidelity} \\
\cmidrule(lr){2-4}\cmidrule(lr){5-5}\cmidrule(l){6-8}
Video & TCD\,\dn & GATC\,\up & PSNR$_\text{inst}$\,\up & PSNR$_\text{r}$\,\up & SSIM\,\up & PSNR\,\up & LPIPS\,\dn \\
\midrule
\bandrow{8}{Masks from the physics engine coded by GPT}
Engine & 24.0 & 0.442 & 14.77 & 18.21 & 0.414 & 17.59 & 0.267 \\
\hspace{2pt}+ SurgDuo & 20.7\,\dgood{$\downarrow$} & 0.537\,\dgood{$\uparrow$} & 15.80\,\dgood{$\uparrow$} & 18.33\,\dgood{$\uparrow$} & \hlsecond{0.439\,\dgood{$\uparrow$}} & 18.23\,\dgood{$\uparrow$} & 0.242\,\dgood{$\downarrow$} \\
\bandrow{8}{Masks from the physics engine coded by Claude}
Engine & 31.1 & 0.515 & 15.30 & 18.30 & 0.430 & 18.04 & \hlsecond{0.238} \\
\hspace{2pt}+ SurgDuo & \hlsecond{19.4\,\dgood{$\downarrow$}} & \hlsecond{0.545\,\dgood{$\uparrow$}} & \hlsecond{15.84\,\dgood{$\uparrow$}} & \hlsecond{18.43\,\dgood{$\uparrow$}} & 0.436\,\dgood{$\uparrow$} & \hlsecond{18.30\,\dgood{$\uparrow$}} & 0.241\,\dbad{$\uparrow$} \\
\bandrow{8}{Masks predicted by SurgDuo}
\textbf{SurgDuo} & \hlbest{18.8} & \hlbest{0.546} & \hlbest{16.10} & \hlbest{18.58} & \hlbest{0.442} & \hlbest{18.49} & \hlbest{0.236} \\
\bottomrule
\end{tabular*}
\tabnote{Arrows: change against the engine's own video, \dgood{better} or \dbad{worse}; significant except for TCD, PSNR$_\text{r}$ and the LPIPS of Claude. PSNR$_\text{inst}$: PSNR on the instruments.}

\end{minipage}
\end{figure*}

\paragraph{Actions in the hidden state.}
The effect of the actions can reach the state in two ways: directly, through the action input of the state world model, or indirectly, through the features of the video world model. With video input, the predicted state responds to the actions with and without rollout training (Tab.~\ref{tab:energy}). When the video features are withheld, the model without rollout training no longer responds: it identifies the recorded action among seven at the level of chance, with a mean reciprocal rank (MRR) of 0.37, and a wrong action does not raise its error. Its response thus comes entirely through the video. With rollout training, the MRR remains at 0.92, and when one hand is stopped, the error rises almost only on the instrument of that hand. The state world model thus predicts the transition from the actions itself, as the decoupling intends, and visual feedback refines this prediction (Sec.~\ref{sec:exp_consist}).
Without video input, rollout training reduces the position error of the instruments after 7.2\,s from 64.4 to 35.3\,px (App.~\ref{app_hidden}). With video input, it reduces their miss rate on the clinical test set from 14.9\% (Fig.~\ref{fig:parts}) to 13.5\%, while the other metrics remain similar (Tab.~\ref{tab:main}a).

\paragraph{State-conditioned control.}
With the actions fixed, replacing the predicted state with that of another clip increases the TCD from 18.8 to 90.0\,px (Tab.~\ref{tab:probe}). Altering the instrument masks~\cite{othello,beyondsurface} produces corresponding changes in the generated motion (Fig.~\ref{fig:states}b). The generated instruments follow about 70\% of translations of 4 to 24\,px; with the masks from 0.8\,s earlier, the IoU with these masks is higher than with the ground truth (0.64 against 0.52, App.~\ref{app_control}). The generated video can thus be controlled through the state.

\paragraph{Masks from physics engines.}
\sys{SurgDuo} also accepts instrument masks from external physics engines without retraining (Fig.~\ref{fig:combine}). As a test, GPT and Claude each wrote an engine~\cite{narcissus,codewm} with parameters fitted on our training recordings (App.~\ref{app_control}); the engine supplies the masks, and our model predicts depth and the hidden state and generates the frames. Compared with the engines' own renderings, \sys{SurgDuo} reduces the TCD from 24.0 to 20.7\,px for GPT and from 31.1 to 19.4\,px for Claude, and raises PSNR by 0.65\,dB [0.35, 0.87] and 0.26\,dB [0.09, 0.39] (Tab.~\ref{tab:program}). The state thus serves as an interface through which progress in simulators can reach the generated video.

\subsection{RQ6. Cross-platform generalization}
\label{sec:exp_zs}
\rqask{Do the gains of \sys{SurgDuo} extend to other robotic platforms and surgical settings without further training?}

\paragraph{Cross-platform performance.}
Averaged over the four out-of-domain datasets, \sys{SurgDuo} raises GATC from 0.310 to 0.413 and PSNR$_\text{r}$ from 16.99 to 18.57\,dB and lowers LPIPS from 0.367 to 0.275 relative to the baseline; all three improve on each of the four datasets (Tab.~\ref{tab:main}b). Tissue AJ nearly doubles, from 19.4 to 37.3 (Tab.~\ref{tab:horizons}). The median TCD decreases by 41\%, from 53.9 to 31.8\,px, and falls on each dataset as well (Tab.~\ref{zs_horizons}). Of the models that have not been trained on these datasets, \sys{SurgDuo} has the best average on all three metrics of Tab.~\ref{tab:main}b. All three public surgical models saw recordings of the da Vinci Research Kit during training, whereas \sys{SurgDuo} is trained on the Versius alone.

\begin{table}[!t]\centering
\caption{\protect\sptagV\textbf{Out-of-domain average at two horizons}.}
\label{tab:horizons}
\footnotesize\setlength{\tabcolsep}{0pt}\renewcommand{\arraystretch}{1.10}
\begin{tabular*}{\linewidth}{@{\extracolsep{\fill}}l cccc@{}}
\toprule
 & GATC\,\up & AJ$_\text{tissue}$\,\up & PSNR$_\text{r}$\,\up & LPIPS\,\dn \\ \midrule
\bandrow{5}{1.2\,s}
Ctrl-World$^\dagger$ & 0.431\sd{.021} & 29.6\sd{3.0} & 19.42\sd{0.73} & 0.278\sd{.018} \\
IRASim$^\dagger$ & 0.396\sd{.039} & 32.9\sd{1.4} & 17.28\sd{0.55} & 0.373\sd{.022} \\
CHSS & \hlsecond{0.627\sd{.009}} & \hlsecond{60.7\sd{2.0}} & \hlsecond{21.65\sd{0.16}} & \hlsecond{0.164\sd{.005}} \\
Cosmos3-H-Nano & \seen{0.637\sd{.007}} & \seen{54.9\sd{1.0}} & \seen{22.61\sd{0.17}} & \seen{0.200\sd{.007}} \\
Cosmos3-H-Dreams & \seen{0.609\sd{.007}} & \seen{63.4\sd{0.8}} & \seen{23.30\sd{0.07}} & \seen{0.154\sd{.001}} \\
Wan2.2 baseline& 0.550\sd{.004} & 45.6\sd{1.1} & 20.84\sd{0.12} & 0.193\sd{.005} \\
\textbf{\sys{SurgDuo}{} (Ours)} & \hlbest{0.636\sd{.005}} & \hlbest{63.2\sd{0.5}} & \hlbest{22.53\sd{0.06}} & \hlbest{0.141\sd{.000}} \\
\textit{SurgDuo vs.\ baseline} & \dgood{$+$0.085} & \dgood{$+$17.6} & \dgood{$+$1.69} & \dgood{$-$0.052} \\
\bandrow{5}{7.2\,s}
Ctrl-World$^\dagger$ & 0.172\sd{.020} & 10.5\sd{1.5} & 16.16\sd{0.46} & 0.459\sd{.021} \\
IRASim$^\dagger$ & 0.210\sd{.008} & 16.3\sd{0.9} & 14.73\sd{0.30} & 0.506\sd{.013} \\
CHSS & \hlsecond{0.402\sd{.007}} & \hlsecond{35.6\sd{1.4}} & \hlsecond{18.08\sd{0.36}} & \hlsecond{0.289\sd{.006}} \\
Cosmos3-H-Nano & \seen{0.489\sd{.006}} & \seen{38.2\sd{0.5}} & \seen{20.75\sd{0.12}} & \seen{0.286\sd{.003}} \\
Cosmos3-H-Dreams & \seen{0.494\sd{.005}} & \seen{46.7\sd{0.6}} & \seen{20.62\sd{0.02}} & \seen{0.244\sd{.000}} \\
Wan2.2 baseline& 0.310\sd{.009} & 19.4\sd{0.6} & 16.99\sd{0.06} & 0.367\sd{.004} \\
\textbf{\sys{SurgDuo}{} (Ours)} & \hlbest{0.413\sd{.006}} & \hlbest{37.3\sd{0.5}} & \hlbest{18.57\sd{0.06}} & \hlbest{0.275\sd{.001}} \\
\textit{SurgDuo vs.\ baseline} & \dgood{$+$0.103} & \dgood{$+$17.9} & \dgood{$+$1.57} & \dgood{$-$0.092} \\
\bottomrule
\end{tabular*}
\tabnote{Colors, \textpm{} and $^\dagger$ as in Tab.~\ref{tab:main}b.}
\end{table}

\paragraph{Prediction horizons.}
From 1.2 to 7.2\,s, the gain in GATC increases from 0.085 to 0.103 and the reduction of LPIPS from 0.052 to 0.092 (Tab.~\ref{tab:horizons}). The average reduction of the median TCD increases from 5.4\,px [1.9, 8.1] to 22.1\,px [15.4, 28.8] (Tab.~\ref{zs_horizons}). Tissue AJ is about 18 points higher than with the baseline at both horizons. Once the actions are aligned, the benefit of the state thus carries over to other robots, procedures and tissues, and its gain in instrument accuracy grows with the horizon.
\raggedbottom
\section{Discussion}
\label{sec:discussion}

\paragraph{State sufficiency and generative scale.}
Separating the state error from the video error locates the bottleneck in the state and its transition. Given the ground-truth state, the same video world model places instruments and tissue close to where they are in the recording (Sec.~\ref{sec:exp_layers}), whereas neither additional parameters nor larger surgical world models such as \sys{Cosmos3-H-Nano} and \sys{Cosmos3-H-Dreams} achieve this on our clinical test set (Secs.~\ref{sec:exp_bench} and~\ref{sec:exp_commit}). Progress toward faithful surgical world models may therefore depend less on generative scale than on a sufficient state and an accurate action-conditioned transition.
\paragraph{Deterministic transition and stochastic observation.}
Dynamics and appearance lie on different sides of the perception-distortion trade-off~\cite{perceptiondistortion}. A state is judged by its distortion: under squared error, the conditional mean is optimal, and sampling adds posterior variance. A frame is judged by its realism, which requires sampling. Regressing the state before denoising and sampling the video from it satisfies both (Sec.~\ref{sec:exp_commit}). Between windows, the generated frames update the state, which closes a predict-update loop similar to recursive state estimation~\cite{kalman1960} inside a generative model. Rollout training ties the transition to the actions, while the video refines the state (Sec.~\ref{sec:exp_hidden}). This scheme may apply wherever actions largely determine the transition but not the appearance.
\paragraph{Hybrid state representation.}
The explicit and the hidden state are complementary (Sec.~\ref{sec:exp_layers}). Masks and depth preserve the instruments: without them, 24\% instead of 15\% of the rollouts lose at least half of the instruments before rollout training. The hidden state carries the tissue and the motion of the scene, of which masks and depth hold little (Fig.~\ref{fig:decode}). Together, they come close to a sufficient state: given the ground truth of both, 94\% of the tissue points lie within 8\,px of their ground-truth positions after 7.2\,s, against 61\% when only the masks and depth are ground truth. The explicit state can be read, modified and supplied; the hidden state captures what is hard to label. Other scenes with small tools and deformable matter may call for such a state.

\paragraph{Splitting the state between code and learning.} Rules suit rigid instruments, where compact kinematics allow exact, inspectable interventions. Learning suits soft tissue, whose patient-specific mechanics are hard to measure: even when fitted per clip, one engine's mass-spring rules follow recorded tissue less closely than our model (correlation 0.27 against 0.39; App.~\ref{app_control}). Code need not advance the full scene (Sec.~\ref{sec:exp_draws}): rules describe what can be written down, recordings teach what rules leave out, and the video world model generates what remains uncertain.

\paragraph{Limitations.}
Three problems remain open. The first is the uncertainty of the transition: the conditional mean minimizes the squared error of the state, but where one action has several possible outcomes, it averages over them. The second is persistence: the context is Markovian, holding only the last frame and the last state, and the state does not include contact, force or whether a grasp holds. The third is causal identifiability: recordings show one action for each state, so for altered actions or masks we measure how closely the video follows the change, not whether the tissue would respond in this way. Moreover, the evaluation covers 7.2\,s on one clinical robot, and other robots require a fitted action map (Sec.~\ref{sec:exp_setup}).
\paragraph{Future work.}
\label{sec:exp_extend}
Each problem points to a direction. \emph{Belief states.} Where an action has several possible outcomes, such as tissue that holds or slips, a belief over a few regressed states~\cite{pomdp} could represent this multimodal uncertainty without averaging over it. \emph{Persistent semantic states.} A state that also holds contact, the outcome of a grasp, the effect of electrosurgery, or a cut that remains open, building on the recognition of surgical actions~\cite{trcorsurg,omniras}, would describe what an action achieves; kept in a long-horizon memory, such irreversible consequences could carry a simulation from clips of seconds to entire procedures. \emph{Interventional data.} Different actions repeated from the same initial state, on phantoms or ex vivo tissue, would allow counterfactual dynamics to be verified. Together, these directions lead from simulation to model-based planning: our state world model already follows the actions without generating frames (Sec.~\ref{sec:exp_hidden}), so candidate actions could be compared in the state space, as in latent planning~\cite{vjepa2,dinowm}, and an operation could be rehearsed before it is performed.

\section{Conclusion}
\label{sec:conclusion}
Surgical world models generate realistic frames, but the state that links an action to its consequence mostly remains implicit or partial. We have presented \sys{SurgDuo}, a surgical world model that decouples scene dynamics from visual appearance. An action determines its consequence only together with the state of the scene. Our model therefore predicts how the state changes and generates the frames from the new state, through two bidirectionally coupled streams. Regressing and fixing a hybrid state before denoising each window reduces sampling variance and prevents partially denoised frames from altering the state; visual feedback keeps the state and the video consistent as they co-evolve. Both components are required: masks and depth preserve the instruments, whereas the hidden state carries tissue and scene motion; rollout training reduces exposure bias and anchors these dynamics to the actions even without video. With this state, our model surpasses three public surgical world models on all nine metrics, improves instrument and tissue accuracy over its state-free backbone, and retains that gain zero-shot on unseen robots. Under the ground-truth explicit state, GATC rises from 0.546 to 0.673: accurate state predictions yield accurate video. The state also enables control: direct interventions steer the instruments, counterfactual actions drive distinct futures, and external simulators can supply masks without retraining. Clinical recordings show what was seen and done, not how the actions changed the scene; our model learns this link and uses it to generate what is seen next.

\FloatBarrier %
\bibliographystyle{IEEEtran}
\bibliography{main}

\twocolumn[{\centering{\Large Supplementary Material}\\[6pt]{\large\papertitle}\par\vspace{18pt}}]
\setcounter{page}{1}\renewcommand{\thepage}{S\arabic{page}}
\raggedbottom
\appendices
\makeatletter
\let\main@label\label
\let\main@ref\ref
\renewcommand{\label}[1]{\main@label{S:#1}}
\protected\def\ref#1{\@ifundefined{r@S:#1}{\main@ref{#1}}{\main@ref{S:#1}}}
\makeatother
\setcounter{figure}{0}\setcounter{table}{0}
\renewcommand{\thefigure}{S\arabic{figure}}\renewcommand{\theHfigure}{S\arabic{figure}}
\renewcommand{\thetable}{S\arabic{table}}\renewcommand{\theHtable}{S\arabic{table}}
\renewcommand{\topfraction}{0.95}\renewcommand{\bottomfraction}{0.7}\renewcommand{\textfraction}{0.05}
\renewcommand{\floatpagefraction}{0.6}\renewcommand{\dbltopfraction}{0.95}\renewcommand{\dblfloatpagefraction}{0.6}
\setcounter{topnumber}{4}\setcounter{bottomnumber}{2}\setcounter{totalnumber}{6}\setcounter{dbltopnumber}{3}
\setlength{\dblfloatsep}{8pt plus 2pt minus 2pt}\setlength{\dbltextfloatsep}{14pt plus 2pt minus 4pt}
\makeatletter %
\setlength{\@fptop}{0pt}\setlength{\@fpsep}{14pt plus 2pt}\setlength{\@fpbot}{0pt plus 1fil}
\setlength{\@dblfptop}{0pt}\setlength{\@dblfpsep}{14pt plus 2pt}\setlength{\@dblfpbot}{0pt plus 1fil}
\makeatother

\noindent Apps.~\ref{app_method} to~\ref{app_impl} describe the method, the evaluation and the training, Apps.~\ref{app_main} to~\ref{app_hidden} give further results, and App.~\ref{app_examples} shows further examples.

\section{Details of the method}
\label{app_method}

Tab.~\ref{tab:notation} lists the notation of Sec.~\ref{sec:method}.

\begin{table}[t]
\centering
\caption{\textbf{Notation of the method.} Subscripts $\theta$, $\omega$: video and state world model; hat: predicted or generated; star: ground truth; bar: mean; subscript $k$: window $k$.}
\label{tab:notation}
\footnotesize
\setlength{\tabcolsep}{4pt}
\renewcommand{\arraystretch}{1.08}
\begin{tabular*}{\linewidth}{@{\extracolsep{\fill}}l l@{}}
\toprule
\catrow{2}{Task and windows}
$\mathbf{I}_0$ & initial frame of the endoscopic view \\
$\mathbf{a}$, $\mathbf{a}_k$ & actions at the console; those of window $k$ \\
$\mathbf{V}$, $\hat{\mathbf{V}}$ & ground-truth and generated video \\
$k$, $N$ & index of a window (time); number of windows, 6 \\
$\mathbf{c}_k$, $\varnothing$ & context of window $k$; an empty state context \\
$\mathrm{Enc}$, $\mathrm{Pred}$ & encoder, predictor of a latent world model \\
\catrow{2}{Video space}
$\theta$, $\theta_0$, $\Delta\theta$ & video world model's weights; backbone's; update \\
$p_\theta$, $\mathbf{v}_\theta$ & its distribution of the video; velocity it learns \\
$\mathcal{E}$, $\mathcal{E}^{-1}$ & encoder, decoder of its VAE \\
$\mathbf{z}$, $\mathbf{z}_\sigma$ & latent of a window; at noise level $\sigma$ \\
$\mathbf{z}^{(i)}$, $\hat{\mathbf{z}}_k$ & latent at step $i$; of the generated window \\
$\sigma$, $\boldsymbol{\epsilon}$ & noise level; noise \\
$C$, $T$, $h$, $w$ & latent: 48 channels, 3 frames, $18{\times}32$ cells \\
$[T]$ & last latent frame of a window \\
$L$, $l$ & number of blocks, 30; index of a block \\
$\mathcal{L}_{\mathrm{FM}}$ & flow-matching loss \\
\catrow{2}{State space}
$\mathbf{x}_k$ & underlying state, unobserved \\
$\mathbf{s}$, $\mathbf{s}^\star$ & state of the model; ground-truth state \\
$\mathbf{M}$, $\mathbf{D}$ & explicit state: instrument mask; scene depth \\
$\boldsymbol{\Phi}$, $C_{\boldsymbol{\Phi}}$ & hidden state; its channels, 64 \\
$F_\omega$, $\omega$, $p_\omega$ & state world model; its weights, distribution \\
$\hat{\mathbf{s}}_k$ & state predicted for window $k$ \\
$\mathbf{0}$, $\mathbf{s}_{\mathrm{in}}$ & blank input; any input of $F_\omega$ \\
$\mathbf{u}^{(i)}_k$, $F^{\mathrm{state}}_\omega$ & state input at step $i$; $F_\omega$ without video \\
$\sigma_{\mathbf{s}}$ & noise level of the input of $F_\omega$ \\
$q$, $\bar{\mathbf{s}}$, $\boldsymbol{\Sigma}$ & distribution of a sampled state, mean, covariance \\
$\boldsymbol{\epsilon}_{\mathbf{s}}$, $\tilde{\mathbf{s}}^{(i)}$ & sampler's starting noise; its state at step $i$ \\
$\mathcal{L}_{\mathrm{state}}$, $\mathcal{L}_{\mathrm{roll}}$ & state loss; its form on rolled windows \\
$\hat{\mathbf{s}}^{e}$, $\hat{\mathbf{s}}^{h}$ & explicit, hidden component of a state \\
$w$, $m$, $\alpha_b$ & loss weights; instrument cells; increment \\
$\lambda_e$, $\lambda_h$, $\lambda_{\mathrm{roll}}$ & weights of the loss terms \\
$r$, $\kappa$ & 1 if $\mathcal{L}_{\mathrm{roll}}$ applies; $\Pr(\chi{=}0)$ \\
\catrow{2}{Bidirectional coupling}
$\mathbf{X}_\theta$, $\mathbf{X}_\omega$ & tokens of the two streams \\
$\mathrm{Emb}_\theta$, $\mathrm{Emb}_\omega$ & their token embeddings \\
$\mathrm{Attn}_l$, $\mathrm{SA}_l$, $\mathrm{JA}_l$ & attention of block $l$; self-, joint attention \\
$\mathbf{y}_\theta$, $\mathbf{y}_\omega$ & attention outputs of the two streams \\
$\mathbf{g}$ & gate on the joint attention \\
$i$ & denoising step, 0 to 49 \\
$\chi$ & 1 when $F_\omega$ is given the ground-truth state \\
\catrow{2}{Error of a window}
$S$, $d$ & labeling networks; distance between masks \\
$S_{\mathrm{seg}}$, $S_{\mathrm{depth}}$, $S_{\mathrm{JEPA}}$ & networks for masks, depth, features \\
$E_{\mathrm{state}}$, $E_{\mathrm{video}}$ & state error, video error \\
\bottomrule
\end{tabular*}
\end{table}

\begin{figure*}[!t]
\centering
\includegraphics[width=\linewidth]{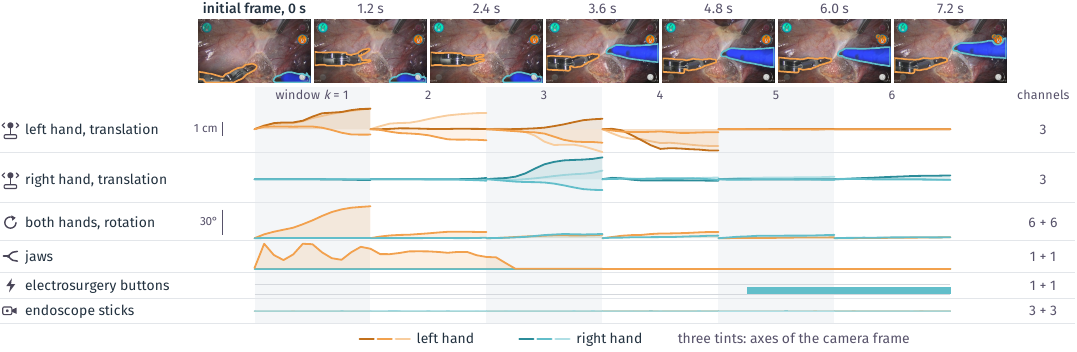}
\caption{\textbf{The actions of one clip, as the models read them.} One row of 28 console channels per frame of a hysterectomy clip. Translation (tints: axes of the camera frame) and rotation count from the start of each window. Top: the recording; the models receive its first frame only.}
\label{fig:actions}
\end{figure*}

\paragraph{Actions.} Each frame $\tau$ to be generated carries one row of the console log, sampled at 10\,Hz (Fig.~\ref{fig:actions}):
\begin{equation}
\mathbf{a}_\tau=\big[\mathbf{t}^{\mathrm{L}}_\tau,\,\mathbf{r}^{\mathrm{L}}_\tau,\,\gamma^{\mathrm{L}}_\tau,\ \mathbf{t}^{\mathrm{R}}_\tau,\,\mathbf{r}^{\mathrm{R}}_\tau,\,\gamma^{\mathrm{R}}_\tau,\ \mathbf{e}_\tau,\ \mathbf{j}_\tau\big]\in\mathbb{R}^{28}.
\label{eq:m_setup}
\end{equation}
For each hand, $\mathbf{t}\in\mathbb{R}^{3}$ is the translation of the controller in the camera frame, $\mathbf{r}\in\mathbb{R}^{6}$ its rotation and $\gamma$ the jaw; $\mathbf{e}\in\mathbb{R}^{2}$ are the electrosurgery buttons and $\mathbf{j}\in\mathbb{R}^{6}$ the two endoscope sticks. Translation and rotation are measured from the start of the window. For hand $\eta$,
\begin{equation}
\mathbf{t}^{\eta}_\tau=\lambda\sum_{\tau'\le\tau}\iota^{\eta}_{\tau'}\,\Delta\mathbf{p}^{\eta}_{\tau'},\qquad \iota^{\eta}_{\tau'}\in\{0,1\},
\label{eq:m_translation}
\end{equation}
where $\Delta\mathbf{p}^{\eta}$ is the displacement of the controller, $\iota^{\eta}_{\tau'}=1$ when it is engaged in rows $\tau'{-}1$ and $\tau'$, and $\lambda$ is the motion scaling of the console. While a controller is disengaged, its jaw keeps the last value and its electrosurgery button is off. We write $\mathbf{a}_f$ for the four rows of latent frame $f$.

\paragraph{Information in the actions.} The controllers do not give the positions of the instruments in the image. A linear map from the translation of a controller, fitted on 75\% of the surgeries, explains 34\% of the variance of the image displacement of its instrument on the others.

\paragraph{Labels of the state.} The components of Eq.~\eqref{eq:m_state} are encoded as
\begin{equation}
\mathbf{s}=\big[\,\mathcal{E}\big(\rho(\mathbf{M})\big);\ \mathcal{E}\big(\nu(\log\mathbf{D})\big);\ \boldsymbol{\Phi}\,\big],
\label{eq:m_channels}
\end{equation}
where $\rho$ gives each class of $\mathbf{M}$ a fixed color and $\nu$ scales the log-depth to $[-1,1]$ between its 2nd and 98th percentiles over the recording. A segmenter~\cite{surgicalsam31,sam3} yields instrument tracks $\Omega$. Each track is assigned to the robot arm that votes for it most often,
\begin{equation}
\alpha_\Omega=\arg\max_{\alpha}\sum_{n}\mathbf{1}\Big[\Omega=\arg\max_{\Omega'}\,\cos\big(\Delta\mathbf{u}^{\alpha}_n,\Delta\mathbf{u}^{\Omega'}_n\big)\Big],
\label{eq:m_vote}
\end{equation}
where $\Delta\mathbf{u}^{\alpha}_n$ and $\Delta\mathbf{u}^{\Omega}_n$ are the image displacements of the arm's controller and of the center of the track over 12 frames $n$ in which the engaged controller travels at least 10\,px. A vote requires a cosine of at least 0.5 that exceeds the runner-up by 0.15. A track that continues an assigned one inherits its arm, and each arm holds one instrument at a time. The mask at pixel $\mathbf{u}$ is
\begin{equation}
\mathbf{M}_\tau(\mathbf{u})=
\begin{cases}
\eta, & \mathbf{u}\in\Omega_\tau,\ \eta\ \text{linked to}\ \alpha_\Omega\ \text{at}\ \tau,\\
\text{no hand}, & \mathbf{u}\in\Omega_\tau,\ \text{otherwise},\\
\text{background}, & \mathbf{u}\ \text{on no instrument}.
\end{cases}
\label{eq:m_labels}
\end{equation}
A track without an arm goes to the hand whose translation explains at least 25\% of its displacement and 10 percentage points more than that of the other hand. From the estimated depth $\mathbf{D}^{\mathrm{raw}}$~\cite{vggtomega}, the instrument pixels are filled with the nearest background:
\begin{equation}
\mathbf{D}_\tau(\mathbf{u})=\mathbf{D}^{\mathrm{raw}}_\tau\Big(\operatorname*{arg\,min}_{\mathbf{u}':\,\mathbf{M}_\tau(\mathbf{u}')=\text{background}}\lVert\mathbf{u}-\mathbf{u}'\rVert\Big).
\label{eq:m_fill}
\end{equation}
The hidden state of latent frame $f$ is
\begin{equation}
\boldsymbol{\Phi}_f=\mathbf{B}^{\!\top}\,\mathrm{std}\big(S_{\mathrm{JEPA}}^{(40)}(\mathbf{V}_{\le f})\big)\in\mathbb{R}^{C_{\boldsymbol{\Phi}}\times h\times w},
\label{eq:m_hidden}
\end{equation}
where $S_{\mathrm{JEPA}}^{(40)}$ returns the tokens of the last frame pair from block 40 of \sys{V-JEPA~2.1}, $\mathrm{std}$ standardizes them, and the columns of $\mathbf{B}$ are the first 64 principal components, which retain 58\% of the variance on held-out episodes.

\paragraph{Action modulation.} The actions of latent frame $f$ shift the modulation of every block $l$ of the video world model,
\begin{equation}
\boldsymbol{\mu}_{l,f}=\boldsymbol{\mu}^{0}_l+P\big(\mathrm{emb}(\sigma)+\mathbf{A}(\mathbf{a}_f)\big)+\mathbf{A}'(\mathbf{a}_f)+\mathbf{A}_l(\mathbf{a}_f),
\label{eq:m_mod}
\end{equation}
where $\boldsymbol{\mu}^{0}_l$ is a learned table, $\mathrm{emb}$ the noise embedding, $P$ the backbone's projection, $\mathbf{A}$ and $\mathbf{A}'$ two outputs of a shared action network that also modulate the output layer, and $\mathbf{A}_l$ a zero-initialized network per block. The shift, scale and gate in $\boldsymbol{\mu}_{l,f}$ update the tokens $\mathbf{x}$ of the frame as
\begin{equation}
\mathbf{x}\leftarrow\mathbf{x}+\boldsymbol{\mu}^{\mathrm{gate}}\odot\mathrm{SA}_l\big((1+\boldsymbol{\mu}^{\mathrm{scale}})\odot\mathrm{LN}(\mathbf{x})+\boldsymbol{\mu}^{\mathrm{shift}}\big),
\label{eq:m_block}
\end{equation}
with the layer normalization $\mathrm{LN}$; a second triple acts on the feed-forward network. In the coupled model, $\mathbf{y}_\theta$ of Eq.~\eqref{eq:m_gate} replaces the self-attention output.

\paragraph{Tokens and readout of the state world model.} The state world model works on the tokens
\begin{equation}
\mathbf{X}_\omega=\big\{\mathbf{x}^{\mathbf{s}}_{f,\mathbf{u}}\big\}_{f=0}^{T}\,\cup\,\big\{\mathbf{x}^{\mathbf{a}}_{f,\mathrm{L}},\,\mathbf{x}^{\mathbf{a}}_{f,\mathrm{R}}\big\}_{f=1}^{T},
\label{eq:m_tokens}
\end{equation}
one per cell $\mathbf{u}$ of the token grid and one per hand, where $f{=}0$ is the context. Its head $\mathbf{v}_\omega$ keeps the velocity parameterization of the backbone, so that the clean state is
\begin{equation}
\hat{\mathbf{s}}=\mathbf{s}_{\mathrm{in}}-\sigma_{\mathbf{s}}\,\mathbf{v}_\omega\big(\mathbf{s}_{\mathrm{in}},\sigma_{\mathbf{s}};\,\mathbf{z}_\sigma,\sigma,\mathbf{c},\mathbf{a}\big).
\label{eq:m_readout}
\end{equation}
The one-pass estimate of Sec.~\ref{sec:expert} uses $\mathbf{s}_{\mathrm{in}}{=}\mathbf{0}$ and $\sigma_{\mathbf{s}}{=}1$.

\paragraph{The sampled variant.} Sampling denoises the state along a path of its own,
\begin{equation}
\begin{aligned}
\mathbf{s}_{\sigma_{\mathbf{s}}}&=(1-\sigma_{\mathbf{s}})\,\mathbf{s}^\star+\sigma_{\mathbf{s}}\,\boldsymbol{\epsilon}_{\mathbf{s}},\\
\sigma_{\mathbf{s}}(\sigma)&=\max\!\Big(0,\,\frac{\sigma-\delta}{1-\delta}\Big),
\end{aligned}
\label{eq:m_lead}
\end{equation}
where the state leads the video by $\delta{=}0.8$. The flow-matching loss replaces $\mathcal{L}_{\mathrm{state}}$, and the video world model receives a clean ground-truth state in about half of the training samples, as in \NameSubjMid{}. At inference, $\tilde{\mathbf{s}}^{(i)}$ is integrated from $\boldsymbol{\epsilon}_{\mathbf{s}}$ by Euler steps along $\mathbf{v}_\omega$; fixed at step 0, it is the one-pass estimate $F_\omega(\boldsymbol{\epsilon}_{\mathbf{s}};\mathbf{z}^{(0)})$. For the sampled mask latent of the first window, updated at every step, Eq.~\eqref{eq:m_statevar} reads
\begin{equation}
\underbrace{0.477}_{\text{squared error}}=\underbrace{0.318}_{\text{error of the mean}}+\underbrace{0.159}_{\text{variance}}.
\label{eq:m_split}
\end{equation}
Fixed at step 0, its squared error is 0.320, close to the error of the mean.

\section{Evaluation details}
\label{app_eval}
\paragraph{Clips and events.} The 64 clips are those of the public benchmark~\cite{cosmos3nano}, which takes them from the episodes held out by both of its models~\cite{chss,cosmos3nano}; none of them is used for our training. The split separates episodes rather than surgeries, so 206 of the 27,142 backbone episodes come from two of the 30 test surgeries. On the 60 clips of the other 28 surgeries, \NameSubjMid{} remains ahead of the three public surgical models in all nine metrics. The clips contain 126 console events: 40 electrosurgery activations, 12 cuts, 18 holding grasps and 56 pulling grasps. The 24 clips of each out-of-domain dataset are selected by kinematic and tracked-motion criteria.

\paragraph{Metrics.}\label{sec:bench_rulers} TCD and GATC come from the public benchmark~\cite{chss,cosmos3nano}. As in this benchmark, all ground-truth and generated frames are resized to $176{\times}312$ pixels for TCD, GATC, IoU, miss rate, PSNR, SSIM and LPIPS. PSNR$_\text{r}$ and the tracked points use $288{\times}512$ pixels, to which the frames of \sys{Cosmos3-H-Nano} are upsampled. With the centroids $\mathcal{U}_\tau$ and $\hat{\mathcal{U}}_\tau$ of the instruments segmented in the ground-truth and the generated frame $\tau$, their minimum-distance matching $\pi_\tau$, and the frame diagonal $\mathrm{diag}$,
\begin{equation}
\begin{aligned}
\mathrm{TCD}_\tau=\frac{1}{|\mathcal{U}_\tau|}\Big(&\sum_{(\mathbf{u},\hat{\mathbf{u}})\in\pi_\tau}\big\lVert\mathbf{u}-\hat{\mathbf{u}}\big\rVert_2\\
&+\big(|\mathcal{U}_\tau|-|\pi_\tau|\big)\frac{\mathrm{diag}}{2}\Big).
\end{aligned}
\label{eq:b_tcd}
\end{equation}
With the instrument pixels $\mathbf{M}_\tau$ and $\hat{\mathbf{M}}_\tau$ of the two frames, the IoU and the miss rate, both averaged over the frames, are
\begin{equation}
\mathrm{IoU}_\tau=\frac{|\mathbf{M}_\tau\cap\hat{\mathbf{M}}_\tau|}{|\mathbf{M}_\tau\cup\hat{\mathbf{M}}_\tau|},\qquad \mathrm{Miss}_\tau=1-\frac{|\pi_\tau|}{|\mathcal{U}_\tau|}.
\label{eq:b_iou}
\end{equation}
GATC compares the frames $\mathbf{I}_\tau$ and $\hat{\mathbf{I}}_\tau$ inside the ground-truth instrument mask, dilated by 10\,px to the region $\Omega^{\mathrm{inst}}_\tau$:
\begin{equation}
\begin{aligned}
\mathrm{GATC}_\tau={}&\max_{\mathrm{shift}}\ \mathrm{ZNCC}_{\Omega^{\mathrm{inst}}_\tau}\big(\mathbf{I}_\tau,\ \mathrm{shift}(\hat{\mathbf{I}}_\tau)\big)\\
&\times\min\Big(1,\ \frac{\mathrm{sharp}_{\Omega^{\mathrm{inst}}_\tau}(\hat{\mathbf{I}}_\tau)}{\mathrm{sharp}_{\Omega^{\mathrm{inst}}_\tau}(\mathbf{I}_\tau)}\Big),
\end{aligned}
\label{eq:b_gatc}
\end{equation}
where $\mathrm{ZNCC}$ is the zero-mean normalized correlation of the gray values, $\mathrm{sharp}$ the mean gradient magnitude, and the shift at most 3\,px along each axis and one frame in time. TCD and GATC of a clip are medians over its frames. Points placed in the initial frame are tracked~\cite{cotracker3} through the ground truth and every generated clip. With the median displacement $\Delta\mathbf{p}_\tau$ of 32 points on an instrument from the initial frame and the frames $\mathcal{T}$ tracked in every clip, the average displacement error~\cite{surgwmbench} is
\begin{equation}
\mathrm{ADE}=\frac{1}{|\mathcal{T}|}\sum_{\tau\in\mathcal{T}}\big\lVert\Delta\hat{\mathbf{p}}_\tau-\Delta\mathbf{p}_\tau\big\rVert_2 ,
\label{eq:b_ade}
\end{equation}
and the final displacement error is its value at the last frame. The average Jaccard~\cite{tapvid,surgvista} of 64 points on the instruments, or of 64 points outside them for the tissue, is
\begin{equation}
\mathrm{AJ}=\frac{100}{|\Xi|}\sum_{\xi\in\Xi}\frac{\mathrm{TP}_\xi}{\mathrm{TP}_\xi+\mathrm{FP}_\xi+\mathrm{FN}_\xi},
\label{eq:b_aj}
\end{equation}
where a true positive is visible in both tracks and within $\xi$ pixels of the ground truth, and $\Xi$ are the five thresholds of TAP-Vid. For the position accuracy of the tissue, let $\mathcal{P}_\tau$ be the same tissue points that are visible in the ground truth at 0\,s and in frame $\tau$, at the positions $\mathbf{q}_{n,\tau}$:
\begin{equation}
\mathrm{Acc}_\tau=\frac{100}{|\mathcal{P}_\tau|}\sum_{n\in\mathcal{P}_\tau}\mathbf{1}\big[\lVert\hat{\mathbf{q}}_{n,\tau}-\mathbf{q}_{n,\tau}\rVert_2\le8\,\text{px}\big].
\label{eq:b_acc}
\end{equation}
PSNR$_\text{r}$ is the PSNR over a ring around the ground-truth instrument mask $\mathbf{M}^\star_\tau$,
\begin{equation}
\Omega^{\mathrm{ring}}_\tau=\big\{\mathbf{u}:\ 8\le\mathrm{dist}\big(\mathbf{u},\mathbf{M}^\star_\tau\big)\le40\ \text{px}\big\}.
\label{eq:b_ring}
\end{equation}
The instrument masks of the state and of the generated frames both come from Surgical SAM 3.1~\cite{surgicalsam31}. The instrument IoU and the state IoU are not compared with each other. The consistency between the state and the video is the IoU of their instruments on the $18{\times}32$ grid of the state.

\begin{table}[t]
\centering
\caption{\protect\sptagV\textbf{Position accuracy of the tissue}.}
\label{tab:tissueacc}
\footnotesize
\setlength{\tabcolsep}{3pt}
\renewcommand{\arraystretch}{1.1}
\begin{tabular*}{\linewidth}{@{\extracolsep{\fill}}l cccccc@{}}
\toprule
 & \multicolumn{5}{c}{Accuracy (\%)\,\up} & ADE\,\dn \\
\cmidrule(lr){2-6}
 & 7.2\,s & all & near & AllTr. & Tr.-On2 & (px) \\
\midrule
\sys{CHSS} & 39.3 & 62.0 & 62.2 & 57.7 & 55.9 & 8.9 \\
\sys{Cosmos3-H-Nano} & 39.9 & 59.9 & 59.2 & 55.8 & 53.2 & 10.5 \\
\sys{Cosmos3-H-Dreams} & 48.7 & 65.7 & 66.3 & 63.1 & 61.6 & 8.9 \\
\nostname{} & 41.8 & 61.3 & 60.5 & 56.8 & 55.2 & 9.5 \\
\rowcolor{oursbg}\textbf{\NameRow} & \textbf{57.2} & \textbf{72.9} & \textbf{72.1} & \textbf{70.1} & \textbf{68.4} & \textbf{7.0} \\
\bottomrule
\end{tabular*}
\tabnote{7.2\,s: last frame; other columns: all frames. Near: within 40\,px of an instrument. AllTr., Tr.-On2: tracked with AllTracker and Track-On2 (three seeds for \sys{Cosmos3-H-Nano}).}
\end{table}

\paragraph{Position accuracy of the tissue (Fig.~\ref{fig:tissue}, Tab.~\ref{tab:tissueacc}).} Over all frames, \NameSubjMid{} leads \nost{} by 11.6 percentage points [9.4, 13.9] and \sys{Cosmos3-H-Dreams} by 7.1 [3.7, 10.2]; after 7.2\,s, the lead over \sys{Cosmos3-H-Dreams} is 8.6 [4.2, 12.5]. Tracked with AllTracker~\cite{alltracker} or Track-On2~\cite{trackon2}, the latter is 7.0 [3.5, 10.2] and 6.9 [3.2, 10.1] over all frames.

\begin{table}[!t]
\centering
\caption{\protect\sptagV\textbf{Three tissue responses.}}
\label{tab:conseq}
\footnotesize
\setlength{\tabcolsep}{3pt}
\renewcommand{\arraystretch}{1.1}
\begin{tabular*}{\linewidth}{@{\extracolsep{\fill}}l ccc@{}}
\toprule
 & Pulled & Static tissue & Smoke curve \\[-1pt]
 & tissue (px)\,\dn & moved (\%)\,\dn & error\,\dn \\
\midrule
CHSS & 15.5 & 32 & 0.039 \\
Cosmos3-H-Nano & 16.4 & 31 & 0.041 \\
Cosmos3-H-Dreams & 14.8 & 19 & 0.055 \\
\nostname{} & 13.9 & 26 & 0.035 \\
\NameTab{} (one-way)$^\ast$ & 13.8 & 13 & 0.029 \\
\rowcolor{oursbg}\textbf{\NameRow} & \textbf{11.6} & \textbf{9} & 0.030 \\
\bottomrule
\end{tabular*}
\tabnote{Definitions: App.~\ref{app_eval}. Smoke of \sys{Cosmos3-H-Nano}: three seeds. Bold: significantly ahead of \nost{}. $^\ast$As in Tab.~\ref{tab:main}.}
\end{table}

\paragraph{Tissue responses (Tab.~\ref{tab:conseq}).}\label{app_conseq} For pulled tissue and for smoke, the errors are
\begin{equation}
\begin{aligned}
E_{\mathrm{pull}}&=\operatorname*{mean}_{n:\,\lVert\Delta\mathbf{q}_n\rVert_2\ge5,\ d_n\le60}\big\lVert\Delta\hat{\mathbf{q}}_n-\Delta\mathbf{q}_n\big\rVert_2,\\
E_{\mathrm{smoke}}&=\operatorname*{mean}_{\tau}\big|\hat{G}_\tau-G_\tau\big|,
\end{aligned}
\label{eq:b_conseq}
\end{equation}
where $\Delta\mathbf{q}_n$ is the displacement of a tissue point from the start to the end of the grasp, $d_n$ its distance from the pulling instrument, both in px, and $G_\tau$ the rise of the darkest color channel over the initial frame on the 20\% most grayed tissue cells. One annotator marked the 21 grasps from 11 surgeries that hold and deform the tissue. The lead in $E_{\mathrm{pull}}$ over \nost{} and the one-way variant is significant at every radius from 40 to 120\,px, over the whole frame and after removal of the motion common to the whole frame. Smoke is scored on the 30 clips with electrosurgery activations. Static tissue is the share of points that stay within 3\,px of their start in the recording but move by more than 5\,px in the generated clip, on the 20 clips with at least three such points.

\paragraph{Paired comparisons.} With the score $\zeta_{n,j}$ of clip $n$ under seed $j$, two models A and B differ by
\begin{equation}
\begin{aligned}
\Delta&=\operatorname*{mean}_{n}\Big(\operatorname*{mean}_{j}\zeta^{\mathrm{A}}_{n,j}-\operatorname*{mean}_{j}\zeta^{\mathrm{B}}_{n,j}\Big),\\
\Delta_{\mathrm{TCD}}&=\operatorname*{mean}_{j}\Big(\operatorname*{median}_{n}\zeta^{\mathrm{A}}_{n,j}-\operatorname*{median}_{n}\zeta^{\mathrm{B}}_{n,j}\Big),
\end{aligned}
\label{eq:b_paired}
\end{equation}
and in ADE by the median of the differences over the instruments. The 95\% interval comes from 10,000 bootstrap samples of the 30 surgeries, each with all its clips; a difference is significant when the interval excludes zero.

\paragraph{Weights and seeds.} Results average four sampling seeds unless noted otherwise; interventions on the masks use three. The models of Tab.~\ref{tab:ablation}a share a shorter schedule of 2k steps from the same earlier backbone checkpoint, with masks and depth as the state, and are sampled with UniPC~\cite{unipc} on one or two seeds. As an auxiliary output, the state is predicted by a linear head after the last block (loss weight 0.1 each for masks and depth); as extra channels, it is concatenated with the video latent and denoised at the same noise level.

\paragraph{Compared models.} Each public model runs with the inputs and sampler of its official release. \sys{CHSS} also receives the recorded console readings at every step. \sys{Cosmos3-H-Nano} receives a text prompt and the actions without the electrosurgery buttons and the endoscope sticks; the lowest 7 rows of the evaluation grid, which its $192{\times}320$ output does not cover, take the initial frame. \sys{Cosmos3-H-Dreams} is a four-step causal student, fine-tuned on cholecystectomy recordings whose split is not public. Its release provides the rollout code but not the conversion of the console recordings into its actions; we reconstruct this conversion and its normalization from its base codebase. Our runs agree with the benchmark released with \sys{Cosmos3-H-Nano}: 17.31 against 17.14\,dB for \sys{CHSS} and 17.11 against 17.17\,dB for \sys{Cosmos3-H-Nano}. \sys{Ctrl-World}~\cite{ctrlworld} and \sys{IRASim}~\cite{irasim} start from their released robot weights. All weights are fine-tuned with their own learning rates ($10^{-5}$ and $10^{-4}$) and the console actions as input, and sampled in 50 steps without classifier-free guidance.

\paragraph{Actions across robots.}\label{sec:bench_convert} The out-of-domain datasets record the tool-tip position $\mathbf{p}^{\eta}$ of each arm without hand--eye calibration. For each calibration group $b$, a time offset $\tau_b$ and a rotation $\mathbf{R}_b$ are fitted on clips that are not evaluated:
\begin{equation}
\begin{aligned}
\tilde{\mathbf{p}}^{\eta}(\tau)&=\frac{1}{\lambda}\,\mathbf{R}_{\mathrm{ax}}\,\mathbf{R}_b\,\mathbf{p}^{\eta}(\tau-\tau_b),\\
\gamma^{\eta}&=\mathrm{clip}\Big(\frac{\psi^{\eta}-\psi_{2}}{\psi_{98}-\psi_{2}},\,0,\,1\Big),
\end{aligned}
\label{eq:b_convert}
\end{equation}
where $\mathbf{R}_{\mathrm{ax}}$ maps the camera axes to those of the Versius endoscope, $\lambda{=}0.5$ (Eq.~\eqref{eq:m_translation}) and $\psi_{2}$, $\psi_{98}$ are percentiles of the jaw angle $\psi^{\eta}$ over the dataset. The instrument on the left of the image is assigned to the left hand, the rotation is set to the identity and all other channels are set to rest. \sys{CHSS} and \sys{Cosmos3-H-Nano} read the native actions through their own loaders; all other models receive the converted ones. On held-out clips, the converted motion aligns with the tracked image motion at a cosine similarity of at least 0.5.

\section{Implementation details}
\label{app_impl}
\paragraph{Training.} \NameSubj{} and \nost{} start from the same backbone checkpoint and share data, seeds and schedule (Tab.~\ref{tab:hparams}). \NameSubj{} has 9.3B parameters, 5.0B of them in the video backbone. In half of the samples, the state context is the model's own prediction (Eq.~\eqref{eq:m_roll}); in the others, it is the ground-truth one, shifted and lightly noised to simulate drift~\cite{surgvista}, or left empty as in the first window. In 20\% of the samples, the hidden state is blanked at the input, so that the explicit state can also be used on its own. The parameter-matched baseline is trained as the explicit-only version, but without a state loss, ground-truth state or state context. It reaches a TCD of 30.0\,px, a GATC of 0.480, a tissue AJ of 34.0, a PSNR of 17.66\,dB and an LPIPS of 0.271, close to \nost{}.

\begin{table*}[t]
\centering
\caption{\textbf{Settings of Ours.} \Nost{} and the parameter-matched baseline share every setting that does not involve the state.}
\label{tab:hparams}
\footnotesize
\setlength{\tabcolsep}{4pt}
\renewcommand{\arraystretch}{1.12}
\newcommand{\hpL}{\raggedright\arraybackslash}
\begin{minipage}[t]{0.485\textwidth}
\begin{tabular}[t]{@{}>{\hpL}p{0.31\linewidth} >{\hpL}p{\dimexpr0.69\linewidth-2\tabcolsep\relax}@{}}
\toprule
\catrow{2}{Backbone}
Video model & Wan2.2-TI2V-5B~\cite{wan} \\
Training & 27,142 episodes (448\,h); 20k steps, then 5k steps with an action modulation per block \\
Video & $288{\times}512$, 10\,fps, windows of 1.2\,s \\
\catrow{2}{Architecture of Ours}
Video world model & LoRA~\cite{lora} rank 64; action adapters, patch embedding and output layer in full \\
State world model & 30 blocks of width 3072 (3.8B), trained in full, initialized from the video world model's blocks \\
Explicit state & mask and depth latents, 96 channels \\
Hidden state & \sys{V-JEPA~2.1}~\cite{vjepa21} features (layer 40, first 64 principal components), 64 channels \\
\catrow{2}{Inference}
Weights & moving average, relative width 0.10 \\
Denoising & 50 steps, no classifier-free guidance \\
State & estimated at step 0, held to step 49 \\
Rollout & six windows, 7.2\,s \\
\bottomrule
\end{tabular}
\end{minipage}\hfill
\begin{minipage}[t]{0.485\textwidth}
\begin{tabular}[t]{@{}>{\hpL}p{0.31\linewidth} >{\hpL}p{\dimexpr0.69\linewidth-2\tabcolsep\relax}@{}}
\toprule
\catrow{2}{Training of Ours}
Data & 1,914 episodes (31\,h), test surgeries excluded \\
Steps, batch & 4k steps, global batch 64 \\
Optimizer & AdamW, lr $5{\times}10^{-6}$ after 120 warm-up steps, weight decay 0.01, gradient clipping 1.0 \\
Learning-rate factors & $\times10$ for the parts of the state world model copied from the backbone, $\times20$ for its new parts, the gate $\mathbf{g}$ and the per-block action modulation \\
Loss weights & $\lambda_e{=}\lambda_h{=}\lambda_{\mathrm{roll}}{=}1$; $\alpha_e{=}\alpha_h{=}4$ near instruments \\
\catrow{2}{State and context in training}
Ground-truth state & input in 50\% of samples \\
State context & empty in 30\% of samples; shifted by up to one latent position, noise $\mathcal{N}(0,0.05^2)$ \\
Own rollouts & context in 50\% of samples, 2 windows, video in first; then 2 windows with loss on masks and depth \\
Video context & $(1{-}\sigma_{\mathbf{c}})\,\mathbf{z}+\sigma_{\mathbf{c}}\,\boldsymbol{\epsilon}$, $\sigma_{\mathbf{c}}\sim\mathrm{LogNormal}(-3.5,0.5)$ \\
Dropout & actions 15\%, state 15\%, both 5\%; hidden state alone 20\% \\
\bottomrule
\end{tabular}
\end{minipage}
\end{table*}

\paragraph{The one-way variant.}\label{sec:cascade}\label{sec:m_cascade}\label{app_cascade} The one-way row of Tab.~\ref{tab:main}a shares the streams, state content, data, schedule and losses of \NameSubjMid{}, but its state world model never reads the video. Its state context for the current window is therefore the ground-truth one; the two following windows are predicted from its own estimates. At inference, the first window starts from the labeled masks and depth of the first latent frame, produced by a tracker over the whole recording, with the hidden state left empty. The out-of-domain datasets have no such labels.

\section{Overall performance and other platforms (RQ1, RQ6)}\label{app_main}
\begin{figure}[!tb]
\centering\figheadV{\RQacc} %
\includegraphics[width=\linewidth]{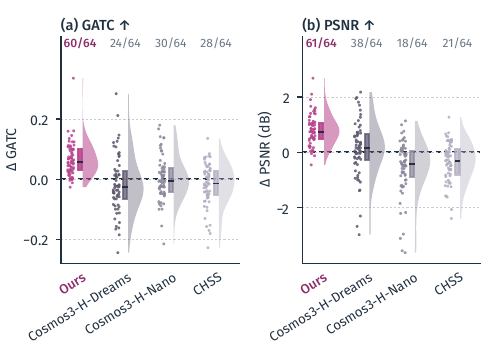} %
\caption{\textbf{Ours improves on the baseline on most clips.} Difference from the \nostname{} on the same clip in GATC (a) and PSNR (b). Boxes: quartiles and median; counts: clips that improve.}
\label{fig:perclip}
\end{figure}

\begin{figure}[t]
\centering\figheadV{\RQzs} %
\includegraphics[width=\linewidth]{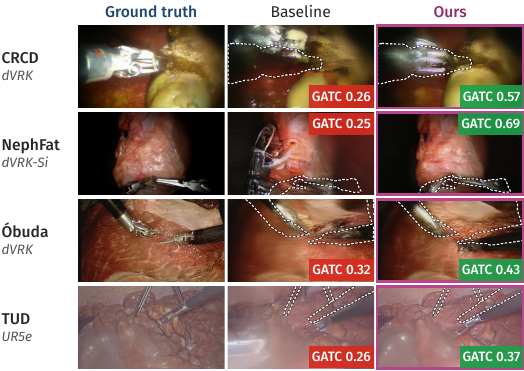} %
\caption{\textbf{The state transfers to the out-of-domain datasets.} One clip each at 7.2\,s. Dashed: ground-truth instruments; badges: GATC (green: higher).}
\label{fig:zs_small}
\end{figure}

\begin{table}[t]
\centering
\caption{\textbf{The gain over the baseline holds in every procedure}.}
\label{tab:perproc}
\scriptsize
\setlength{\tabcolsep}{2.2pt}
\renewcommand{\arraystretch}{1.1}
\begin{tabular*}{\linewidth}{@{\extracolsep{\fill}}l cccc@{}}
\toprule
 & \multicolumn{4}{c}{\NameTab{} $-$ \nostname} \\
\cmidrule(l){2-5}
 & PSNR & SSIM & GATC & TCD \\
\midrule
Cholecystectomy {\color{black!50}(9)} & \textbf{\dgood{+0.83}} & \textbf{\dgood{+0.045}} & \textbf{\dgood{+0.062}} & \textbf{\dgood{$-$20.1}} \\
Hysterectomy {\color{black!50}(17)} & \textbf{\dgood{+0.74}} & \textbf{\dgood{+0.040}} & \textbf{\dgood{+0.051}} & $-$8.9 \\
Inguinal hernia {\color{black!50}(16)} & \textbf{\dgood{+0.81}} & \textbf{\dgood{+0.045}} & \textbf{\dgood{+0.065}} & \textbf{\dgood{$-$6.2}} \\
Prostatectomy {\color{black!50}(22)} & \textbf{\dgood{+0.87}} & \textbf{\dgood{+0.040}} & \textbf{\dgood{+0.081}} & $-$1.6 \\
 
\bottomrule
\end{tabular*}
\tabnote{Change of \NameTab{} against \nost{} (clips in brackets); TCD: change of the median. Green bold: significantly better.}
\end{table}

\begin{figure*}[t]
\centering\figheadV{\RQacc} %
\includegraphics[width=0.90\linewidth]{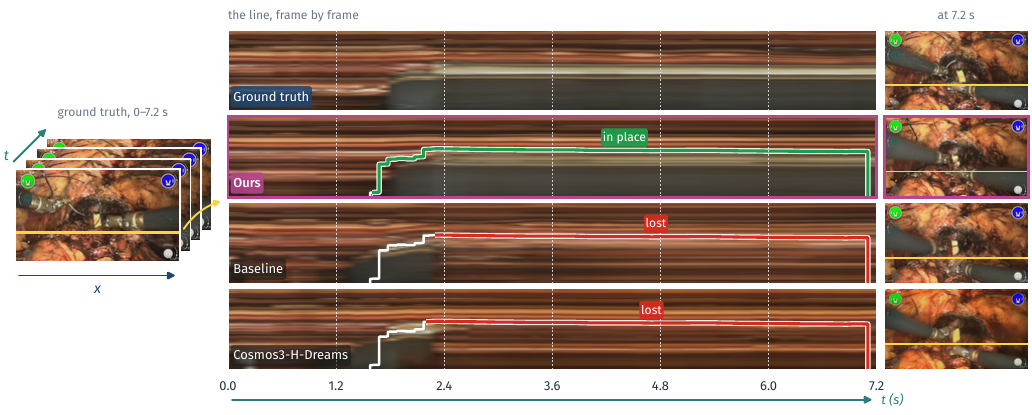} %
\caption{\textbf{Ours preserves the instrument throughout the rollout.} One image line (yellow), stacked over the rollout; right: the frame at 7.2\,s. Outline: the ground-truth instrument, green where preserved and red once lost. Ours preserves it in four of four seeds, \nost{} in one and \sys{Cosmos3-H-Dreams} in none.}
\label{fig:xtslice}
\end{figure*}

\paragraph{Procedures, clips and windows (Figs.~\ref{fig:exp_windows}, \ref{fig:perclip} and~\ref{fig:xtslice}, Tab.~\ref{tab:perproc}).} \NameSubj{} improves on \nost{} in every procedure, on 60 of the 64 clips in GATC and on 61 in PSNR; no public model does so on more than 30 and 38. In each of the six windows, it scores best on all nine metrics, and its margin over \sys{Cosmos3-H-Dreams} is significant in every window for GATC, tissue AJ, PSNR and LPIPS.

\paragraph{Public models.} The paired differences are significant in all nine metrics against \sys{CHSS}, in all but TCD against \sys{Cosmos3-H-Nano}, and in GATC, PSNR$_\text{r}$, tissue AJ, PSNR and LPIPS against \sys{Cosmos3-H-Dreams}.

\paragraph{Moving tissue points.} On the 61 clips with at least three tracked tissue points that move by 10\,px or more in the recording, these points lie 9.2\,px from the ground truth with \NameSubjMid{} and 12.1\,px with \nost{} ($-2.9$ $[-3.6, -2.2]$).

\begin{table*}[t]
\centering
\caption{\textbf{Paired differences on the out-of-domain datasets at 1.2 and 7.2\,s.}}
\label{zs_horizons}
\scriptsize
\setlength{\tabcolsep}{3pt}
\renewcommand{\arraystretch}{1.0}
\begin{tabular*}{\textwidth}{@{\extracolsep{\fill}}ll ccccc@{}}
\toprule
Set & Horizon & PSNR\,\up & PSNR$_\text{r}$\,\up & SSIM\,\up & GATC\,\up & TCD\,\dn \\
\midrule
\bandrow{7}{\NameTab{} $-$ \nostname}
Average & 1.2\,s & \textbf{\dgood{+1.90}}\,{\color{black!45}\fontsize{5}{6}\selectfont [+1.56, +2.25]} & \textbf{\dgood{+1.69}}\,{\color{black!45}\fontsize{5}{6}\selectfont [+1.40, +2.01]} & \textbf{\dgood{+0.077}}\,{\color{black!45}\fontsize{5}{6}\selectfont [+0.068, +0.087]} & \textbf{\dgood{+0.085}}\,{\color{black!45}\fontsize{5}{6}\selectfont [+0.069, +0.102]} & \textbf{\dgood{$-$5.4}}\,{\color{black!45}\fontsize{5}{6}\selectfont [$-$8.1, $-$1.9]} \\
 & 7.2\,s & \textbf{\dgood{+1.98}}\,{\color{black!45}\fontsize{5}{6}\selectfont [+1.61, +2.41]} & \textbf{\dgood{+1.57}}\,{\color{black!45}\fontsize{5}{6}\selectfont [+1.25, +1.92]} & \textbf{\dgood{+0.073}}\,{\color{black!45}\fontsize{5}{6}\selectfont [+0.063, +0.084]} & \textbf{\dgood{+0.103}}\,{\color{black!45}\fontsize{5}{6}\selectfont [+0.080, +0.126]} & \textbf{\dgood{$-$22.1}}\,{\color{black!45}\fontsize{5}{6}\selectfont [$-$28.8, $-$15.4]} \\
\addlinespace[1.5pt]
CRCD & 1.2\,s & \textbf{\dgood{+2.07}}\,{\color{black!45}\fontsize{5}{6}\selectfont [+1.64, +2.51]} & \textbf{\dgood{+1.60}}\,{\color{black!45}\fontsize{5}{6}\selectfont [+1.20, +2.07]} & \textbf{\dgood{+0.089}}\,{\color{black!45}\fontsize{5}{6}\selectfont [+0.075, +0.105]} & \textbf{\dgood{+0.106}}\,{\color{black!45}\fontsize{5}{6}\selectfont [+0.074, +0.137]} & $-$8.5\,{\color{black!45}\fontsize{5}{6}\selectfont [$-$17.8, +4.8]} \\
 & 7.2\,s & \textbf{\dgood{+1.39}}\,{\color{black!45}\fontsize{5}{6}\selectfont [+1.11, +1.68]} & \textbf{\dgood{+1.06}}\,{\color{black!45}\fontsize{5}{6}\selectfont [+0.65, +1.47]} & \textbf{\dgood{+0.062}}\,{\color{black!45}\fontsize{5}{6}\selectfont [+0.055, +0.068]} & \textbf{\dgood{+0.140}}\,{\color{black!45}\fontsize{5}{6}\selectfont [+0.106, +0.176]} & $-$17.4\,{\color{black!45}\fontsize{5}{6}\selectfont [$-$29.7, +0.3]} \\
\addlinespace[1.5pt]
NephFat & 1.2\,s & \textbf{\dgood{+3.73}}\,{\color{black!45}\fontsize{5}{6}\selectfont [+2.92, +4.59]} & \textbf{\dgood{+3.47}}\,{\color{black!45}\fontsize{5}{6}\selectfont [+2.82, +4.18]} & \textbf{\dgood{+0.112}}\,{\color{black!45}\fontsize{5}{6}\selectfont [+0.094, +0.130]} & \textbf{\dgood{+0.148}}\,{\color{black!45}\fontsize{5}{6}\selectfont [+0.111, +0.190]} & \textbf{\dgood{$-$5.2}}\,{\color{black!45}\fontsize{5}{6}\selectfont [$-$7.5, $-$2.3]} \\
 & 7.2\,s & \textbf{\dgood{+4.65}}\,{\color{black!45}\fontsize{5}{6}\selectfont [+3.82, +5.54]} & \textbf{\dgood{+3.85}}\,{\color{black!45}\fontsize{5}{6}\selectfont [+3.21, +4.47]} & \textbf{\dgood{+0.139}}\,{\color{black!45}\fontsize{5}{6}\selectfont [+0.120, +0.159]} & \textbf{\dgood{+0.216}}\,{\color{black!45}\fontsize{5}{6}\selectfont [+0.165, +0.266]} & \textbf{\dgood{$-$20.1}}\,{\color{black!45}\fontsize{5}{6}\selectfont [$-$33.1, $-$11.1]} \\
\addlinespace[1.5pt]
\'Obuda & 1.2\,s & \textbf{\dgood{+1.24}}\,{\color{black!45}\fontsize{5}{6}\selectfont [+0.95, +1.54]} & \textbf{\dgood{+1.05}}\,{\color{black!45}\fontsize{5}{6}\selectfont [+0.83, +1.28]} & \textbf{\dgood{+0.076}}\,{\color{black!45}\fontsize{5}{6}\selectfont [+0.059, +0.094]} & \textbf{\dgood{+0.057}}\,{\color{black!45}\fontsize{5}{6}\selectfont [+0.045, +0.070]} & \textbf{\dgood{$-$2.1}}\,{\color{black!45}\fontsize{5}{6}\selectfont [$-$6.4, $-$0.5]} \\
 & 7.2\,s & \textbf{\dgood{+0.77}}\,{\color{black!45}\fontsize{5}{6}\selectfont [+0.48, +1.05]} & \textbf{\dgood{+0.50}}\,{\color{black!45}\fontsize{5}{6}\selectfont [+0.16, +0.83]} & \textbf{\dgood{+0.048}}\,{\color{black!45}\fontsize{5}{6}\selectfont [+0.037, +0.059]} & +0.022\,{\color{black!45}\fontsize{5}{6}\selectfont [$-$0.001, +0.044]} & \textbf{\dgood{$-$31.8}}\,{\color{black!45}\fontsize{5}{6}\selectfont [$-$41.9, $-$15.3]} \\
\addlinespace[1.5pt]
TUD & 1.2\,s & \textbf{\dgood{+0.56}}\,{\color{black!45}\fontsize{5}{6}\selectfont [+0.41, +0.73]} & \textbf{\dgood{+0.63}}\,{\color{black!45}\fontsize{5}{6}\selectfont [+0.43, +0.85]} & \textbf{\dgood{+0.031}}\,{\color{black!45}\fontsize{5}{6}\selectfont [+0.023, +0.041]} & \textbf{\dgood{+0.030}}\,{\color{black!45}\fontsize{5}{6}\selectfont [+0.015, +0.047]} & \textbf{\dgood{$-$5.7}}\,{\color{black!45}\fontsize{5}{6}\selectfont [$-$8.7, $-$2.6]} \\
 & 7.2\,s & \textbf{\dgood{+1.12}}\,{\color{black!45}\fontsize{5}{6}\selectfont [+0.90, +1.36]} & \textbf{\dgood{+0.88}}\,{\color{black!45}\fontsize{5}{6}\selectfont [+0.69, +1.07]} & \textbf{\dgood{+0.044}}\,{\color{black!45}\fontsize{5}{6}\selectfont [+0.034, +0.054]} & \textbf{\dgood{+0.033}}\,{\color{black!45}\fontsize{5}{6}\selectfont [+0.018, +0.048]} & \textbf{\dgood{$-$19.2}}\,{\color{black!45}\fontsize{5}{6}\selectfont [$-$38.1, $-$8.0]} \\
\addlinespace[4pt]
\bandrow{7}{\NameTab{} $-$ CHSS}
Average & 1.2\,s & \textbf{\dgood{+1.11}}\,{\color{black!45}\fontsize{5}{6}\selectfont [+0.72, +1.49]} & \textbf{\dgood{+0.88}}\,{\color{black!45}\fontsize{5}{6}\selectfont [+0.50, +1.24]} & \textbf{\dgood{+0.031}}\,{\color{black!45}\fontsize{5}{6}\selectfont [+0.015, +0.046]} & +0.009\,{\color{black!45}\fontsize{5}{6}\selectfont [$-$0.012, +0.033]} & $-$0.9\,{\color{black!45}\fontsize{5}{6}\selectfont [$-$4.0, +2.6]} \\
 & 7.2\,s & \textbf{\dgood{+0.63}}\,{\color{black!45}\fontsize{5}{6}\selectfont [+0.29, +0.96]} & \textbf{\dgood{+0.48}}\,{\color{black!45}\fontsize{5}{6}\selectfont [+0.14, +0.81]} & +0.007\,{\color{black!45}\fontsize{5}{6}\selectfont [$-$0.011, +0.022]} & +0.010\,{\color{black!45}\fontsize{5}{6}\selectfont [$-$0.014, +0.034]} & $-$3.2\,{\color{black!45}\fontsize{5}{6}\selectfont [$-$8.2, +1.0]} \\
\addlinespace[1.5pt]
CRCD & 1.2\,s & \textbf{\dgood{+2.47}}\,{\color{black!45}\fontsize{5}{6}\selectfont [+1.80, +3.20]} & \textbf{\dgood{+2.15}}\,{\color{black!45}\fontsize{5}{6}\selectfont [+1.52, +2.88]} & \textbf{\dgood{+0.092}}\,{\color{black!45}\fontsize{5}{6}\selectfont [+0.070, +0.117]} & +0.035\,{\color{black!45}\fontsize{5}{6}\selectfont [$-$0.020, +0.109]} & +6.8\,{\color{black!45}\fontsize{5}{6}\selectfont [$-$2.5, +20.1]} \\
 & 7.2\,s & \textbf{\dgood{+1.67}}\,{\color{black!45}\fontsize{5}{6}\selectfont [+1.25, +2.10]} & \textbf{\dgood{+1.62}}\,{\color{black!45}\fontsize{5}{6}\selectfont [+1.09, +2.16]} & \textbf{\dgood{+0.065}}\,{\color{black!45}\fontsize{5}{6}\selectfont [+0.051, +0.078]} & +0.025\,{\color{black!45}\fontsize{5}{6}\selectfont [$-$0.037, +0.083]} & +13.9\,{\color{black!45}\fontsize{5}{6}\selectfont [$-$0.2, +21.5]} \\
\addlinespace[1.5pt]
NephFat & 1.2\,s & +0.12\,{\color{black!45}\fontsize{5}{6}\selectfont [$-$0.67, +0.89]} & $-$0.13\,{\color{black!45}\fontsize{5}{6}\selectfont [$-$0.93, +0.67]} & $-$0.009\,{\color{black!45}\fontsize{5}{6}\selectfont [$-$0.030, +0.010]} & \dbad{$-$0.053}\,{\color{black!45}\fontsize{5}{6}\selectfont [$-$0.075, $-$0.034]} & $-$0.6\,{\color{black!45}\fontsize{5}{6}\selectfont [$-$1.2, +2.2]} \\
 & 7.2\,s & +0.52\,{\color{black!45}\fontsize{5}{6}\selectfont [$-$0.17, +1.36]} & +0.15\,{\color{black!45}\fontsize{5}{6}\selectfont [$-$0.56, +0.86]} & $-$0.005\,{\color{black!45}\fontsize{5}{6}\selectfont [$-$0.026, +0.019]} & \dbad{$-$0.072}\,{\color{black!45}\fontsize{5}{6}\selectfont [$-$0.106, $-$0.038]} & +4.3\,{\color{black!45}\fontsize{5}{6}\selectfont [$-$0.4, +12.3]} \\
\addlinespace[1.5pt]
\'Obuda & 1.2\,s & \textbf{\dgood{+1.34}}\,{\color{black!45}\fontsize{5}{6}\selectfont [+0.77, +1.91]} & \textbf{\dgood{+1.09}}\,{\color{black!45}\fontsize{5}{6}\selectfont [+0.60, +1.59]} & \textbf{\dgood{+0.059}}\,{\color{black!45}\fontsize{5}{6}\selectfont [+0.038, +0.080]} & +0.029\,{\color{black!45}\fontsize{5}{6}\selectfont [$-$0.009, +0.067]} & \textbf{\dgood{$-$6.0}}\,{\color{black!45}\fontsize{5}{6}\selectfont [$-$14.0, $-$2.7]} \\
 & 7.2\,s & \textbf{\dgood{+0.98}}\,{\color{black!45}\fontsize{5}{6}\selectfont [+0.48, +1.45]} & +0.47\,{\color{black!45}\fontsize{5}{6}\selectfont [$-$0.10, +1.03]} & \textbf{\dgood{+0.041}}\,{\color{black!45}\fontsize{5}{6}\selectfont [+0.026, +0.057]} & +0.017\,{\color{black!45}\fontsize{5}{6}\selectfont [$-$0.025, +0.059]} & \textbf{\dgood{$-$17.4}}\,{\color{black!45}\fontsize{5}{6}\selectfont [$-$25.0, $-$7.9]} \\
\addlinespace[1.5pt]
TUD & 1.2\,s & \textbf{\dgood{+0.48}}\,{\color{black!45}\fontsize{5}{6}\selectfont [+0.10, +0.99]} & \textbf{\dgood{+0.40}}\,{\color{black!45}\fontsize{5}{6}\selectfont [+0.05, +0.85]} & $-$0.018\,{\color{black!45}\fontsize{5}{6}\selectfont [$-$0.037, +0.003]} & +0.024\,{\color{black!45}\fontsize{5}{6}\selectfont [$-$0.005, +0.051]} & \textbf{\dgood{$-$3.7}}\,{\color{black!45}\fontsize{5}{6}\selectfont [$-$9.8, $-$1.7]} \\
 & 7.2\,s & \dbad{$-$0.64}\,{\color{black!45}\fontsize{5}{6}\selectfont [$-$1.17, $-$0.17]} & $-$0.32\,{\color{black!45}\fontsize{5}{6}\selectfont [$-$0.70, +0.05]} & \dbad{$-$0.075}\,{\color{black!45}\fontsize{5}{6}\selectfont [$-$0.110, $-$0.044]} & \textbf{\dgood{+0.071}}\,{\color{black!45}\fontsize{5}{6}\selectfont [+0.043, +0.101]} & \textbf{\dgood{$-$13.4}}\,{\color{black!45}\fontsize{5}{6}\selectfont [$-$25.0, $-$4.7]} \\
\addlinespace[4pt]
\bandrow{7}{\NameTab{} $-$ \sys{Cosmos3-H-Dreams}}
CRCD & 1.2\,s & \textbf{\dgood{+1.82}}\,{\color{black!45}\fontsize{5}{6}\selectfont [+1.27, +2.54]} & \textbf{\dgood{+1.51}}\,{\color{black!45}\fontsize{5}{6}\selectfont [+1.02, +2.02]} & \textbf{\dgood{+0.063}}\,{\color{black!45}\fontsize{5}{6}\selectfont [+0.046, +0.083]} & +0.053\,{\color{black!45}\fontsize{5}{6}\selectfont [$-$0.002, +0.122]} & $-$2.5\,{\color{black!45}\fontsize{5}{6}\selectfont [$-$18.6, +19.2]} \\
 & 7.2\,s & \textbf{\dgood{+0.53}}\,{\color{black!45}\fontsize{5}{6}\selectfont [+0.20, +0.89]} & \textbf{\dgood{+0.50}}\,{\color{black!45}\fontsize{5}{6}\selectfont [+0.12, +0.91]} & +0.008\,{\color{black!45}\fontsize{5}{6}\selectfont [$-$0.006, +0.024]} & \dbad{$-$0.051}\,{\color{black!45}\fontsize{5}{6}\selectfont [$-$0.090, $-$0.012]} & \dbad{+18.2}\,{\color{black!45}\fontsize{5}{6}\selectfont [+0.7, +35.7]} \\
\bottomrule
\end{tabular*}
\tabnote{Small gray: 95\% interval. Green bold: significantly better; red: significantly worse. TCD: change of the median in px; the \nostname{} has 18.1 and 53.9\,px on average. \sys{Cosmos3-H-Dreams}: the dataset it is not trained on.}
\end{table*}

\paragraph{Out-of-domain datasets (Tab.~\ref{zs_horizons}, Fig.~\ref{fig:zs_small}).} Tab.~\ref{zs_horizons} gives the paired differences and confidence intervals for each dataset. The first three datasets are ex vivo on da Vinci Research Kit arms, the fourth is in vivo on a UR5e.

\section{Coupling of the two models (RQ2, RQ4)}\label{app_coupling}
\begin{table*}[t]
\centering
\caption{\textbf{Sampled or regressed, updated or fixed state}, with masks and depth as the state.}
\label{tab:handover}
\footnotesize
\setlength{\tabcolsep}{4pt}
\resizebox{\ifdim\width>\textwidth \textwidth\else\width\fi}{!}{%
\begin{tabular}{@{}l cccc cc cc c@{}}
\toprule
 & \multicolumn{4}{c}{Instruments} & \multicolumn{2}{c}{Frame} & \multicolumn{2}{c}{Rel.\ to ground truth} & State \\
The state the video reads & IoU\,\up & GATC\,\up & TCD\,\dn & Miss\,\%\,\dn & PSNR\,\up & SSIM\,\up & Sharpness & Frame change & IoU\,\up \\
\midrule
\catrow{10}{Sampled state}
\quad updated at every step & 0.466 & 0.492 & 27.2 & 15 & 17.83 & 0.408 & 0.913 & 0.80 & 0.432 \\
\quad fixed at step 0 & 0.501 & 0.510 & 24.3 & 17 & 18.26 & 0.420 & 0.864 & 0.80 & 0.476 \\
\catrow{10}{Regressed state}
\quad updated at every step & 0.452 & 0.480 & 28.3 & 15 & 17.65 & 0.400 & 0.897 & 0.91 & 0.429 \\
\rowcolor{oursbg}\quad fixed at step 0 (as in Ours) & 0.509 & 0.522 & 22.0 & 16 & 18.34 & 0.430 & 0.896 & 0.69 & 0.480 \\
 
\bottomrule
\end{tabular}}
\tabnote{TCD: median over the clips; Miss: miss rate, as in Fig.~\ref{fig:parts}. Sharpness: mean gradient magnitude on the instruments; frame change: mean absolute difference between consecutive frames (ground truth: 1). State IoU: the state against the ground-truth mask. Shaded: the option used in \NameTab{}. Means over four sampling seeds.}
\end{table*}

\paragraph{Regression against sampling (Fig.~\ref{fig:ways}, Tab.~\ref{tab:handover}).} With the state fixed at step 0, regression changes GATC by $+0.012$ $[+0.003, +0.021]$ and PSNR by $+0.09$\,dB $[-0.04, +0.21]$ relative to sampling. With $\chi{=}0$ throughout training (Sec.~\ref{sec:training}), the video world model never receives a clean state, and the state no longer improves the video: 17.68\,dB PSNR and a GATC of 0.481, against 17.67\,dB and 0.480 for \nost{} and 18.34\,dB and 0.522 with the full training.

\paragraph{Video input of the state world model (Tab.~\ref{tab:ablation}b).} Reading the initial frame rather than no video raises PSNR by 0.26\,dB [0.13, 0.38], GATC by 0.018 [0.009, 0.029] and tissue AJ by 1.7 [0.8, 2.7]. Reading the last generated frame in every later window as well lowers the ADE by 0.31\,px [0.02, 0.86] and the final displacement error by 3.5\,px [1.1, 6.0]. The changes in PSNR and GATC at the second step and in the median TCD at either step are not significant.

\paragraph{Agreement between the state and its own video (Sec.~\ref{sec:exp_consist}).} The IoU between the instruments of the predicted state and those of the frames generated from it stays between 0.70 and 0.75 over the six windows and declines from 0.66 to 0.48 for the one-way variant, a mean difference of 0.139 [0.097, 0.179]. With the initial frame as the only video input, it falls to 0.47.

\paragraph{Exchange of features (Sec.~\ref{sec:exp_consist}).} On the 384 windows of the clinical test set, we replace the keys and values that one model reads from the other by those of another clip.

\section{Information in the state (RQ3)}\label{app_parts}
\begin{figure*}[t]
\centering\figheadS{\RQwhat}
\includegraphics[width=\textwidth]{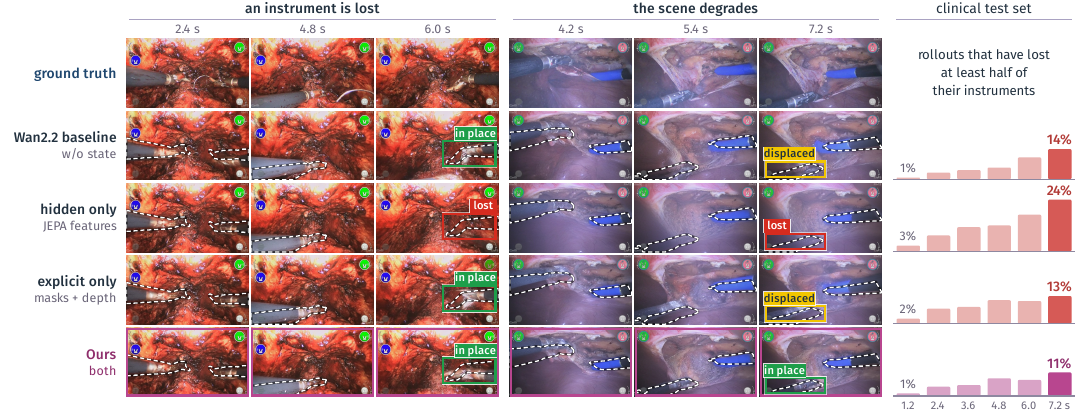}
\caption{\textbf{The hybrid state preserves the instruments over the rollout.} Two case studies; dashed: ground truth; boxes: one instrument in place, displaced or lost. Right: share of rollouts that have lost at least half of the instruments. Hidden only and explicit only: before rollout training.}
\label{fig:partstime}
\end{figure*}

\begin{figure*}[t]
\centering\figheadV{\RQwhat}
\includegraphics[width=\linewidth]{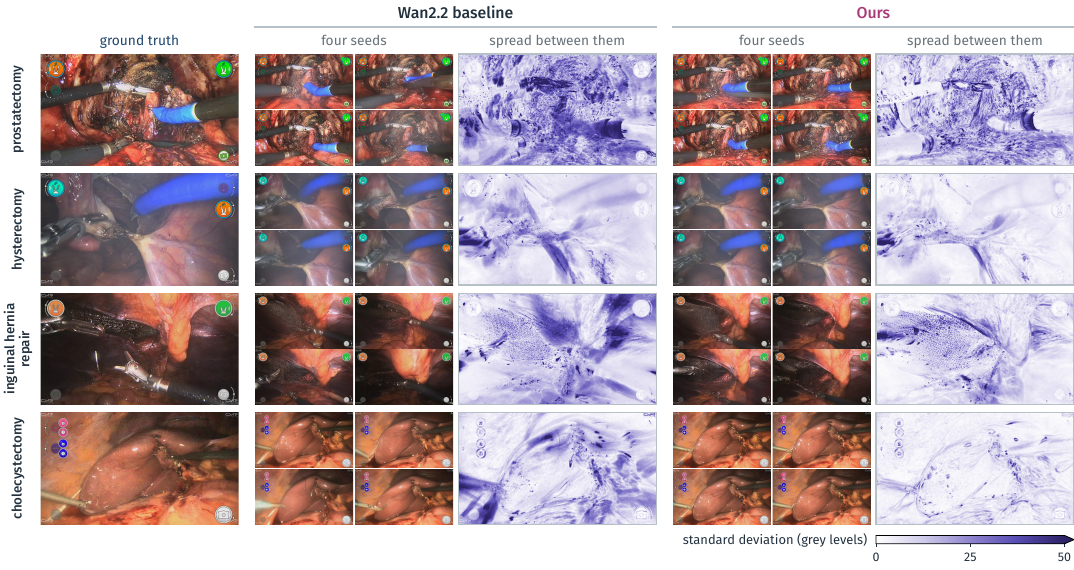}
\caption{\textbf{A predicted state reduces the variation between samples.} Four sampling seeds at 7.2\,s and their standard deviation.}
\label{fig:seeds}
\end{figure*}

\paragraph{Loss of instruments (Figs.~\ref{fig:parts} and~\ref{fig:partstime}).} A ground-truth instrument is \emph{in place} when its counterpart lies within 5\% of the frame width, \emph{displaced} when it lies farther away, and \emph{lost} when it has none. \NameSubj{} keeps 61.8\% of the instruments in place over the rollout, against 53.0\% for \nost{} and 51.5 to 58.9\% for the public surgical models. In the last window, 28 of its 256 rollouts have lost at least half of the instruments, against 62 with the hidden state alone, 33 with the explicit state alone, 38 without rollout training and 36 without a state.

\paragraph{Spread between samples (Fig.~\ref{fig:seeds}).} At 7.2\,s, the gray values differ between four sampling seeds by a standard deviation of 18.6 levels for \nost{} and 12.7 for \NameSubjMid{}. The final positions of the tissue points lie on average 8.8\,px from their mean over the seeds without a state, 4.5\,px with the explicit state, 2.4\,px with the hidden state and 2.8\,px with both.

\begin{figure*}[!tb]
\centering\figheadS{\RQwhat}
\includegraphics[width=\textwidth]{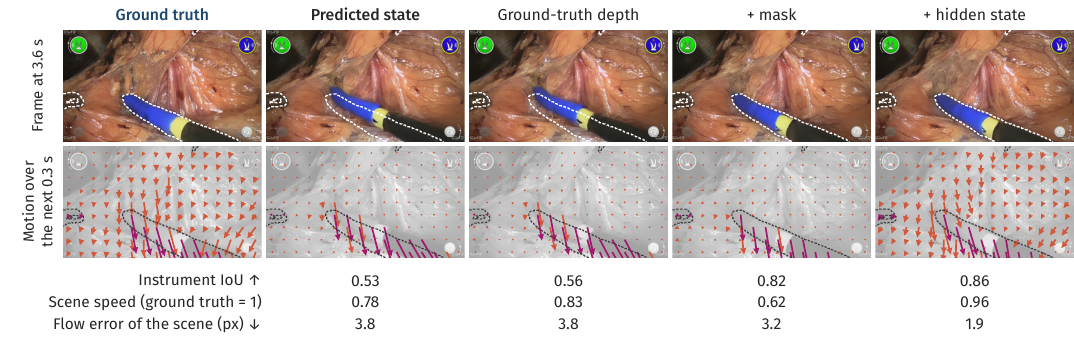}
\caption{\textbf{The hidden state governs the motion of the scene, and the mask the position of the instruments.} From left to right, the depth, the mask and the hidden state of the predicted state are replaced by the ground truth. Arrows: optical flow over 0.3\,s, at twice its length (coral: scene, magenta: instruments); dashed: ground-truth instruments. Below: means over all clips (one seed).}
\label{fig:flow}
\end{figure*}

\begin{figure*}[t]
\centering
\includegraphics[width=\linewidth]{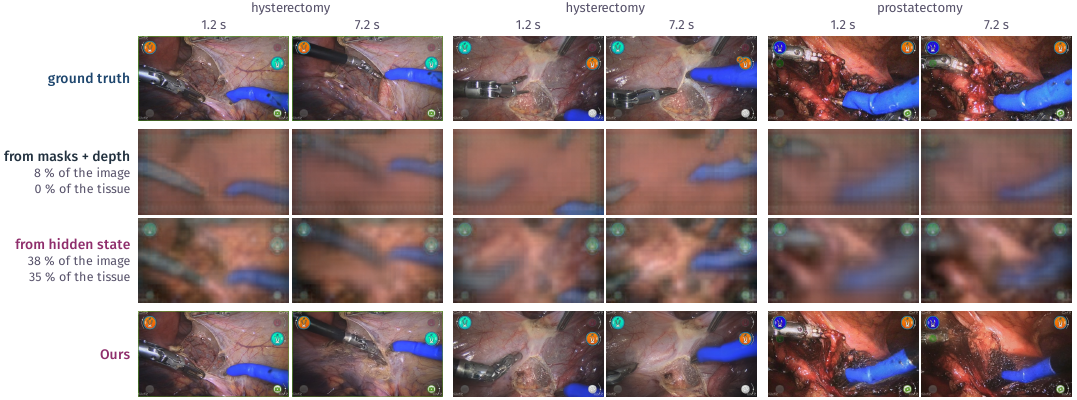}
\caption{\textbf{The hidden state holds the tissue, which masks and depth leave out.} Linear readout of the image from the predicted state. Numbers: explained variance over all clips (one seed).}
\label{fig:decode}
\end{figure*}

\begin{table*}[!t]
\centering
\caption{\protect\sptagS\textbf{With rollout training, the state world model uses the actions without video input.}}
\label{tab:energyfull}
\footnotesize
\setlength{\tabcolsep}{4pt}
\renewcommand{\arraystretch}{1.12}
\begin{tabular*}{\textwidth}{@{\extracolsep{\fill}}l ccc cccc@{}}
\toprule
 & \multicolumn{3}{c}{Recorded action found (MRR\,\up)} & \multicolumn{4}{c}{Rise of the prediction error, wrong action (\%)} \\
\cmidrule(lr){2-4}\cmidrule(l){5-8}
 & \shortstack{next window,\\w/ video} & \shortstack{next window,\\w/o video} & \shortstack{five windows ahead,\\w/o video} & \shortstack{hands\\stopped} & reversed & \shortstack{hands\\swapped} & \shortstack{another\\clip's} \\
\midrule
\bandrow{8}{Not trained on its own rollouts}
Explicit state only$^\dagger$ & 0.90 & 0.42 & 0.40 & 0.0 & 0.0 & 0.1 & 0.1 \\
Hidden state only & \textbf{0.94} & 0.40 & 0.35 & 0.0 & 0.0 & 0.0 & 0.0 \\
Hidden + explicit state & \textbf{0.94} & 0.37 & 0.37 & 0.0 & 0.0 & 0.0 & 0.0 \\
\bandrow{8}{Trained on its own rollouts}
\NameTab{} (one-way)$^\ast$ & 0.92 & \textbf{0.92} & 0.80 & \textbf{9.9} & \textbf{14.8} & \textbf{12.8} & \textbf{15.9} \\
\textbf{\NameRow} & \textbf{0.94} & \textbf{0.92} & \textbf{0.83} & 8.8 & 11.8 & 10.4 & 13.3 \\
\bottomrule
\end{tabular*}
\tabnote{Prediction error on the hidden state, $^\dagger$on the masks. MRR: mean reciprocal rank of the recorded action among seven (chance 0.37). Rise: without video input. $^\ast$Reads the video in the first column only, for this test. Bold: best per column.}
\end{table*}

\paragraph{Replaced components (Fig.~\ref{fig:flow}).} After 7.2\,s, the position accuracy of the tissue is 61\% with the ground-truth masks and depth and 94\% when the ground-truth hidden state is added. The flow error is the mean end-point error of SEA-RAFT~\cite{searaft} against the flow of the ground truth, over 12 frame pairs 0.3\,s apart, outside the instrument masks dilated by 8\,px.

\paragraph{Readout from the state (Fig.~\ref{fig:decode}).} A ridge regression reads the colors of each $4{\times}4$ patch from the $3{\times}3$ neighborhood of its cell in the state, with five-fold cross-validation over the surgeries. The hidden state explains 46\% [41, 50] of the variance from the ground truth and 38\% [31, 44] from the prediction, masks and depth 9\% [1, 14] and 8\% [0, 14]. On the cells without instruments, the predicted hidden state explains 35\% [21, 46], masks and depth none. A linear readout of the masks from the predicted hidden state explains 41\% of their variance in the first window and 27\% in the sixth.

\section{Action response and state control (RQ5)}\label{app_control}
\begin{figure*}[!tb]
\centering\figheadB{\RQdraw}
\includegraphics[width=0.92\linewidth]{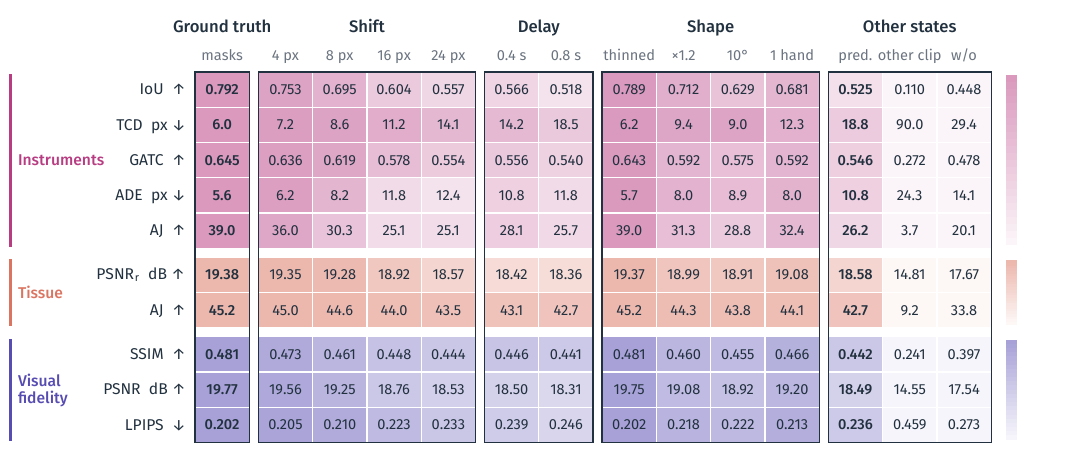}
\caption{\textbf{Complete results of the interventions on the state.} Video generated from the ground-truth masks, from altered masks and from other states, against the ground truth. 1 hand: the mask of one hand removed; pred.: predicted state. Clinical test set; three sampling seeds for the altered masks, four otherwise. Darker: better.}
\label{fig:dose}
\end{figure*}

\begin{figure*}[t]
\centering\figheadB{\RQdraw}
\includegraphics[width=0.70\linewidth]{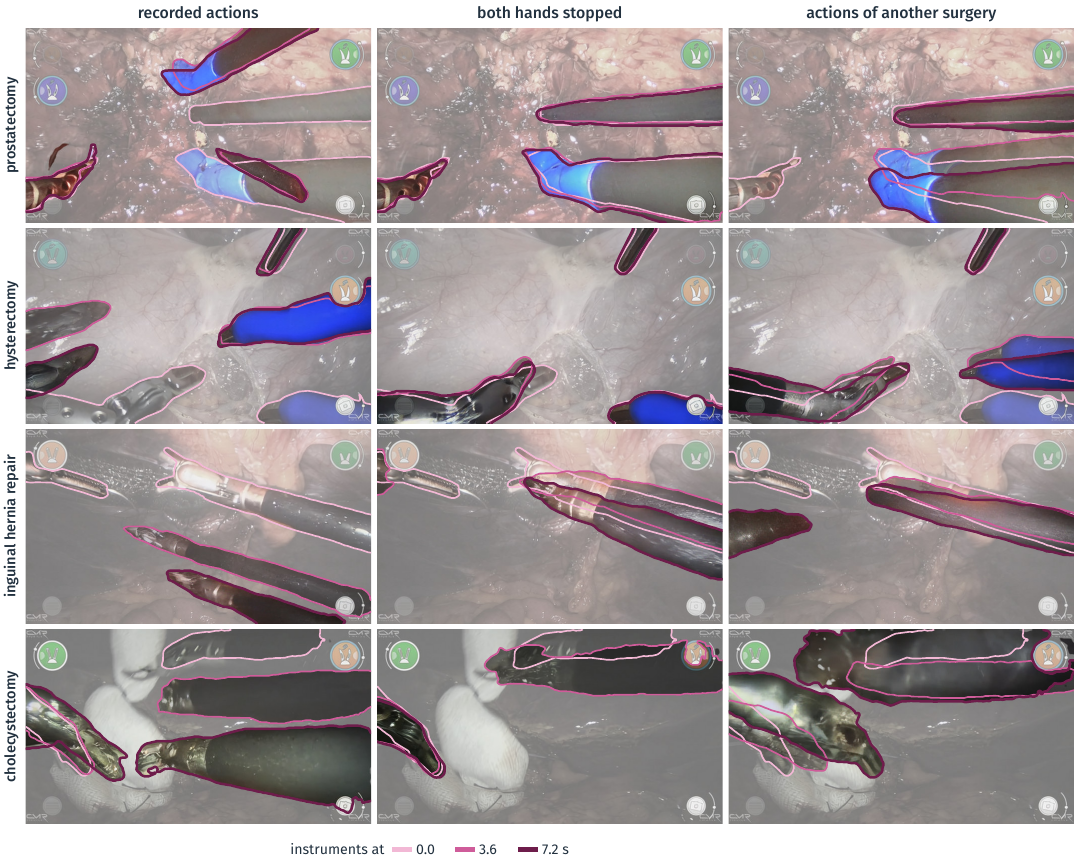}
\caption{\textbf{Different actions lead the instruments along different paths.} Instruments at 0, 3.6 and 7.2\,s, generated by Ours from the same initial frame.}
\label{fig:strobe}
\end{figure*}

\begin{\tabenv}[t]
\centering
\caption{\textbf{The video follows the state it receives}.}
\label{tab:probe}
\footnotesize
\setlength{\tabcolsep}{3pt}
\resizebox{\ifdim\width>\linewidth \linewidth\else\width\fi}{!}{%
\begin{tabular}{@{}ll c ccccc@{}}
\toprule
\multicolumn{3}{c}{State provided to the video} & \multicolumn{5}{c}{Video} \\
\cmidrule(r){1-3}\cmidrule(l){4-8}
masks, depth & hidden state & read & TCD\,\dn & IoU\,\up & GATC\,\up & AJ$_\text{inst}$\,\up & PSNR\,\up \\
\midrule
\multicolumn{2}{@{}l}{none (\nostname{})} & $\times$ & 29.7 & 0.452 & 0.480 & 20.8 & 17.67 \\
predicted & predicted & $\times$ & 29.4 & 0.448 & 0.478 & 20.1 & 17.54 \\
\midrule
\rowcolor{oursbg}\textbf{predicted} & \textbf{predicted (Ours)} & \checkmark & 18.8 & 0.525 & 0.546 & 26.2 & 18.49 \\
another clip & predicted & \checkmark & 22.4 & 0.482 & 0.524 & 24.4 & 18.19 \\
another clip & another clip & \checkmark & 90.0 & 0.110 & 0.272 & 3.7 & 14.55 \\
\oracle{ground truth} & \oracle{predicted} & \oracle{\checkmark} & \oracle{5.6} & \oracle{0.821} & \oracle{0.673} & \oracle{40.2} & \oracle{20.18} \\
\oracle{ground truth} & \oracle{ground truth} & \oracle{\checkmark} & \oracle{3.9} & \oracle{0.858} & \oracle{0.771} & \oracle{50.2} & \oracle{22.66} \\
 
\bottomrule
\end{tabular}}
\tabnote{Clinical test set. All rows except the baseline use the same weights; only the state provided to the video changes, while the initial frame and the actions remain those of the clip. Gray: ground-truth states.}
\end{\tabenv}

\begin{figure*}[!tb]
\centering\figheadB{\RQdraw}
\includegraphics[width=0.92\linewidth]{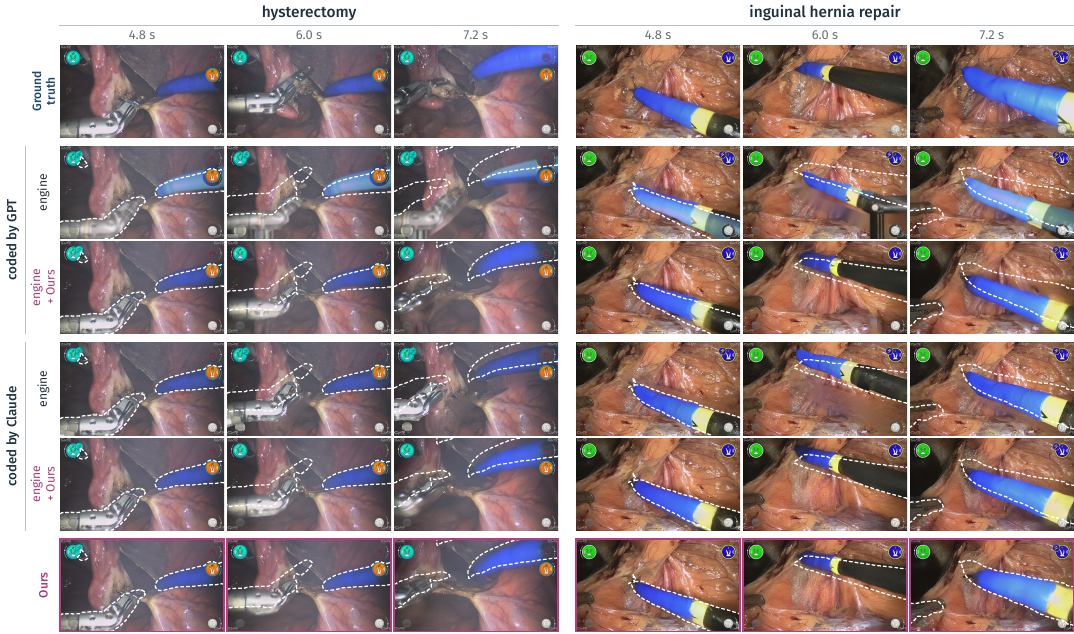}
\caption{\textbf{Two physics engines and Ours over time.} Engine: the engine's own rendering; Engine + Ours: Ours generates the video from the instrument masks of the engine. Dashed: ground-truth instruments.}
\label{fig:engines}
\end{figure*}

\begin{table}[!t]
\centering
\caption{\protect\sptagB\textbf{Parameters of the two physics engines.}}
\label{tab:engineparams}
\footnotesize
\setlength{\tabcolsep}{3.2pt}
\renewcommand{\arraystretch}{1.1}
\begin{tabular*}{\linewidth}{@{\extracolsep{\fill}}l cc@{}}
\toprule
 & Coded by GPT & Coded by Claude \\
\midrule
\bandrow{3}{RCM kinematics}
Pivot distance $\ell$ & 1{,}200--1{,}750\,px$^\dagger$ & 160\,mm \\
Gain $g$ per mm of hand motion & 2.1--6.4\,px$^\dagger$ & 1.0\,mm \\
Largest jaw angle $\psi$ & 34--48$^\circ$$^\dagger$ & 24$^\circ$ \\
\bandrow{3}{Contact colliders}
Shape, per instrument & 10 spheres & 2 capsules \\
Radius $r$ & 2.0--3.4\,mm & 4.5\,mm$^\ddagger$ \\
Friction $\mu$ & 16\,s$^{-1}$ (viscous) & 0.4 \\
\bandrow{3}{Mass--spring lattice}
Nodes $n_x\times n_y$ & $65\times37$ & $129\times73$ \\
Stiffness $k_\mathrm{s}$ between nodes & 770--4{,}760\,s$^{-2}$$^\S$ & rigid \\
\quad toward the rest position & 0.016--0.112\,$k_\mathrm{s}$ & 3{,}300\,s$^{-2}$ \\
Damping $k_\mathrm{d}$ & 19\,s$^{-1}$ & 20\,s$^{-1}$ \\
Substeps per frame & 14 & 8 \\
Jaw command, grasp / release & 0.36 / 0.54 & 0.35 / 0.50 \\
\bandrow{3}{Rendering}
Focal length & 343\,px & 500\,px \\
Endoscope motion, smoke & yes & no \\
\bottomrule
\end{tabular*}
\tabnote{Symbols: Fig.~\ref{fig:combine}a. Unit mass per node; $512{\times}288$ pixels at 10\,Hz. $^\dagger$By instrument type; the hook has no jaw. $^\ddagger$Plus a margin of 3.5\,px. $^\S$By tissue class and procedure.}
\end{table}

\paragraph{Interventions on the state (Figs.~\ref{fig:states}b and~\ref{fig:dose}, Tab.~\ref{tab:probe}).}\label{app_follow} We shift, delay, rotate, resize or remove the instrument of each hand in the ground-truth mask; the recording altered in the same way serves as reference. After every shift, delay and rotation, the generated instruments are closer to the altered mask than to the ground truth, on 64 to 100\% of the clips; for the masks from 0.8\,s earlier, the IoU is 0.64 with these masks and 0.52 with the ground truth. They cover about 70\% of a shift, turn with the mask in 117 of 119 cases and change size with it in 118 of 120; an instrument removed from the mask is still generated from the frames and the actions. For the state of another clip, each of the 64 clips keeps its initial frame and actions and receives, window by window, the state predicted for another one, assigned in a fixed order regardless of content. Given its masks, depth and hidden state, the instruments have an IoU of 0.66 with those generated for that clip and 0.12 with those of the current one; with its masks and depth alone, they stay close to the current clip. Given the ground-truth state, the instrument IoU is 0.88 in the first window and 0.84 in the last; given the predicted state, it declines from 0.70 to 0.43, as the state IoU decreases from 0.61 to 0.41.

\paragraph{Interventions on the actions (Fig.~\ref{fig:strobe}).} The translations of both hands are stopped, or replaced by those of closest magnitude from another surgery of the same procedure; the wrists, the jaws and the endoscope continue to move. With one sampling seed, the ADE rises by 10.5\,px [4.7, 21.3] for stopped and 19.4\,px [11.7, 22.9] for replaced actions. The PSNR falls by 1.27 and 1.92\,dB, significantly more than for \nost{} (0.68 and 1.40\,dB); it falls by 0.49 and 1.04\,dB for \sys{Ctrl-World} and changes by at most 0.15\,dB for \sys{IRASim}. To separate the two inputs of the video world model, let $\hat{\mathbf{M}}(\mathbf{a}',\mathbf{a}'')$ be the instruments generated from the state predicted under $\mathbf{a}'$ and the actions $\mathbf{a}''$. The change of the video is
\begin{equation}
\Delta_{\mathrm{video}}(\mathbf{a}',\mathbf{a}'')=1-\mathrm{IoU}\big(\hat{\mathbf{M}}(\mathbf{a}',\mathbf{a}''),\ \hat{\mathbf{M}}(\mathbf{a},\mathbf{a})\big).
\label{eq:g_change}
\end{equation}
For stopped hands, it is 0.576 when both inputs change, 0.573 when only the state changes and 0.083 when only the actions change; for the actions of another surgery, it is 0.682, 0.678 and 0.099. Two runs with identical inputs differ by 0.011. The stop ratio of SAFE~\cite{safe},
\begin{equation}
\frac{\sum_\tau\lVert\hat{\mathbf{I}}^{\mathrm{stop}}_\tau-\mathbf{I}_0\rVert_1}{\sum_\tau\lVert\hat{\mathbf{I}}_\tau-\mathbf{I}_0\rVert_1},
\label{eq:g_stop}
\end{equation}
is 0.635 [0.591, 0.693] for \NameSubjMid{} and 0.713 [0.675, 0.759] for \nost{}, and lower for \NameSubjMid{} on 55 of 64 clips. On 59 clips, tissue points that start within 75\,px of an instrument and move by at least 10\,px in the recording, 19.4\,px on average, move by 9.5\,px in the generated clip; when the hands stop, this motion shrinks by 5.6\,px [4.1, 6.8], on 54 of them.

\paragraph{Physics engines (Fig.~\ref{fig:engines}, Tabs.~\ref{tab:program} and~\ref{tab:engineparams}).} Two coding agents, Codex with GPT-6.3 and Claude Code with Claude Opus 5.6, each wrote a physics engine. Each engine segments the initial frame, estimates its depth with frozen networks, moves the instruments and the tissue by written rules under the actions, and renders the frames. An earlier version of the engine coded by GPT was tuned on three of the 64 test clips. For Tab.~\ref{tab:program}, the parameters of both engines were fitted on training recordings and frozen before the test. The engine coded by GPT assigns the instruments to the hands from the tracked labels. In the combination, the masks of the engine replace the instrument masks at step~0, while \NameSubjMid{} estimates the depth and the hidden state. Relative to the engines coded by GPT and Claude, the combination improves GATC by 0.095 [0.072, 0.117] and 0.030 [0.007, 0.053] and PSNR on the instruments by 1.03 [0.60, 1.41] and 0.54\,dB [0.32, 0.74]. With one sampling seed, the generated instruments lie closer to the masks of the engine than to the ground truth on 57 and 58 of the 64 clips. Clip by clip, the difference between the two engines in mask IoU correlates with that in the PSNR of the combination at 0.50 [0.34, 0.69], with a slope of 0.28\,dB [0.18, 0.42] per 0.1 of IoU. For the tissue, we use 41 clips from 20 surgeries, of which 39 have at least three tracked points that move by 10\,px or more in the recording. The generated displacements correlate with the ground truth at 0.39 for \NameSubjMid{} and at 0.27 for an engine whose tissue parameters are chosen per clip against the recording itself, a difference of 0.11 [0.02, 0.20].

\section{Effect of the actions on the hidden state (RQ5)}\label{app_hidden}
\begin{figure*}[t]
\centering\figheadS{\RQhid}
\includegraphics[width=0.74\linewidth]{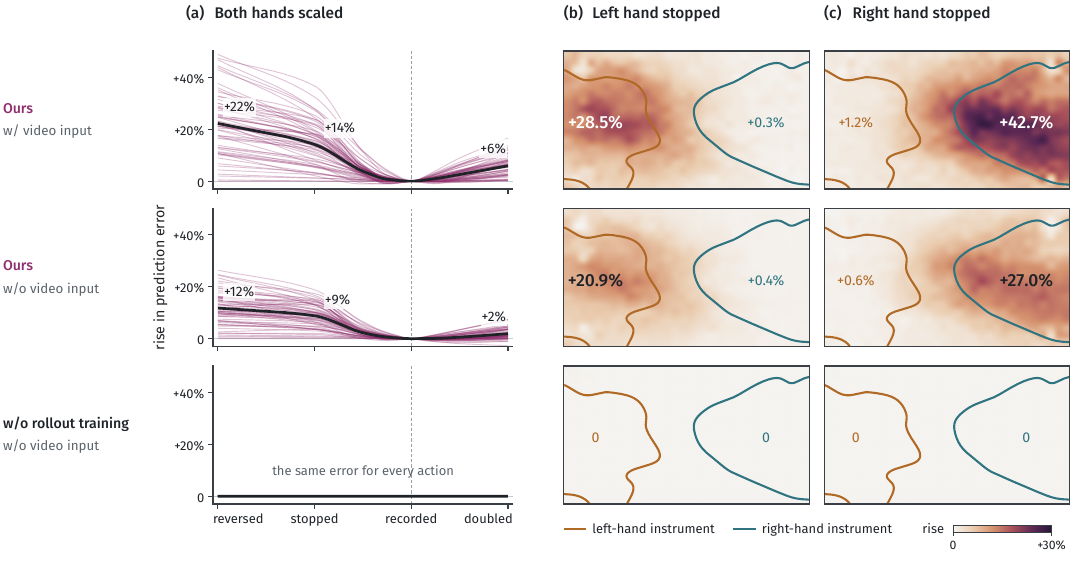}
\caption{\textbf{The hidden state ties each hand to its own instrument, even without video input.} Rise in its prediction error relative to the recorded actions. (a)~Translations of both hands scaled; thin lines: clips; thick line: mean. (b,~c)~One hand stopped. Outlines: most frequent position of the left-hand (brown) and right-hand (teal) instrument; numbers: mean rise on it.}
\label{fig:energy}
\end{figure*}

\begin{figure*}[t]
\centering\figheadS{\RQhid}
\includegraphics[width=0.84\linewidth]{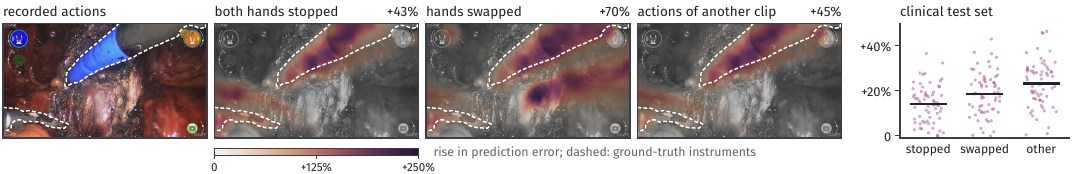}
\caption{\textbf{Where another action raises the prediction error.} One window, with video input. Right: rise over the whole frame, one dot per clip; line: mean.}
\label{fig:errormaps}
\end{figure*}

\begin{figure*}[t]
\centering\figheadS{\RQhid}
\includegraphics[width=0.84\linewidth]{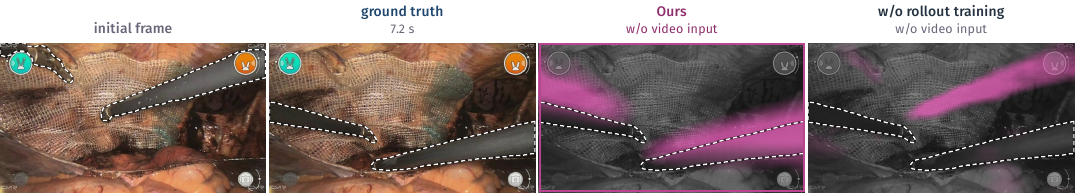}
\caption{\textbf{Starting from the ground-truth state, Ours keeps track of the instruments from the actions alone.} Rollout to 7.2\,s without video input. Pink: instruments read out from the hidden state; dashed: ground truth.}
\label{fig:blind}
\end{figure*}

\paragraph{Prediction error of an action (Figs.~\ref{fig:energy} and~\ref{fig:errormaps}, Tab.~\ref{tab:energyfull}).} From the ground-truth context of each of the 384 windows, the state world model predicts the next window under an action $\mathbf{a}'$. Its prediction error and the relative rise over the recorded action $\mathbf{a}_k$ are
\begin{equation}
e_k(\mathbf{a}')=\big\lVert\hat{\mathbf{s}}_k(\mathbf{c}_k,\mathbf{a}')-\mathbf{s}^\star_k\big\rVert_2^2,\qquad
\frac{e_k(\mathbf{a}')-e_k(\mathbf{a}_k)}{e_k(\mathbf{a}_k)},
\label{eq:h_rise}
\end{equation}
and the mean reciprocal rank is $\mathrm{MRR}=\operatorname{mean}_k 1/\mathrm{rank}_k$, where $\mathrm{rank}_k$ is the rank of $e_k(\mathbf{a}_k)$ among the candidates in ascending order. The 23 actions are the recorded one; none; the recorded one with both translations scaled by $-1$ to 2, with one hand held still or with the hands exchanged; those of five other moments of the clip; and those of six other recordings. Against the other recordings, the MRR is 0.94 on the hidden state, 0.89 on the masks and 0.86 on the depth (chance: 0.37); against the other moments, it is 0.92, 0.87 and 0.85 (chance: 0.41).

\paragraph{One stopped hand (Fig.~\ref{fig:energy}b,~c).} The rise is taken on the cells that the instrument of a hand covers by at least a quarter, on the 58 clips on which both instruments are visible. It is larger on the instrument of the stopped hand in 111 of the 116 cases, with and without video input.

\paragraph{Actions without video input (Fig.~\ref{fig:blind}, Tab.~\ref{tab:energyfull}).} Without video input, the four wrong actions of Tab.~\ref{tab:energyfull} raise the prediction error by 8.8 to 13.3\% for \NameSubjMid{} and 9.9 to 15.9\% for the one-way variant, and by less than 1\% for the three models not trained on their own rollouts; for \NameSubjMid{}, the error rises on at least 63 of the 64 clips. Over six windows without video input, started from the ground-truth state, the squared error of the hidden state increases from 0.61 to 0.74 for \NameSubjMid{}, and from 0.77 to 1.20 without rollout training. A ridge regression reads the instruments from the hidden state, with an IoU of 0.74 on the ground-truth hidden states. Over the rollout, this IoU decreases from 0.61 to 0.42 for \NameSubjMid{}, and from 0.50 to 0.21 without rollout training; after 7.2\,s, the median distance of the read-out instrument centers from the ground truth is 35.3\,px, against 64.4\,px without rollout training. The displacement of the instrument centers correlates with the recorded one at 0.59 [0.47, 0.69], against 0.12 [$-0.08$, 0.35] without rollout training.

\section{Additional qualitative results}\label{app_examples}
\begin{figure*}[p]
\centering\figheadV{\RQacc}
\includegraphics[width=\linewidth]{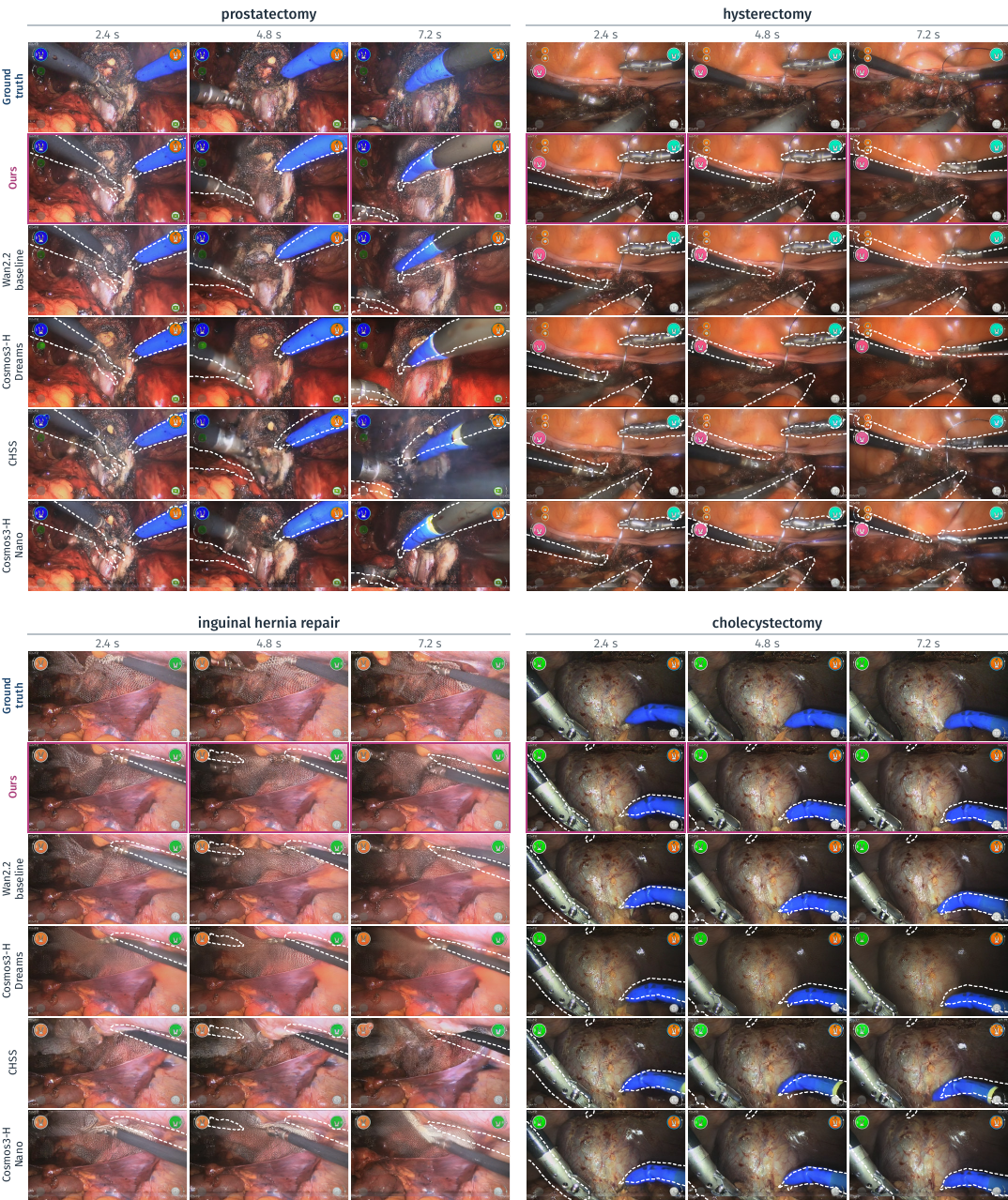}
\caption{\textbf{Rollouts on one clip from each procedure}, the one with the median gain in GATC over the baseline. Dashed: ground-truth instruments.}
\label{fig:gallery}
\end{figure*}

For each procedure, Fig.~\ref{fig:gallery} shows the clip with the median gain in GATC over \nost{}, with one sampling seed per model. The other case studies are selected to show the discussed effect clearly. In 3D views of the explicit state, the relief is the smoothed scene depth, with the instruments raised.

\end{document}